\RequirePackage{fix-cm}
\documentclass{article}
\usepackage{iclr2027_conference,times}
\iclrfinalcopy
\usepackage[T1]{fontenc}
\usepackage{amsmath,amssymb,amsthm,bm}
\usepackage{booktabs,graphicx,multirow,xcolor,longtable,array,tabularx}
\usepackage{threeparttable}
\newcolumntype{Y}{>{\centering\arraybackslash}X}
\newcolumntype{L}{>{\raggedright\arraybackslash}X}
\usepackage{pdflscape,enumitem,placeins,wrapfig,needspace}
\usepackage{microtype,adjustbox}
\usepackage{url}
\usepackage{pifont}
\usepackage[normalem]{ulem}
\definecolor{citeblue}{HTML}{69A9D2}
\definecolor{darkred}{RGB}{200, 30, 30}
\definecolor{urlblue}{HTML}{0d56ff}
\newcommand{\tcRevisionTextColor}{blue!70!black} 
\newcommand{\tcRevisionHighlight}[1]{#1} 
\DeclareRobustCommand{\tcRevision}[1]{#1}
\usepackage[colorlinks=true,citecolor=citeblue,linkcolor=darkred,urlcolor=urlblue]{hyperref}
\hypersetup{pdftitle={TinyCycle: Time-Series Forecasting in 30 Parameters with Closed-Form Fitting},
            pdfauthor={Xiang Ao, Fanda Fan, Qian Chen, Yahui Wei, Boyan Yang, Chunjie Luo, Jianfeng Zhan}}
\newtheorem{tctheorem}{Theorem}

\title{TinyCycle: Time-Series Forecasting\\
in 30 Parameters with Closed-Form Fitting}
\author{%
\small
Xiang Ao$^{1}$\hspace{3pt}Fanda Fan$^{1}$\thanks{Corresponding author: Fanda Fan (\href{mailto:fanfanda@ict.ac.cn}{fanfanda@ict.ac.cn}).}\hspace{6.5pt}Qian Chen$^{2}$\hspace{3pt}Yahui Wei$^{3}$\hspace{3pt}Boyan Yang$^{1}$\hspace{3pt}Chunjie Luo$^{1}$\hspace{3pt}Jianfeng Zhan$^{1}\,^{2}$\\[6pt]
\normalsize
$^{1}$Institute of Computing Technology, Chinese Academy of Sciences\\
$^{2}$University of Chinese Academy of Sciences\\
$^{3}$Beijing Language and Culture University}
\begin{document}
\setcounter{footnote}{1}
\maketitle
\fancyhead{} 
\renewcommand{\headrulewidth}{0pt}
\setcounter{footnote}{0}%
\suppressfloats[t]
\begin{abstract}
In long-term time-series forecasting, lightweight models can compare to those of complex models, but aggregate metrics reveal little about the information these models recover or the sources of their performance differences. Based on phase recurrence across cycles, we decompose both the true future and model predictions into Structure and Dynamics. We then use orthogonality to decompose MSE. Diagnostics across multiple models show that models recover Structure substantially better than Dynamics, and that modeling Structure can account for most of their predictions. Motivated by this observation, we propose TinyCycle, which directly models the Structure of the data without modeling complex temporal mappings. Across experiments, TinyCycle recovers most of the forecasting performance of mainstream time-series forecasting models with no more than 31 parameters using closed-form fitting. Code is available at \url{https://github.com/Oryxo/TinyCycle}.
\end{abstract}

\section{Introduction}
\label{sec:introduction}

\begin{wrapfigure}[17]{r}{\dimexpr\columnwidth*5/12\relax}
    \centering
    \includegraphics[width=\linewidth]{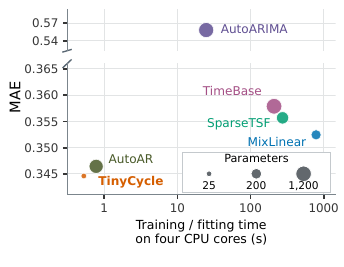}
    \caption{\tcRevision{Comparison of TinyCycle and lightweight models.}}
    \label{fig:performance}
\end{wrapfigure}

Long-term time series forecasting is used for energy scheduling, traffic management, weather analysis, and financial analysis~\citep{finance,traffic,weather,energy}. To extract patterns from historical observations that can inform the future, deep models employ mechanisms such as attention, sequence patching, and multiscale representations~\citep{autoformer,informer,patchtst,timesnet}, and time series foundation models (TSFMs) further support zero-shot forecasting through large-scale pretraining~\citep{chronos,moirai,toto2}. Meanwhile, linear models such as DLinear~\citep{dlinear} and RLinear~\citep{rlinear} remain competitive, and SparseTSF~\citep{sparsetsf}, TimeBase~\citep{timebase}, and MixLinear~\citep{mixlinear} further compress models by exploiting periodicity or \tcRevision{low-dimensional structure}. \tcRevision{This contrast raises the question of how much of the error gap between models comes from differences in recovering the mean level and recurring phase profile, and how much comes from differences in predicting departures from that profile.}

\begin{wrapfigure}{L}{0.5\columnwidth}
    \centering
    \includegraphics[width=\linewidth]{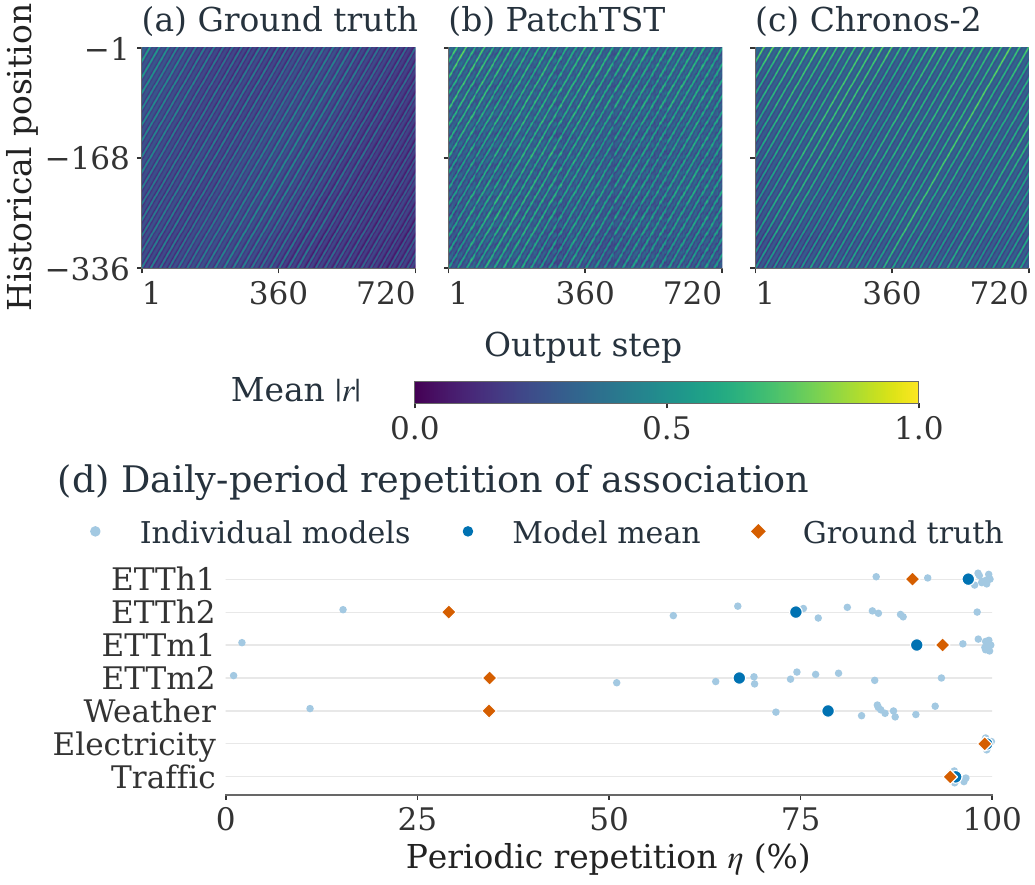}
    \caption{Demo of pre-experiment. 
    The top row shows the correlation map on ETTh1. Each cell is the mean absolute Pearson correlation over channels for which the correlation is defined.
    The bottom row shows the periodic recurrence ratio $\eta_P$ for seven datasets with daily periods.}
    \label{fig:input-output-periodicity}
\end{wrapfigure}

Answering this question requires distinguishing the structure that models recover, the variations they fail to recover, and the sources of error gaps between models. \tcRevision{Aggregate MSE and MAE combine errors in these components into a single score. Previous studies have examined smoothing in forecasting outputs~\citep{sundial,timesl}. Our preliminary experiments find that forecasts preserve periodic frequencies and overall variation to different degrees, and that associations between historical observations and forecasts recur at matching phases across cycles (Figure~\ref{fig:input-output-periodicity}). }These findings motivate an analysis based on repetition across cycles to determine what models retain and
whether the retained components are predicted accurately.

\tcRevision{Based on the preliminary experiment, we propose Structure-Dynamics Decompostion. Different with other decomposition methods, such as trend-seasonal decomposition, Structure-Dynamics Decompostion is for both the ground truth and model outputs.} Structure consists of the window's mean level and a profile repeated across cycles, obtained by averaging values at the same phase across cycles and repeating the resulting profile. \tcRevision{Dynamics describe changes in Structure over time, including changes in level, amplitude, and phase across cycles. A spike that recurs at the same phase belongs to Structure, whereas a slow shift across cycles can belong to Dynamics.} Under the same period and scoring window, the errors of the two components are orthogonal, and total MSE decomposes exactly into the sum of Structure and Dynamic MSE, allowing direct analysis of the sources of model errors and gaps between models.

\tcRevision{Across the models and seven datasets in Figure~\ref{fig:q2-six-panels}, mean recovery is higher for Structure than for Dynamics at all three prefixes. Forecasts typically concentrate more energy on Structure than the ground truth, while Dynamics still contribute substantial error. Structure accounts for the larger reduction in MSE for most model pairs in the distant interval.}

\tcRevision{These findings motivate TinyCycle,} which divides historical observations into cycle blocks, directly models the Structure of the data, and forecasts recursively. TinyCycle does not need to model temporal relationships directly and can instead rely on linear combinations. It therefore requires only a small number of parameters; for a fixed number of historical cycles $Q$, its parameter count is independent of the forecast horizon, and it admits a closed-form least-squares solution.

As shown in Figure~\ref{fig:performance}, TinyCycle achieves an average MAE of 0.345 with an average of 25.25 real-valued parameters, at a lower fitting cost than three lightweight baselines with matched periods. These results show that explicitly sharing periodic Structure can achieve competitive accuracy with a very small model. Our main contributions are as follows:
\begin{enumerate}[wide=0pt,topsep=0pt,itemsep=2pt,parsep=0pt,partopsep=0pt]
    \item[\ding{182}]\textbf{A forecasting diagnostic framework based on phase repetition.}
    We apply the same Structure--Dynamics decomposition to the true future and model outputs, using orthogonality to decompose total MSE into the two component errors and connect output Structure, component recovery, and error gaps between models.

    \item[\ding{183}] \textbf{An analysis of the distinct roles of Structure recovery and Dynamic error.}
    Experiments with multiple models on seven datasets show substantially better recovery of Structure than of Dynamics. Dynamics leave substantial residual error, whereas Structure accounts for more of the MSE improvement for most model pairs in the distant interval. These findings help explain the competitiveness of lightweight models and the bottlenecks in current forecasting methods.

    \item[\ding{184}] \textbf{TinyCycle, a periodic recursive model with closed-form fitting.}
    By combining shared cycle coefficients, age-weighted soft sharing, and a decaying boundary correction, TinyCycle performs long-term forecasting with at most 31 real-valued parameters, achieves lower average MSE and MAE than three lightweight baselines with matched periods across 32 tasks, and substantially reduces fitting cost.
\end{enumerate}

\section{Related Work}
\label{sec:related-work}

\textbf{Time series perspectives.}
STL uses local regression to separate trend, seasonality, and remainder~\citep{cleveland1990stl}, while singular spectrum analysis (SSA) extracts trend and oscillations through trajectory-matrix decomposition~\citep{golyandina2014ssa}. Interpretable N-BEATS uses polynomial and Fourier bases for trend and seasonality, respectively~\citep{oreshkin2020nbeats}. TimesNet models within- and across-cycle variations through period-based two-dimensional representations~\citep{timesnet}, and TimeMixer mixes seasonal and trend information across scales~\citep{timemixer}. Our diagnostics instead apply the same phase-based orthogonal projection to true and predicted futures, separating Structure (mean level and shared profile) from its Dynamic residual and decomposing MSE to attribute forecasting improvements.

\textbf{Traditional and deep time series forecasting.}
ARIMA models dependencies using differencing, autoregressive terms, and moving-average terms, while exponential smoothing tracks level, trend, and seasonality~\citep{fpp3}. \tcRevision{AutoARIMA selects differencing orders with statistical tests and uses a stepwise search guided by an information criterion to select autoregressive and moving-average orders~\citep{hyndman2008automatic}. AutoAR uses the KPSS test to choose differencing and the Bayesian information criterion to select the lag order of a linear autoregression with coefficients shared across channels~\citep{xu2025specialized}.} Prophet adds known event effects to an additive model when external information is available~\citep{taylor2018forecasting}. LSTM learns dependencies through gated memory~\citep{lstm}, and DeepAR shares an autoregressive recurrent network across series for probabilistic forecasting~\citep{salinas2020deepar}. Autoformer combines decomposition with autocorrelation~\citep{autoformer}, FEDformer with frequency-domain representations~\citep{fedformer}, while PatchTST uses patches and channel-independent modeling with parameters shared across channels~\citep{patchtst}.

\textbf{Lightweight time series forecasting.}
DLinear forecasts decomposed trend and seasonality linearly, highlighting their importance at long horizons as the influence of recent states diminishes~\citep{dlinear}. RLinear combines reversible instance normalization with temporal linear mapping~\citep{rlinear}. SparseTSF learns across cycles at matching phases~\citep{sparsetsf}, while TimeBase extracts basic temporal components for segment-level forecasting~\citep{timebase}. MixLinear combines segment-wise temporal mappings with low-rank frequency transformations~\citep{mixlinear}. CycleNet learns periodic templates and adds predicted residuals to them~\citep{cyclenet}. \tcRevision{Appendix~\ref{app:cyclenet-mechanism} uses phase interventions to compare how TinyCycle and CycleNet produce periodic forecasts.}

\textbf{Time series foundation models.}
Pretrained on heterogeneous data, first-generation Chronos quantizes scaled values into discrete tokens for probabilistic forecasting with a language modeling objective~\citep{ansari2024chronos}, Moirai combines masked encoding, patch projections, and any-variate attention~\citep{woo2024unified}, and TimesFM uses a patch-based decoder for zero-shot forecasting~\citep{das2024decoder}. Chronos-2 supports multivariate and covariate-conditioned forecasting~\citep{chronos}. Moirai 2.0 uses decoder-based quantile forecasting~\citep{moirai}, while Toto 2.0 studies model, data, and compute scaling~\citep{toto2}.

\section{Preliminaries}

\textbf{Time series forecasting}~
Given historical observations $X=\{x_1,x_2,\dots,x_H\}$ of length $H$ with $c$ channels, time series forecasting typically aims to predict the values $Y=\{y_1,y_2,\dots,y_L\}$ of the same channels over the next $L$ steps. As the forecasting distance increases, historical observations become less explanatory of the distant future, while the accumulation of unobserved factors increases forecasting uncertainty. This resembles a chaotic problem, in which errors grow through a butterfly effect.

\textbf{Preliminary experiment: what current models capture}
\label{sec:periodic-association}
To construct an effective decomposition of model outputs, we first examine the outputs of current models. The composition of real data differs from the portion that historical observations can explain. We therefore examine correlations of historical observations with the true future and with model outputs to analyze what models actually capture.

Figure~\ref{fig:input-output-periodicity}(a--c) compares correlation maps between historical observations and the true future or model outputs. Repeated bands indicate that these associations have phase Structure. Figure~\ref{fig:input-output-periodicity}(d) further uses the periodic recurrence ratio to measure the variation in the correlation maps that can be represented by shared phases, with a comparison against the true future. Statistical definitions and sensitivity results are provided in Appendix~\ref{app:periodic-association}. Comparing (a) with (b,c) shows that model outputs substantially strengthen correlations between periodic phases, a finding further supported by (d).

\section{Structure--Dynamics Decomposition}
\label{sec:decomposition}

Time series are commonly decomposed into trends, seasonality, and abrupt events, an approach widely used in model design. However, this decomposition concerns the time series themselves and does not explain the interpretable relationship between inputs and outputs in forecasting and can not explain the forecast results.

\begin{figure}[t]
    \centering
    \includegraphics[width=\linewidth]{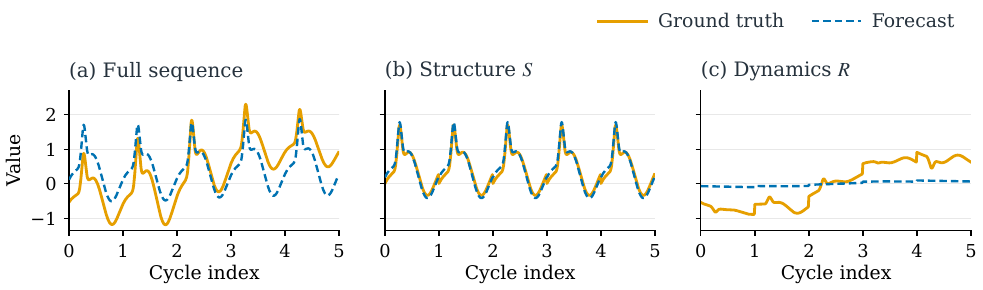}
    \caption{An analytically constructed illustration of forecast decomposition. The trajectory and its forecast are each projected into Structure and Dynamics. A visual comparison with moving-average (MA) decomposition of the same trajectory is shown in Figure~\ref{fig:ma-decomposition-comparison}.}
    \label{fig:prediction-decomposition}
\end{figure}

The aforementioned observations show clear information sharing across cycles in forecasting outputs, suggesting that forecasts can be constructed from repeated Structure. As illustrated in Figure~\ref{fig:prediction-decomposition}, we refer to the shared level and repeated profile within a window as \textbf{Structure}, and to the part that changes over time relative to this Structure as \textbf{Dynamics}. This approach decomposes both ground truth and forecasts, allowing us to compare them and analyze the sources of forecasting performance.

\subsection{Decomposition of Structure}
\paragraph{Structure.}
Among all trajectories that repeat the same profile, the mean minimizes the total squared deviation from the original trajectory~\citep{sundial}; see Appendix~\ref{app:phase-projection-rationale} for the derivation. We therefore average values at the same position across cycles to obtain a shared profile. For example, for hourly electricity consumption, averaging observations at the same hour across days yields a 24-point mean daily profile. Repeating this profile day by day to the length of the original window produces the Structure. Let $Z$ denote the trajectory to be decomposed and $P$ the number of sampling points in one cycle. The phase at step $h$ is $\phi(h)=(h-1)\bmod P$. Let $\mathcal I_p=\{h:\phi(h)=p\}$ denote the set of time steps at phase $p$. For each channel $j$, we compute
\begin{equation}
    (\Pi_P Z)_{h,j}=\frac{1}{|\mathcal I_{\phi(h)}|}
    \sum_{s\in\mathcal I_{\phi(h)}}Z_{s,j},
    \qquad S=\Pi_PY,\quad \widehat S=\Pi_P\widehat Y.
    \label{eq:phase-state}
\end{equation}
Here, $\Pi_P$ denotes the averaging and repetition operation described above. Mean profiles are computed separately for the true future $Y$ and model forecast $\widehat Y$, yielding Structures $S$ and $\widehat S$, respectively. Structure preserves the window's mean level, the relative highs and lows at positions within a cycle, and recurring peaks and troughs.

\paragraph{Dynamics.}
We define $R=Y-S$ and $\widehat R=\widehat Y-\widehat S$ as the temporal variation that Structure cannot explain. This includes local differences in peaks and troughs relative to the shared profile, turning points, phase changes, and level and amplitude modulation across cycles.
The predictive value of Dynamics is measured by the error reduction obtained by retaining this component. For a window comprising complete cycles, Structure corresponds to the DC component and periodic harmonics, namely the fundamental periodic frequency and its integer multiples, while the remaining frequencies correspond to $R$. Complex spectral error further distinguishes amplitude and phase discrepancies; the calculations are given in Appendix~\ref{app:complex-spectrum-proof}.

\subsection{Decomposition of Error Sources}
\textbf{Mean Squared Error}~We compare the Structure and Dynamics of forecasts with those of the true future separately. Let $e_S=\widehat S-S$ and $e_R=\widehat R-R$. The former reflects prediction errors in the window's mean level and repeated profile, whereas the latter reflects whether variations departing from the repeated profile are predicted accurately. Because these two types of error are orthogonal, total MSE is exactly the sum of their MSEs:
\begin{equation}
    \operatorname{MSE}(\widehat Y,Y)
    =\underbrace{\frac{\|e_S\|_F^2}{Lc}}_{E_S}
    +\underbrace{\frac{\|e_R\|_F^2}{Lc}}_{E_R}.
    \label{eq:state-error-decomposition}
\end{equation}
Here, $L$ is the forecast horizon and $c$ is the number of channels. If model $b$ has a lower total MSE than model $a$, we use $E_S^{(a)}-E_S^{(b)}$ and $E_R^{(a)}-E_R^{(b)}$ to distinguish how much of the error reduction comes from more accurate predictions of Structure and how much comes from more accurate predictions of Dynamics.

\textbf{Mean Absolute Error}~MAE cannot be added directly in this way because the two component errors at the same time point may have opposite signs and cancel each other. Starting from the forecast of model $a$, we first replace its Structure with that of model $b$ and then replace its Dynamics with those of model $b$, recording the MAE reduction at each step. We then reverse the replacement order and repeat the procedure. Averaging the MAE reductions for a given component across the two orders yields its contribution to the MAE gap between models. The two contributions sum to the total MAE gap; the formulas are given in Appendix~\ref{app:mae-replacement-proof}.

\section{TinyCycle}
\label{sec:tinycycle}

\begin{figure}[t]
    \centering
    \includegraphics[width=\linewidth]{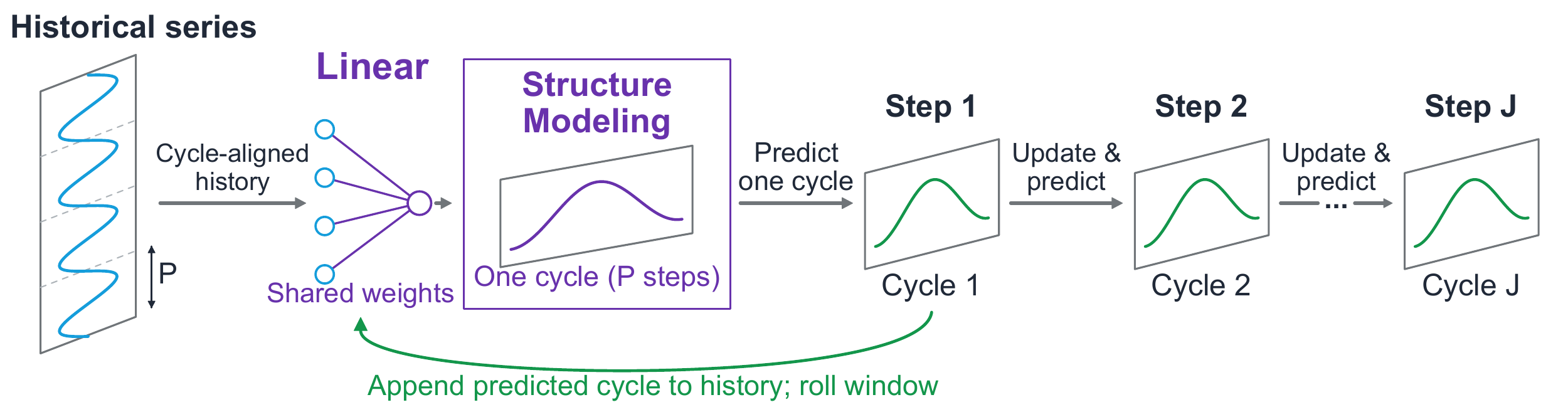}
    \caption{Cycle-by-cycle forecasting with TinyCycle. \tcRevision{The linear step combines matching positions in the $Q$ most recent blocks of length $P$ to predict one cycle. The predicted block is appended to the rolling window and the oldest block is dropped. The same coefficients are then used to predict the next cycle.}}
    \label{fig:tinycycle-method}
\end{figure}

TinyCycle represents Structure using historical cycle blocks and recursively extends it through shared coefficients. Figure~\ref{fig:tinycycle-method} illustrates the alignment of historical cycles and the recursive prediction of future cycles.

\paragraph{Constructing Structure}
Given a period length $P$ and a number of historical cycles $Q$, we divide the most recent $H=QP$ observations into $Z_0,Z_{-1},\ldots,Z_{-(Q-1)}\in\mathbb R^{P\times c}$, where $Z_0$ is the most recent block and $c$ is the number of channels.
Each historical block has a coefficient $w_i$, and $w=(w_0,\ldots,w_{Q-1})^\top$ is shared across all channels and positions within a cycle. For example, predicting electricity consumption at a particular hour of the next day amounts to taking a weighted sum of observations at the same hour on previous days. The block length is selected on the validation set and is not restricted to a calendar-day period.

\paragraph{Forecasting}
Initialized with the historical blocks, the model sequentially generates $J=\lceil L/P\rceil$ future cycles:
\begin{equation}
    \widetilde Z_r=\sum_{i=0}^{Q-1}w_i\widetilde Z_{r-1-i},
    \qquad \widetilde Z_{-i}=Z_{-i},\quad r=1,\ldots,J.
    \label{eq:tinycycle-recursion}
\end{equation}
After generating each new block, the model adds it to the most recent $Q$ cycles, removes the oldest block, and predicts the next block using the same coefficients.
Through recursion, TinyCycle extends stable periodic states in the history into the distant future. When the weights sum to $1$, a repeated periodic profile remains unchanged after one recursion step. If the recursion matrix has a simple eigenvalue at $1$ and all other eigenvalues have modulus less than $1$, transient components that deviate from this profile also gradually decay. The trajectory thus returns from Structure plus Dynamics to stable Structure, giving TinyCycle some capacity to model Dynamics. The derivation is provided in Appendix~\ref{app:tc-dynamics}.

\paragraph{Boundary correction}
The boundary correction carries the local deviation of the final observation into near-term forecasts.
Let $d_X=x_H-Q^{-1}\sum_{i=0}^{Q-1}Z_{-i}[P,:]$ denote the difference between the last observation and the mean at the final position of the historical cycles. The correction added to the output is
\begin{equation}
    b_h=g\,d_X\exp[-h/(\tau P)],\qquad h=1,\ldots,L.
    \label{eq:tinycycle-boundary}
\end{equation}
$g\in[0,1]$ controls how much of the deviation is transferred, and $\tau>0$ controls the decay rate.
This term is added only to the forecasting output and does not participate in cycle recursion. It approaches zero as the forecasting distance increases and therefore does not change the long-term limit of the recursion.

\paragraph{Training}
Let $u_{t,j}=(x_{t-P,j},\ldots,x_{t-QP,j})^\top$. Historical observations at the same position within a cycle are used to predict training time point $t$:
\begin{equation}
    \widehat w=\arg\min_w
    \sum_{t\in\mathcal T_{\mathrm{fit}}}\sum_{j=1}^{c}
    \frac{(x_{t,j}-u_{t,j}^\top w)^2}{s_j^2}
    +\lambda\rho\,\Omega_Q(w).
    \label{eq:tinycycle-fit}
\end{equation}
Here, $\mathcal T_{\mathrm{fit}}$ is the set of training time points, $s_j$ is the channel scale over the training segment, $\lambda$ controls sharing strength, and $\rho$ matches the scales of the fitting and penalty terms.
The objective is quadratic in $w$ and requires only solving a linear system of size $Q$. Scale definitions and solution details are provided in Appendix~\ref{app:tc-fitting}.

Training encourages the coefficients of older historical cycles to be closer to one another. Ordering cycles from the most recent to the oldest, we set $a_i=((i+1)/Q)^2$ and define the penalty as
\begin{equation}
    \Omega_Q(w)=\frac{1}{\kappa_Q}
    \sum_{0\leq i<k<Q}a_i a_k(w_i-w_k)^2.
    \label{eq:tinycycle-soft-sharing}
\end{equation}
The older the two cycles, the more strongly differences between their coefficients are penalized. The coefficients need not be equal, and older coefficients are not required to be smaller.
$\kappa_Q$ normalizes the penalty scale; for $Q=1$, we set $\Omega_1=0$. Definitions are given in Appendix~\ref{app:tc-sharing}. With $\widehat w$ fixed, we fit $g$ in closed form using multistep forecasting residuals on training windows, allowing the boundary correction to supplement near-term deviations.
Both stages use only training data and require no gradient iterations. The complete settings and calculations are provided in Appendix~\ref{app:tc-fitting}.

\section{Experiments}

We evaluate and analyze SparseTSF, GTR~\citep{gtr},
PhaseFormer~\citep{phaseformer}, Chronos-2, Toto2-1B,
PatchTST, iTransformer~\citep{itransformer},
TimeMixer, DLinear, and Moirai-2 on eight datasets: the four ETT datasets,\allowbreak{} Electricity,\allowbreak{} Weather,\allowbreak{} Traffic, and Exchange\citep{informer,autoformer}. Exchange serves as a counterexample with extremely weak periodicity and is excluded from some analyses over a common set of datasets; its Structure component represents the window level, as discussed in Appendix~\ref{app:counterexample-analysis}. Unless otherwise specified, the following experiments use these datasets and models. Analyses on additional datasets are included in the appendix.

\subsection{Is TinyCycle Effective at Modeling Structure?}
\label{sec:exp-tinycycle}

This experiment evaluates TinyCycle's accuracy and computational cost at four forecast horizons: 96, 192, 336, and 720. The number of historical cycles for TinyCycle is $Q=\lfloor720/P\rfloor$. TinyCycle use 672 inputs on ETTm1 and ETTm2 720 can not be evenly divided by 96, while the other six datasets use 720 steps. Detailed settings are provided in Appendix~\ref{app:tinycycle-current}.

\begin{figure}[!t]
    \centering
    \includegraphics[width=\linewidth]{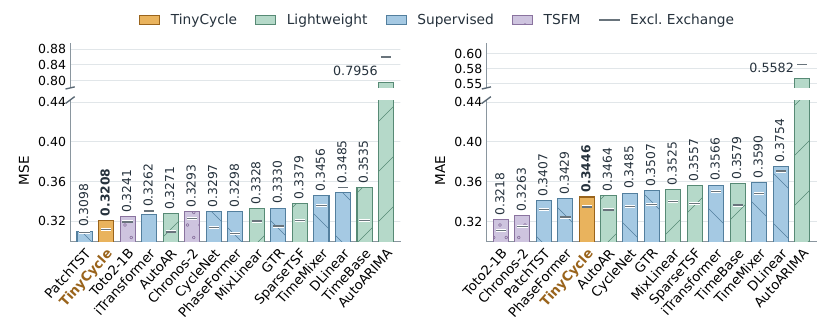}
    \caption{\tcRevision{Average MSE and MAE of 15 models. Bars show the means across all 32 tasks; short gray ticks show the means across the 28 tasks excluding Exchange.} Lower is better for both metrics. TinyCycle uses the extended-lookback results in Table~\ref{tab:eight_models_per_task}.}
    \label{fig:all-models-performance}
\end{figure}

\paragraph{Accuracy comparison.}
\tcRevision{Figure~\ref{fig:all-models-performance} compares the average MSE and MAE of TinyCycle and fourteen baselines.} \tcRevision{Tables~\ref{tab:eight_models_per_task} and~\ref{tab:published-ar-accuracy} report per-task results for TinyCycle and the baselines.} SparseTSF, TimeBase, and MixLinear use the same modeling periods as TinyCycle. TinyCycle uses deterministic closed-form fitting. \tcRevision{Across all 32 tasks, TinyCycle has the lowest average MSE and MAE among the lightweight models shown.} These results indicate that TinyCycle's modeling of Structure can recover some of the modeling capacity of complex models. Nevertheless, performance differences remain relative to more complex models.

\paragraph{Parameters and computational cost.}

Table~\ref{tab:efficiency} uses the extended-lookback configuration described above. Efficiency is measured on an Intel Core i5-13490F CPU with $2\times16$ GB of DDR5-5600 memory, using four fixed physical performance cores and four computation threads.
\tcRevision{Relative to the best mean for each metric among the three lightweight deep learning baselines, TinyCycle uses 15.7\% as many parameters as MixLinear and takes 0.25\% of TimeBase's fitting time and 3.6\% of its test time. The runtime gap narrows against the statistical baselines. TinyCycle takes 67.9\% of AutoAR's fitting time and 11.6\% of AutoARIMA's test time, the lowest mean times for the respective stages among the two statistical baselines. It also uses 3.5\% as many parameters as AutoAR.}

\begin{table*}[!t]
\centering
\caption{Model efficiency. \textcolor{red}{Red} and \textcolor{blue}{blue} indicate the lowest and second-lowest values, respectively, among the \tcRevision{six} models for each metric in each row, ranked using unrounded values. }
\label{tab:efficiency}
\fontsize{7}{8.1}\selectfont
\setlength{\tabcolsep}{1.25pt}
\renewcommand{\arraystretch}{1.12}
\begin{adjustbox}{max width=\linewidth}
\begin{tabular}{@{}l*{18}{r}@{}}
\toprule
\multirow{2}{*}{Dataset}
& \multicolumn{3}{c}{TinyCycle}
& \multicolumn{3}{c}{MixLinear}
& \multicolumn{3}{c}{SparseTSF}
& \multicolumn{3}{c}{TimeBase}
& \multicolumn{3}{c}{\tcRevision{AutoAR}}
& \multicolumn{3}{c}{\tcRevision{AutoARIMA}} \\
\cmidrule(lr){2-4}\cmidrule(lr){5-7}\cmidrule(lr){8-10}\cmidrule(lr){11-13}\cmidrule(lr){14-16}\cmidrule(lr){17-19}
& Params & Train & Test & Params & Train & Test & Params & Train & Test & Params & Train & Test
& \tcRevision{Params} & \tcRevision{Train} & \tcRevision{Test}
& \tcRevision{Params} & \tcRevision{Train} & \tcRevision{Test} \\
\midrule
ETTh1 & \textcolor{red}{31.000} & \textcolor{red}{\tcRevisionHighlight{0.049}} & \textcolor{red}{0.004} & \tcRevision{153.000} & 10.717 & 0.075 & 445.000 & 3.939 & 0.051 & 284.000 & \tcRevision{1.533} & \textcolor{blue}{\tcRevision{0.020}} & \tcRevision{720.000} & \textcolor{blue}{\tcRevisionHighlight{0.067}} & \tcRevision{0.110} & \textcolor{blue}{\tcRevisionHighlight{51.000}} & \tcRevision{1.282} & \tcRevision{0.027} \\
ETTh2 & \textcolor{red}{31.000} & \textcolor{red}{\tcRevisionHighlight{0.043}} & \textcolor{red}{0.004} & \tcRevision{198.000} & 6.256 & 0.076 & 445.000 & 4.596 & 0.051 & 264.500 & \tcRevision{1.209} & \textcolor{blue}{0.020} & \tcRevision{720.000} & \textcolor{blue}{\tcRevisionHighlight{0.089}} & \tcRevision{0.098} & \textcolor{blue}{\tcRevisionHighlight{38.000}} & \tcRevision{0.333} & \tcRevision{0.024} \\
ETTm1 & \textcolor{red}{8.000} & \textcolor{red}{0.037} & \textcolor{red}{0.016} & 156.000 & 60.822 & 0.647 & \tcRevision{127.000} & 37.273 & 0.519 & 253.750 & \tcRevision{17.800} & \tcRevision{0.167} & \tcRevision{720.000} & \textcolor{blue}{\tcRevisionHighlight{0.227}} & \tcRevision{0.315} & \textcolor{blue}{\tcRevisionHighlight{50.000}} & \tcRevision{3.891} & \textcolor{blue}{\tcRevisionHighlight{0.085}} \\
ETTm2 & \textcolor{red}{8.000} & \textcolor{red}{0.031} & \textcolor{red}{0.015} & 128.000 & 42.453 & 0.616 & \tcRevision{127.000} & 43.326 & 0.527 & 258.750 & \tcRevision{22.608} & \tcRevision{0.182} & \tcRevision{720.000} & \textcolor{blue}{\tcRevisionHighlight{0.234}} & \tcRevision{0.347} & \textcolor{blue}{\tcRevisionHighlight{59.000}} & \tcRevision{5.037} & \textcolor{blue}{\tcRevisionHighlight{0.075}} \\
Weather & \textcolor{red}{31.000} & \textcolor{red}{0.094} & \textcolor{red}{0.028} & \textcolor{blue}{\tcRevision{130.000}} & 154.974 & 0.975 & 445.000 & \tcRevision{53.748} & 0.672 & 5964.000 & 58.403 & \tcRevision{0.341} & \tcRevision{720.000} & \textcolor{blue}{\tcRevisionHighlight{0.263}} & \tcRevision{0.894} & \tcRevision{141.000} & \tcRevision{8.231} & \textcolor{blue}{\tcRevisionHighlight{0.177}} \\
Electricity & \textcolor{red}{31.000} & \textcolor{red}{0.953} & \textcolor{red}{0.153} & \textcolor{blue}{190.000} & 2605.510 & 13.008 & 445.000 & 636.191 & 8.900 & 284.000 & \tcRevision{623.054} & \tcRevision{4.847} & \tcRevision{720.000} & \textcolor{blue}{\tcRevisionHighlight{1.876}} & \tcRevision{6.420} & \tcRevision{2289.000} & \tcRevision{50.658} & \textcolor{blue}{\tcRevisionHighlight{1.369}} \\
Traffic & \textcolor{red}{31.000} & \textcolor{red}{2.965} & \textcolor{red}{0.282} & \textcolor{blue}{\tcRevisionHighlight{198.000}} & 3398.915 & 23.737 & 445.000 & 1407.466 & 16.180 & 435.250 & \tcRevision{948.395} & \tcRevision{8.453} & \tcRevision{720.000} & \textcolor{blue}{\tcRevisionHighlight{3.407}} & \tcRevision{11.596} & \tcRevision{5547.000} & \tcRevision{128.246} & \textcolor{blue}{\tcRevisionHighlight{2.589}} \\
Exchange & \textcolor{red}{31.000} & \textcolor{red}{\tcRevisionHighlight{0.034}} & \textcolor{red}{0.002} & \textcolor{blue}{\tcRevision{130.000}} & 5.640 & 0.037 & 445.000 & 2.285 & 0.026 & 2272.000 & \tcRevision{1.387} & \textcolor{blue}{\tcRevision{0.013}} & \tcRevision{720.000} & \textcolor{blue}{\tcRevisionHighlight{0.035}} & \tcRevision{0.067} & \textcolor{red}{\tcRevisionHighlight{31.000}} & \tcRevision{0.109} & \tcRevision{0.020} \\
\midrule
\textbf{Average} & \textcolor{red}{25.250} & \textcolor{red}{0.526} & \textcolor{red}{0.063} & \textcolor{blue}{160.375} & 785.661 & 4.896 & 365.500 & 273.603 & 3.366 & 1252.031 & \tcRevision{209.299} & \tcRevision{1.755} & \tcRevision{720.000} & \textcolor{blue}{\tcRevisionHighlight{0.775}} & \tcRevision{2.481} & \tcRevision{1025.750} & \tcRevision{24.723} & \textcolor{blue}{\tcRevisionHighlight{0.546}} \\
\bottomrule
\end{tabular}
\end{adjustbox}
\end{table*}

\subsection{How Do Models Recover Structure and Dynamics?}
\label{sec:exp-decomposition}

\begin{figure}[t]
    \centering
    \includegraphics[width=\linewidth]{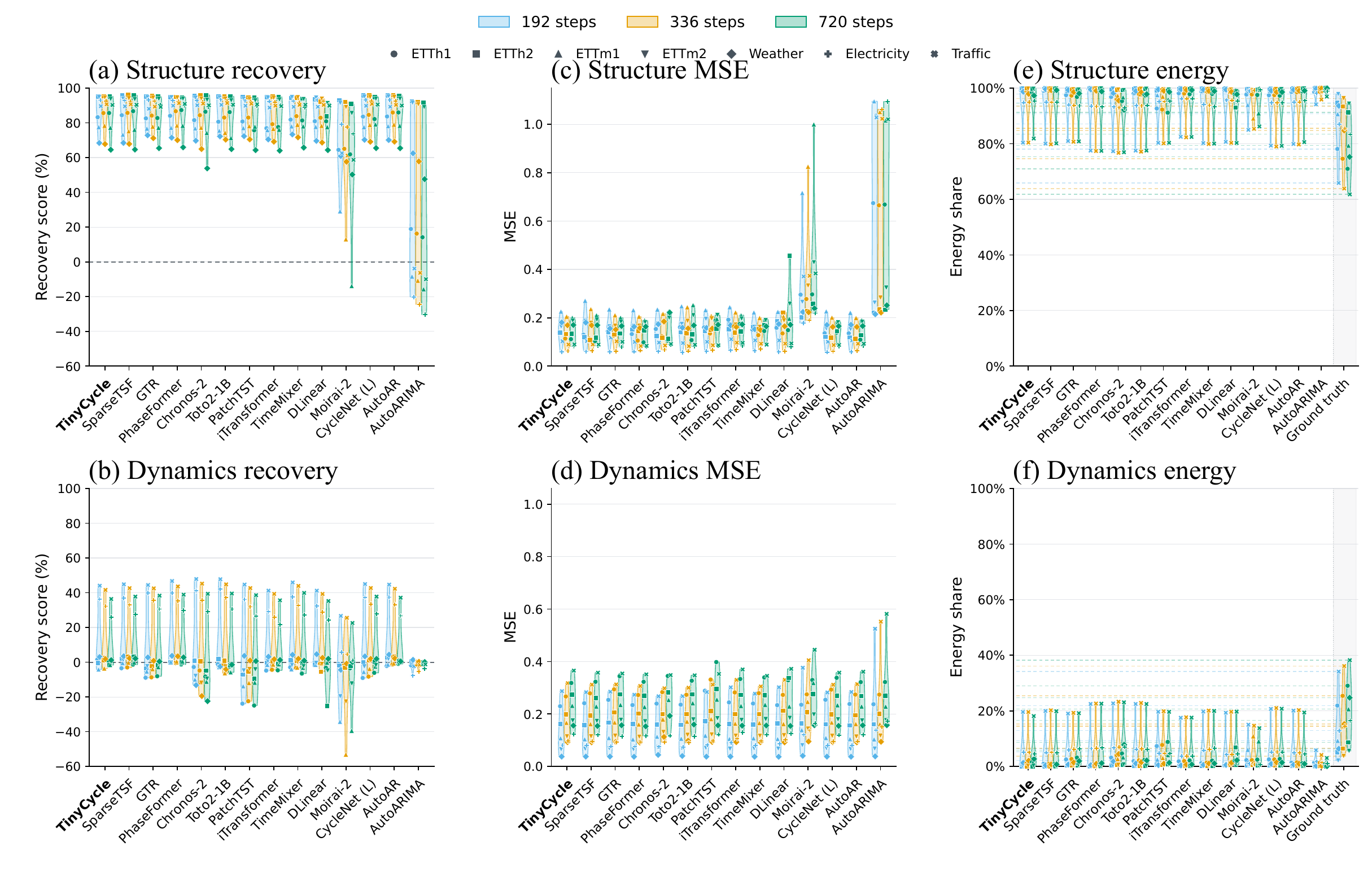}
    \caption{\tcRevision{Six-panel distributions of Structure and Dynamics}, with \tcRevision{fourteen} models in every panel. The top and bottom rows show Structure and Dynamics, respectively. The left column (a,b) shows recovery scores, the middle column (c,d) component MSE, and the right column (e,f) energy shares. Blue, orange, and green consistently denote the 192-, 336-, and 720-step prefixes, while marker shapes distinguish the seven datasets. }
    \label{fig:q2-six-panels}
    \label{fig:q2-recovery-distribution}
    \label{fig:q2-prefix-model-mse}
    \label{fig:q2-body-energy-by-prefix}
    \label{fig:q2-dynamic-energy-by-prefix}
\end{figure}

This section analyses of forecasting distance, performance attribution, and counterexamples. Within the Structure--Dynamics decomposition framework, this section examines the recovery of Structure and Dynamics in model forecasts to analyze the sources and limitations of existing models' performance and explain TinyCycle's effectiveness. Using the error of predicting zero for each Structure or Dynamic component as a reference, we define the recovery score as
\begin{equation}
    \operatorname{Rec}(Z)=1-
    \frac{\sum_{o,h,j}(\widehat Z_{o,h,j}-Z_{o,h,j})^2}
         {\sum_{o,h,j}Z_{o,h,j}^2},
    \qquad Z\in\{S,R\},
    \label{eq:component-recovery-score}
\end{equation}
where $o,h,j$ denote the forecast origin, forecast step, and channel, respectively. For each length, the score is computed over its own range $h=1,\ldots,H$. A higher score indicates better recovery relative to predicting a zero component.

\paragraph{Mismatch between modeling emphasis and error distribution}
\tcRevision{Across the 14 models and seven datasets in Figure~\ref{fig:q2-recovery-distribution}(a,b), mean Structure recovery is 81.0, 80.7, and 78.5\% at the 192-, 336-, and 720-step prefixes, respectively. The corresponding mean Dynamic recovery is 8.6, 7.5, and 5.8\%. Forecasts assign a larger energy share to Structure than the ground truth in 294 of 294 model--dataset--prefix settings (Figure~\ref{fig:q2-six-panels}(e,f)).}

\paragraph{Changes in component MSE across forecast prefixes}
\tcRevision{Figure~\ref{fig:q2-prefix-model-mse}(c,d) shows that Dynamic MSE increases at both prefix transitions in 98 of 98 model--dataset settings. From the 192-step to the 720-step prefix, mean Dynamic MSE changes from 0.145 to 0.243, and mean Structure MSE changes from 0.195 to 0.204.}

\subsection{Sources of Performance Differences Between Models}
\label{sec:near-far-relative-error}
This section further compares the sources of performance differences between models to better explain TinyCycle's advantages over some models and its performance bottlenecks.

\begin{wrapfigure}{R}{0.4\textwidth}
\centering
\includegraphics[width=\linewidth]{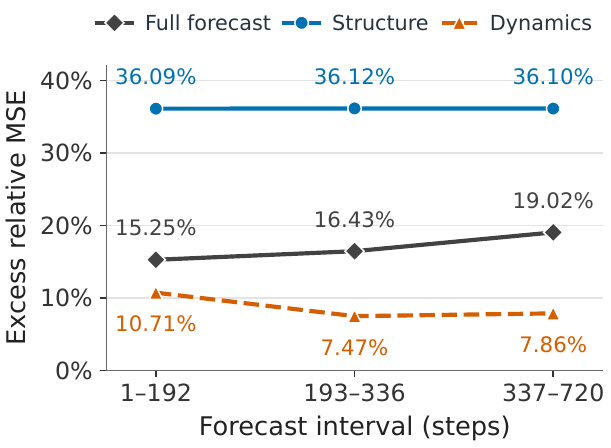}
\caption{Mean excess relative MSE in three forecasting intervals, computed using Equation~\eqref{eq:near-far-relative-error}; lower is better.}
\label{fig:near-far-relative-gap}
\end{wrapfigure}

\begin{figure}[t]
\centering
\includegraphics[width=\linewidth]{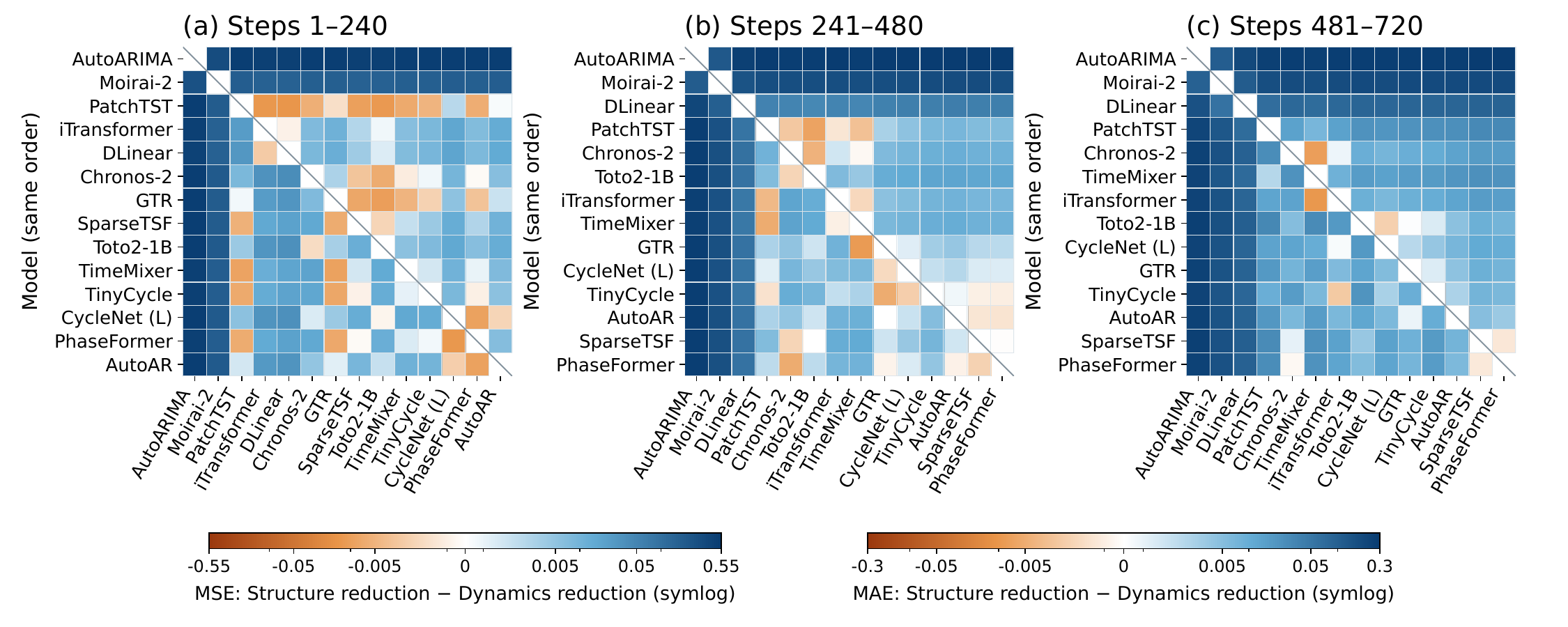}
\caption{\tcRevision{Comparison of component error reductions between models.} The three panels decompose and score successive 240-step segments of the 720-step forecasts. In each panel, both axes use the same model order, sorted by decreasing total MSE. The upper and lower triangles show MSE and MAE comparisons, respectively. Blue indicates a greater reduction in Structure, orange a greater reduction in Dynamics, and white equal reductions. }
\label{fig:q3-pairwise-mse-mae}
\end{figure}

\paragraph{Relative gaps in Structure remain stable, while Dynamic gaps are smaller in the distant interval.}
We first decompose each full 720-step forecast and its ground truth over the entire window, and then score the segments spanning steps 1--192, 193--336, and 337--720. Let $E_{d,m}^{(q)}(I)$ denote the mean squared error over all origins and channels for dataset $d$ and model $m$ in interval $I$, where $q\in\{\mathrm{full},\mathrm{body},\mathrm{dyn}\}$ denotes the full forecast, Structure, and Dynamics, respectively. The mean excess relative MSE in Figure~\ref{fig:near-far-relative-gap} is
\begin{equation}
    G^{(q)}(I)=\frac{100\%}{7\times11}
    \sum_{d=1}^{7}\sum_{m=1}^{11}
    \left[\frac{E_{d,m}^{(q)}(I)}{\min_{m'}E_{d,m'}^{(q)}(I)}-1\right].
    \label{eq:near-far-relative-error}
\end{equation}

The best model is determined separately for each dataset, interval, and metric. Figure~\ref{fig:near-far-relative-gap} shows how relative differences between models vary across forecasting intervals. The mean excess relative MSE for Structure remains essentially stable. The corresponding values for Dynamics are lower. In all three intervals, the average gap from the respective best level is greater for Structure than for Dynamics.

\paragraph{Structure dominates performance differences between models.}
Figure~\ref{fig:q3-pairwise-mse-mae} directly compares the reductions in Structure and Dynamic errors when one model outperforms another. Across the three intervals, Structure MSE decreases more than Dynamic accounting. Some model pairs still achieve most of their error reduction through Dynamics in the near interval. Together with the preceding findings, this indicates that Dynamic recovery has a greater effect in the near term than in the distant term, whereas in the distant term, the effect of recovering Structure largely overshadows that of recovering Dynamics.

\subsection{\tcRevision{Channel Modeling in TinyCycle}}

\tcRevision{The preceding experiments, following works such as \citet{xu2025specialized,patchtst}, primarily focus on channel-independent modeling. Although the Linear layers used in TinyCycle are inherently channel-independent, its core framework is not tied to any specific model architecture. Therefore, with appropriate modifications, TinyCycle can incorporate cross-channel modeling capabilities. In this section, we investigate two approaches to channel modeling from the perspectives of feature engineering and model architecture.}

\paragraph{\tcRevision{Feature Engineering}}
\tcRevision{A simple way to enable cross-channel modeling in Linear models is to construct inter-channel relationships through feature engineering. Specifically, we replace the scalar weight $w_i$ in Eq.~\eqref{eq:tinycycle-recursion} with a channel mapping $A_i$ incorporating a low-rank correction:}
\begin{equation}
    \mbox{\tcRevision{$\displaystyle A_i=w_iI_c+(v_i-w_i)UU^\top,\qquad
\widetilde Z_r=\sum_{i=0}^{Q-1}\widetilde Z_{r-1-i}A_i,$}}
\end{equation}

\tcRevision{here, $I_c$ denotes the $c\times c$ identity matrix, and $U\in\mathbb{R}^{c\times k}$ consists of the top $k$ orthonormal PCA loading vectors obtained from the training set.
This mapping applies the weights $v_i$ within the PCA subspace while retaining $w_i$ in its orthogonal complement.
During fitting, $\mathbf w$ is held fixed, and $\mathbf v$ is estimated by minimizing the one-step-ahead prediction error within the PCA subspace, with shrinkage toward $\mathbf w$. This feature engineering approach enables TinyCycle to capture cross-channel dependencies.}

\paragraph{\tcRevision{Model Architecture}}
\tcRevision{Architectural modifications can have a more profound impact on a model's ability to capture cross-channel dependencies. Specifically, to incorporate channel attention, let the historical look-back length be $H=QP$. For the $j$-th channel at phase $p$, we represent its observations across the previous $Q$ cycles as $\mathbf{u}_{t,j}=(x_{t-P,j},\ldots,x_{t-QP,j})^\top\in\mathbb{R}^{Q}$, where $t=H+p$. A linear projection then transforms this vector into a $d$-dimensional token:}
\begin{equation}
    \mbox{\tcRevision{$\displaystyle \mathbf{e}_{t,j}=\mathbf{W}_e\mathbf{u}_{t,j}+\mathbf{b}_e,
    \quad \mathbf{e}_{t,j}\in\mathbb{R}^{d}.$}}
\end{equation}

\tcRevision{The tokens from all channels are stacked to form $\mathbf{E}_t\in\mathbb{R}^{c\times d}$. Self-attention is then applied along the channel dimension to obtain the enhanced representations $\widetilde{\mathbf{E}}_t$. Finally, a Decoder maps the attention-enhanced $d$-dimensional token of each channel to a scalar Structure prediction at the corresponding phase of the next cycle:}
\begin{equation}
    \mbox{\tcRevision{$\displaystyle \widetilde{Z}_1[p,j]
    =\operatorname{Decoder}(\widetilde{\mathbf{e}}_{t,j})
    \in\mathbb{R}.$}}
\end{equation}

\tcRevision{This yields the Structure predictions for all channels at the given phase $\widetilde{Z}_1[p,:]^\top\in\mathbb{R}^{c\times 1}$. Through this process, the model can effectively integrate cross-channel information before generating Structure.}

\paragraph{\tcRevision{Results}}
\tcRevision{Table~\ref{tab:pems-pca-linear} shows that both feature engineering and architectural modifications improve forecasting performance to varying degrees on datasets with strong cross-channel correlations. In addition, w/o AR denotes a variant that uses channel attention to directly map $H/P$ historical cycles to $L/P$ future cycles, thereby modeling the complete time series directly. Its degraded performance suggests that the Phase-to-Structure modeling paradigm itself contributes to forecasting accuracy. We provide further analysis of this phenomenon in Appendix~\ref{app:phase-to-structure-prove}.}

\begin{table}[t]
\centering
\small
\setlength{\tabcolsep}{3pt}
\caption{\tcRevision{Average test errors on PEMS datasets. Baseline results from the literature are taken from \citet{itransformer}. TinyCycle-f is the Feature Engineering result and TinyCycle-m is the Model Architecture result. Red and blue indicate the best and second-best MSE/MAE values in each row, respectively. }}
\label{tab:pems-pca-linear}
\resizebox{\linewidth}{!}{%
\begin{tabular}{@{}lr|*{14}{r}@{}}
\toprule
& \multicolumn{1}{c|}{\tcRevision{Avg Var Corr}}
& \multicolumn{2}{c}{\shortstack{\tcRevision{TinyCycle-f}}}
& \multicolumn{2}{c}{\shortstack{\tcRevision{TinyCycle-m}}}
& \multicolumn{2}{c}{\tcRevision{w/o AR}}
& \multicolumn{2}{c}{\shortstack{\tcRevision{TinyCycle}}}
& \multicolumn{2}{c}{\tcRevision{PatchTST}}
& \multicolumn{2}{c}{\tcRevision{iTransformer}}
& \multicolumn{2}{c}{\tcRevision{TimesNet}} \\
\cmidrule(lr){3-4}\cmidrule(lr){5-6}\cmidrule(lr){7-8}
\cmidrule(lr){9-10}\cmidrule(lr){11-12}\cmidrule(lr){13-14}\cmidrule(lr){15-16}
\tcRevision{Dataset} & \multicolumn{1}{c|}{\tcRevision{\citep{closer}$\uparrow$}} & \tcRevision{MSE} & \tcRevision{MAE} & \tcRevision{MSE} & \tcRevision{MAE} & \tcRevision{MSE} & \tcRevision{MAE} & \tcRevision{MSE} & \tcRevision{MAE} & \tcRevision{MSE} & \tcRevision{MAE} & \tcRevision{MSE} & \tcRevision{MAE} & \tcRevision{MSE} & \tcRevision{MAE} \\
\midrule
\tcRevision{PEMS03} & \tcRevision{0.840} & \tcRevision{0.133} & \tcRevision{0.242} & \tcRevision{\textcolor{red}{0.101}} & \tcRevision{\textcolor{red}{0.209}} & \tcRevision{\textcolor{blue}{0.106}} & \tcRevision{\textcolor{blue}{0.215}} & \tcRevision{0.146} & \tcRevision{0.254} & \tcRevision{0.180} & \tcRevision{0.291} & \tcRevision{0.113} & \tcRevision{0.222} & \tcRevision{0.147} & \tcRevision{0.248} \\
\tcRevision{PEMS04} & \tcRevision{0.769} & \tcRevision{0.131} & \tcRevision{0.236} & \tcRevision{\textcolor{red}{0.099}} & \tcRevision{\textcolor{red}{0.205}} & \tcRevision{\textcolor{red}{0.099}} & \tcRevision{\textcolor{blue}{0.205}} & \tcRevision{0.154} & \tcRevision{0.260} & \tcRevision{0.195} & \tcRevision{0.307} & \tcRevision{\textcolor{blue}{0.111}} & \tcRevision{0.221} & \tcRevision{0.129} & \tcRevision{0.241} \\
\tcRevision{PEMS07} & \tcRevision{0.800} & \tcRevision{0.123} & \tcRevision{0.227} & \tcRevision{\textcolor{red}{0.074}} & \tcRevision{\textcolor{blue}{0.177}} & \tcRevision{\textcolor{blue}{0.074}} & \tcRevision{\textcolor{red}{0.176}} & \tcRevision{0.143} & \tcRevision{0.248} & \tcRevision{0.211} & \tcRevision{0.303} & \tcRevision{0.101} & \tcRevision{0.204} & \tcRevision{0.124} & \tcRevision{0.225} \\
\tcRevision{PEMS08} & \tcRevision{0.784} & \tcRevision{0.182} & \tcRevision{0.250} & \tcRevision{\textcolor{red}{0.123}} & \tcRevision{\textcolor{red}{0.221}} & \tcRevision{\textcolor{blue}{0.148}} & \tcRevision{0.246} & \tcRevision{0.220} & \tcRevision{0.274} & \tcRevision{0.280} & \tcRevision{0.321} & \tcRevision{0.150} & \tcRevision{\textcolor{blue}{0.226}} & \tcRevision{0.193} & \tcRevision{0.271} \\
\bottomrule
\end{tabular}%
}
\end{table}

\section{Conclusion}
We decompose the true future and forecasting outputs into Structure and Dynamics based on phase repetition and use orthogonality to analyze the sources of MSE. We demonstrate that Structure is the main focus of current models. Motivated by this observation, TinyCycle recursively extends historical Structure through shared cycle coefficients and uses closed-form fitting, achieving performance comparable to state-of-the-art models with extremely few parameters and very low computational cost.

\FloatBarrier
\clearpage
\section*{AI Use Statement}
We used large language models (ChatGPT 6 Astra) for code generation, experimental data analysis, figure generation, manuscript polishing, and translation. We also used LLMs to assist with the proofs in Appendix~\ref{app:prediction-decomposition} and to organize the data presented in the appendices. The experiments in Appendix~\ref{app:model-performance-sources} were designed by an LLM, and we verified their results. All other LLM-generated content was reviewed by the human authors. We take full responsibility for all content of this paper.

\bibliographystyle{iclr2027_conference}
\bibliography{ref}
\appendix
\renewcommand{\topfraction}{0.95}
\renewcommand{\bottomfraction}{0.95}
\renewcommand{\textfraction}{0.05}
\renewcommand{\floatpagefraction}{0.9}
\setcounter{topnumber}{4}
\setcounter{bottomnumber}{4}
\setcounter{totalnumber}{6}
\setlength{\textfloatsep}{9pt plus 2pt minus 2pt}
\setlength{\floatsep}{8pt plus 2pt minus 2pt}
\makeatletter
\setlength{\@fptop}{0pt}
\setlength{\@fpsep}{10pt}
\setlength{\@fpbot}{0pt plus 1fil}
\makeatother
\section{Theoretical Proofs for the Structure--Dynamics Decomposition}
\label{app:prediction-decomposition}

\subsection{Least-Squares Solution for the Shared Profile}
\label{app:phase-projection-rationale}

For a given period $P$, the shared profile assigns the same value to all positions with the same phase, without restricting the shape across different phases.
For a trajectory $Z$, finding its closest shared representation is equivalent to
\begin{equation}
    \min_{s\in\mathbb R^{P\times c}}
    \sum_{j=1}^{c}\sum_{p=0}^{P-1}
    \sum_{h\in\mathcal I_p}(Z_{h,j}-s_{p,j})^2.
    \label{eq:shared-profile-least-squares}
\end{equation}
Each observed phase corresponds to a strictly convex univariate quadratic objective. Setting its derivative to zero gives
\[
    s_{p,j}=\frac{1}{|\mathcal I_p|}\sum_{h\in\mathcal I_p}Z_{h,j}.
\]
This is the phase mean in Eq.~\eqref{eq:phase-state}.
Equal weighting of time points gives equal contributions to observations at the same phase, without requiring independent or Gaussian perturbations,
or equal means and amplitudes across cycles.

For a window containing complete cycles, $L=KP$, arrange each channel as a $K\times P$ matrix.
Let $U$ denote the operator that circularly shifts the entire window by one period. Then
\begin{equation}
    \Pi_P=\frac1K\sum_{r=0}^{K-1}U^r.
    \label{eq:phase-group-average}
\end{equation}
The right-hand side averages the $K$ observations at each phase, each appearing once, and thus extracts the shared component satisfying $UZ=Z$.
This representation preserves phase information and recurring spikes; circular shifts are used only to characterize the subspace on a finite window.
For windows that do not contain an integer number of cycles, Eq.~\eqref{eq:shared-profile-least-squares} is solved directly using the actual number of observations at each phase.

The arithmetic mean provides the shared fit under squared distance and yields a linear orthogonal decomposition into Structure and Dynamics.
The phase median provides the shared fit under absolute distance, but generally yields neither a linear projection nor additive squared errors.
We use the same definition of Structure for MSE and MAE, and compute MAE contributions through symmetric replacement evaluated with the actual loss.
The optimality of the shared representation specifies the decomposition; the predictive value of each component is still determined by its prediction error.

\subsection{Orthogonal Error Decomposition and Gains from Dynamic Recovery}
\label{app:phase-orthogonality-proof}
\label{app:dynamic-recovery-gain-proof}

After grouping positions with the same phase, the corresponding block of $\Pi_P$ is
$\boldsymbol 1\boldsymbol 1^\top/n_p$, where $n_p=|\mathcal I_p|$.
Each block is symmetric and idempotent, so
\[
    \Pi_P^\top=\Pi_P,\qquad \Pi_P^2=\Pi_P,
    \qquad \Pi_P(I-\Pi_P)=0.
\]
Let $e=\widehat Y-Y$. The Structure error $e_S=\Pi_Pe$ and the Dynamic error
$e_R=(I-\Pi_P)e$ then satisfy
\[
    \langle e_S,e_R\rangle
    =\langle e,\Pi_P(I-\Pi_P)e\rangle=0.
\]
Expanding $\|e_S+e_R\|_F^2$ gives Eq.~\eqref{eq:state-error-decomposition}.
The proof allows different numbers of observations across phases and therefore also applies to windows that do not contain an integer number of cycles.
Setting $e=Y$ or $e=\widehat Y$ similarly gives a decomposition of the squared energy of the true or predicted trajectory.

Trajectories that are constant over the window form a subspace of the Structure subspace.
The profile obtained by subtracting the window mean from the Structure sums to zero over the window and is therefore orthogonal to the constant term.
Structure MSE can thus be further decomposed into window-level error and demeaned-profile error; the latter retains deviations in profile magnitude.

\paragraph{Corollary: component recovery scores and gains from Dynamic prediction.}

Let $\langle\cdot\rangle$ denote an equally weighted average over the same error elements, and let
$E_R=\langle(\widehat R-R)^2\rangle$.
The scoring range coincides with the phase-projection window that defines Structure and Dynamics.
When $\langle R^2\rangle>0$, the Dynamic recovery score in Eq.~\eqref{eq:component-recovery-score} is
$\operatorname{Rec}(R)=1-E_R/\langle R^2\rangle$,
with the squared error of a zero prediction for the Dynamic component as the reference.

Setting the model's Dynamic component to zero gives the prediction $\widehat S$.
By orthogonality between the Structure error and the true Dynamic component,
\[
    \operatorname{MSE}(\widehat S,Y)
    =\langle(\widehat S-S)^2\rangle+\langle R^2\rangle.
\]
Subtracting the orthogonal error decomposition of the full prediction gives
\begin{equation}
    \operatorname{MSE}(\widehat S,Y)-\operatorname{MSE}(\widehat Y,Y)
    =\langle R^2\rangle-E_R
    =\langle R^2\rangle\operatorname{Rec}(R).
    \label{eq:dynamic-recovery-gain}
\end{equation}
Thus, a positive Dynamic recovery score is equivalent to a reduction in total MSE from retaining the model's Dynamic component.
The score is normalized by the true Dynamic energy; the relative improvement in total error attributable to Dynamics also depends on the chosen total-error reference.
When the true Dynamic energy is zero, the score is undefined, but the first two differences in the above equation remain defined.

\subsection{Five-Term Orthogonal Decomposition of Level, Profile, and Dynamics}
\label{app:five-part-orthogonality-proof}

For a window containing complete cycles, $L=KP$, let $k=0,\ldots,K-1$ and $p=0,\ldots,P-1$,
and write the sequence in each channel as
\begin{equation}
    x_{k,p}=\mu+u_p+\ell_k+a_kq_p+r_{k,p}.
    \label{eq:performance-source-five-parts}
\end{equation}
Here, $\mu$ is the window mean, $u_p$ is the demeaned average phase profile, and
$\ell_k=P^{-1}\sum_p x_{k,p}-\mu$ is the deviation of each cycle mean from $\mu$.
The true future's $u_p$ is normalized to zero mean and unit root mean square to obtain $q_p$.
The predicted and true sequences share this direction; when the template energy is zero, we set $q=0$.
This direction is used for component-error analysis after prediction is complete.

Let $v_{k,p}=x_{k,p}-\mu-u_p-\ell_k$.
When $q\ne0$, define
\[
    a_k=\frac1P\sum_p v_{k,p}q_p,
    \qquad r_{k,p}=v_{k,p}-a_kq_p;
\]
When $q=0$, set $a_k=0$ and $r_{k,p}=v_{k,p}$.
By the definitions of the means,
\[
    \sum_pu_p=0,\quad \sum_k\ell_k=0,
    \quad \sum_pv_{k,p}=0,\quad \sum_kv_{k,p}=0.
\]
The identity $\sum_kv_{k,p}=0$ implies $\sum_ka_k=0$.
Together with $\sum_pq_p=0$, this ensures that every row and column of $r$ sums to zero.
The projection definition also gives $\sum_pr_{k,p}q_p=0$.

These identities ensure pairwise orthogonality among the constant term, phase profile, cycle level, amplitude modulation, and residual waveform.
Because the predicted and true sequences use the same $q$, the differences between their corresponding components also satisfy these constraints, so the five error terms are pairwise orthogonal.
Structure comprises the first two terms and Dynamics the last three, giving
\[
    E_R=E_{\ell}+E_{aq}+E_r.
\]
The residual-waveform error $E_r$ is a subcomponent of the Dynamic error and retains residuals arising from phase changes and within-cycle trends.

\subsection{MAE Attribution through Symmetric Component Replacement}
\label{app:mae-replacement-proof}

Fix two models $a,b$ and consider the performance improvement from $a$ to $b$.
Let $S_0=\widehat S^{(a)}$, $S_1=\widehat S^{(b)}$,
$R_0=\widehat R^{(a)}$, and $R_1=\widehat R^{(b)}$, and define
$F_{ij}=\operatorname{MAE}(S_i+R_j,Y)$.
The four hybrid outputs use only model predictions; the true future is used for evaluation.
Compute the loss changes for the two orders---replacing Structure first and replacing Dynamics first---and average the two orders equally to obtain
\begin{align}
    G_S&=\tfrac12[(F_{00}-F_{10})+(F_{01}-F_{11})],\\
    G_R&=\tfrac12[(F_{00}-F_{01})+(F_{10}-F_{11})],\\
    G_S+G_R&=F_{00}-F_{11}.
    \label{eq:mae-component-allocation}
\end{align}
The last equality follows by adding the first two equations and canceling the intermediate losses.
This symmetric average allocates the interaction between the two components to both;
an individual contribution can be negative or exceed the total improvement.
If the two models and the ground truth use the same projection and are scored within its window,
replacing MAE in $F_{ij}$ with MSE gives $E_S^{(i)}+E_R^{(j)}$ by orthogonality.
The two contributions then reduce to the respective differences in component errors.

Within Structure, we can further distinguish the window level from the demeaned profile.
Consider four replacement orders: level, profile, Dynamics; profile, level, Dynamics;
Dynamics, level, profile; and Dynamics, profile, level.
In each order, the two Structure components are adjacent, and the sum of their loss changes equals the change from replacing Structure as a whole.
Equally averaging the four orders therefore preserves $G_S$ as the sum of the level and profile contributions.

\subsection{Allocation of Actual MAE and Error Cancellation}
\label{app:mae-cancellation-proof}

For a fixed prediction, define
\[
    A_S=\langle|e_S|\rangle,\qquad
    A_R=\langle|e_R|\rangle,\qquad
    A=\langle|e_S+e_R|\rangle.
\]
Starting from zero error, adding the Structure error first increases the loss by $A_S$,
whereas adding it second increases the loss by $A-A_R$.
Equally averaging the two orders gives the allocation of the actual total MAE:
\begin{equation}
    C_S^{\mathrm{MAE}}=\tfrac12(A_S+A-A_R),\qquad
    C_R^{\mathrm{MAE}}=\tfrac12(A_R+A-A_S).
    \label{eq:actual-mae-allocation}
\end{equation}
The two terms sum to $A$.
The inequality $|e_R|\leq|e_S+e_R|+|e_S|$, together with its counterpart obtained by exchanging the two errors,
gives $A_R\leq A+A_S$ and $A_S\leq A+A_R$, so both allocations are nonnegative.
These allocations differ from the standalone component MAEs $A_S,A_R$.

The triangle inequality also gives the amount of error cancellation,
$K=A_S+A_R-A\geq0$.
The above allocations can be written as $C_S^{\mathrm{MAE}}=A_S-K/2$ and
$C_R^{\mathrm{MAE}}=A_R-K/2$, symmetrically distributing the cancellation.
For any two models $B,T$, when $A_B>0$, define
\begin{equation}
\begin{aligned}
    \Delta_S&=100\frac{A_{S,B}-A_{S,T}}{A_B},\qquad
    \Delta_R=100\frac{A_{R,B}-A_{R,T}}{A_B},\\
    \Delta_K&=100\frac{K_T-K_B}{A_B},\qquad
    \Delta=100\frac{A_B-A_T}{A_B}
           =\Delta_S+\Delta_R+\Delta_K.
\end{aligned}
\label{eq:tsfm-mae-source-gain}
\end{equation}
The last equality follows by subtracting the identities $A_m=A_{S,m}+A_{R,m}-K_m$ for the two models.
$\Delta_S$ and $\Delta_R$ measure improvements in the component errors themselves, while $\Delta_K>0$ indicates greater error cancellation for model $T$.
All three terms retain their signs and use model $B$'s total MAE as their common denominator.
Equation~\eqref{eq:mae-component-allocation} allocates performance gains through hybrid outputs,
whereas this equation directly retains the changes in the two component errors and their cancellation.

\subsection{Structure Error in the Complex Spectrum}
\label{app:complex-spectrum-proof}

On a window containing complete cycles, $L=KP$, define the orthonormally normalized discrete Fourier transform $\mathcal F$.
For the Fourier basis at frequency index $k$, the multiplier in Eq.~\eqref{eq:phase-group-average} is
\[
    \frac1K\sum_{r=0}^{K-1}e^{2\pi\mathrm i kr/K}.
\]
When $k$ is a multiple of $K$, this geometric sum equals $1$; at all other indices, it equals $0$.
The frequency support of the phase-repetition subspace is therefore
$\mathcal H_P=\{0,K,2K,\ldots,(P-1)K\}$.
By Parseval's identity,
\begin{equation}
    E_S=\frac{1}{Lc}\sum_{j=1}^{c}\sum_{k\in\mathcal H_P}
    |\mathcal F(\widehat Y)_{k,j}-\mathcal F(Y)_{k,j}|^2.
\end{equation}
Summing over the complementary set gives $E_R$.
This expression uses the full two-sided spectrum of the original trajectory. The time-domain projection remains valid for windows that do not contain an integer number of cycles,
but cannot be directly replaced by the above discrete harmonic indices.

For a single nonzero frequency, denote the true and predicted coefficients by
$Ae^{\mathrm i\theta}$ and $\widehat A e^{\mathrm i\widehat\theta}$.
Expanding the squared complex modulus and using
$\widehat A^2+A^2-2\widehat AA\cos(\widehat\theta-\theta)
=(\widehat A-A)^2+2\widehat AA[1-\cos(\widehat\theta-\theta)]$ gives
\begin{equation}
    |\widehat A e^{\mathrm i\widehat\theta}-Ae^{\mathrm i\theta}|^2
    =(\widehat A-A)^2+
    2\widehat A A[1-\cos(\widehat\theta-\theta)].
    \label{eq:complex-spectrum-error}
\end{equation}
Magnitude and phase deviations jointly determine the complex spectral error.
When an amplitude is zero, the complex difference is used directly; the DC term is treated as a signed mean error.

\subsection{MSE, MAE, and the Variance of Absolute Errors}
\label{app:error-moments-proof}

If MSE and MAE for task $j$ are computed with equal weights over the same error elements, then
\begin{align}
    V_j&=\operatorname{MSE}_j-\operatorname{MAE}_j^2
        =\operatorname{Var}(|e_j|),\\
    \Delta\overline{\operatorname{MSE}}
        &=\overline{\Delta(\operatorname{MAE}_j^2)}+\overline{\Delta V_j}.
    \label{eq:performance-source-moments}
\end{align}
The first equality follows from $e_j^2=|e_j|^2$ and the variance identity
$\operatorname{Var}(|e_j|)=\langle|e_j|^2\rangle-\langle|e_j|\rangle^2$.
Taking differences between two models in the same direction and averaging with the same task weights gives the second equality.

The mean of the within-task variances of absolute errors differs from macro-averaged MSE minus the square of macro-averaged MAE.
Under equal task weighting, they satisfy
\[
    \overline{\operatorname{MSE}}
    -\bigl(\overline{\operatorname{MAE}}\bigr)^2
    =\overline V+\operatorname{Var}_j(\operatorname{MAE}_j).
\]
The second term on the right arises from differences in MAE across tasks and cannot be counted as within-task error variance.

\section{Theory and Implementation of TinyCycle}
\label{app:tinycycle-analysis}

\subsection{Long-Term Behavior of the Recurrence under Spectral Conditions}
\label{app:tc-dynamics}

Age-weighted soft sharing constrains neither the sum of the weights nor the eigenvalues. The following conclusions about the limit of the recurrence assume that the given coefficients satisfy the spectral conditions.

Fix a channel and a position within a block, and write
$z_r=\widetilde Z_r[p,c]$.
The recurrence in the main text can be expressed as
\begin{equation}
\label{eq:tc-state-space}
v_r=A(w)v_{r-1},
\qquad
v_r=(z_r,z_{r-1},\ldots,z_{r-Q+1})^\top,
\end{equation}
where the companion matrix is
\begin{equation}
\label{eq:tc-companion}
A(w)=
\begin{pmatrix}
w_0&w_1&\cdots&w_{Q-2}&w_{Q-1}\\
1&0&\cdots&0&0\\
0&1&\cdots&0&0\\
\vdots&&\ddots&&\vdots\\
0&0&\cdots&1&0
\end{pmatrix}.
\end{equation}
For $Q=1$, set $A(w)=(w_0)$.
Thus, $z_r=e_1^\top A(w)^r v_0$,
and all forecast horizons share the same dynamical operator.

\begin{tctheorem}[Periodic limit under spectral conditions]
\label{thm:tc-spectral-ssr}
Assume that $\sum_{i=0}^{Q-1}w_i=1$,
that $A(w)$ has a simple eigenvalue at $1$, and that all other eigenvalues have modulus less than $1$.
Then the base predictions of TinyCycle satisfy
\begin{equation}
\label{eq:tc-stable-block}
\widetilde Z_r\longrightarrow S_\infty(X),
\qquad
S_\infty(X)=\sum_{j=0}^{Q-1}\pi_j Z_{-j},
\end{equation}
where
\begin{equation}
\label{eq:tc-pi}
\pi_j=
\frac{\displaystyle\sum_{i=j}^{Q-1}w_i}
     {\displaystyle\sum_{i=0}^{Q-1}(i+1)w_i},
\qquad j=0,\ldots,Q-1.
\end{equation}
There exist $q\in(0,1)$ and $K<\infty$ such that
\begin{equation}
\label{eq:tc-block-rate}
\|\widetilde Z_r-S_\infty(X)\|_F
\le Kq^r
\left(\sum_{j=0}^{Q-1}\|Z_{-j}\|_F^2\right)^{1/2}.
\end{equation}
\end{tctheorem}

\begin{proof}
The constraint on the sum of the weights gives $A\mathbf1=\mathbf1$.
Let $\pi^\top A=\pi^\top$ and $\pi^\top\mathbf1=1$.
Solving for the left eigenvector of the companion matrix entry by entry gives Eq.~\eqref{eq:tc-pi}.
The denominator equals the derivative of the characteristic polynomial of $A$ at $1$
and is nonzero by the simple-root condition.

Define $\Pi=\mathbf1\pi^\top$ and $A_\perp=A-\Pi$. Then
\[
\Pi^2=\Pi,
\qquad A_\perp\Pi=\Pi A_\perp=0,
\qquad \rho(A_\perp)<1.
\]
Hence, for $r\ge1$, we have $A^r=\Pi+A_\perp^r$ and
\begin{equation}
\label{eq:tc-mode-split}
z_r=\underbrace{\pi^\top v_0}_{\text{steady state}}
   +\underbrace{e_1^\top A_\perp^r v_0}_{\text{transient component}}.
\end{equation}
For any $q\in(\rho(A_\perp),1)$, there exists $K<\infty$ such that
$\|A_\perp^r\|_2\le Kq^r$.
Applying this bound to each channel and each position within a block, and then summing,
gives Eqs.~\eqref{eq:tc-stable-block} and~\eqref{eq:tc-block-rate}.
\end{proof}

One attainable set of sufficient conditions is $w_i>0$ and $\sum_iw_i=1$.
In this case, $A$ is a primitive stochastic matrix: its unit eigenvalue is simple, and all other eigenvalues are strictly contractive.
More generally, let
\begin{equation}
\label{eq:tc-characteristic}
p_w(z)=z^Q-\sum_{i=0}^{Q-1}w_i z^{Q-1-i}.
\end{equation}
When the weights sum to $1$, requiring all roots of $p_w(z)/(z-1)$ to satisfy
$|z|<1$ gives the spectral conditions in Theorem~\ref{thm:tc-spectral-ssr}.
These conditions allow negative weights and can therefore represent damped extrapolation.

\paragraph{Finite-window projection and the recurrence limit.}
$S_\infty(X)$ is the limiting profile determined by the history $X$ and the recurrence coefficients,
whereas $\widehat S$ in Eq.~\eqref{eq:phase-state} is the phase projection over a finite prediction window.
When the diagnostic period equals the block length and the window contains $J$ complete predicted blocks,
writing $\widetilde Z_r=S_\infty(X)+D_r$ gives the projected profile
\begin{equation}
\label{eq:tc-finite-state}
\frac1J\sum_{r=1}^{J}\widetilde Z_r
=S_\infty(X)+\frac1J\sum_{r=1}^{J}D_r.
\end{equation}
Thus, Structure over a finite window may still include the average contribution of transients.
Under the conditions of Theorem~\ref{thm:tc-spectral-ssr}, as the window moves farther into the future,
this contribution vanishes with the decay of $D_r$.
A weight sum of $1$ ensures that repeating profiles are fixed points, while the spectral conditions further ensure convergence of the recurrence to such a profile.

\subsection{Age-Weighted Soft Sharing and Two-Stage Fitting}
\label{app:tc-sharing}
\label{app:tc-fitting}

\paragraph{Age weights and the shared center.}
For the age weights in Eq.~\eqref{eq:tinycycle-soft-sharing}, write $a=(a_0,\ldots,a_{Q-1})^\top$ and $A_a=\sum_i a_i$.
The corresponding difference-penalty matrix is
\begin{align}
    D_Q=A_a\operatorname{diag}(a)-aa^\top,
    \qquad R_Q=D_Q/\kappa_Q,\notag\\
    \kappa_Q=\max\!\left(\frac{\operatorname{tr}(D_Q)}{Q},10^{-12}\right),
    \label{eq:tc-sharing-matrix}
\end{align}
Then $w^\top R_Qw=\Omega_Q(w)$.
For $Q>1$, the mean diagonal entry of the normalized matrix is $1$; for $Q=1$, we directly set $R_1=0$.

This form is also equivalent to drawing the coefficients toward a center jointly determined by them:
\begin{align}
    \sum_{i<k}a_i a_k(w_i-w_k)^2
    &=A_a\min_m\sum_i a_i(w_i-m)^2,\notag\\
    m^\star&=\frac{\sum_i a_iw_i}{A_a}.
    \label{eq:tc-sharing-center}
\end{align}
The shared center $m^\star$ is eliminated algebraically and does not need to be stored separately.
The regularization term is zero for a constant coefficient vector. The penalty therefore constrains differences without prespecifying the common center as zero or $1/Q$.

\paragraph{Training time points and cycle coefficients.}
Let $x_{t,j}$ be the observation standardized using training-set statistics,
and let $s_j$ be the unbiased standard deviation of channel $j$ in that training segment, with a lower bound of $10^{-4}$.
Using the regression vector in Eq.~\eqref{eq:tinycycle-fit}, denote the set of training time points by $\mathcal T$;
the sampling rule is given in Appendix~\ref{app:tc-configuration}. The regression statistics and scale are
\begin{align}
    G=\sum_{t\in\mathcal T,j}s_j^{-2}u_{t,j}u_{t,j}^\top,
    \qquad b=\sum_{t\in\mathcal T,j}s_j^{-2}u_{t,j}x_{t,j},\notag\\
    \rho=\max\!\left(\frac{\operatorname{tr}(G)}{Q},10^{-12}\right).
    \label{eq:tc-training-statistics}
\end{align}
The solution to Eq.~\eqref{eq:tinycycle-fit} satisfies
\begin{equation}
    (G+\lambda\rho R_Q)\widehat w=b.
    \label{eq:tc-soft-sharing-solve}
\end{equation}
The implementation uses double precision and a pseudoinverse when the linear system is singular or its numerical solution is unreliable.
Neither the window-mean correction nor the boundary correction enters the objective at this stage.
For fixed $P,Q,\lambda$, fitting the cycle coefficients is independent of the forecast horizon.

\paragraph{Mean correction and the boundary coefficient.}
Both the mean and the boundary features use only the selected $H=QP$ steps of history.
Let $\mu_X=H^{-1}\sum_{h=1}^{H}x_h$, and write the $r$th base predicted block as
$\widetilde Z_r=\sum_{i=0}^{Q-1}\kappa_{r,i}Z_{-i}$, where $\kappa_{r,i}$ are the weights obtained by unrolling the recurrence.
With mean correction enabled, the predicted block becomes
\begin{equation}
    \widetilde Z_r+\left(1-\sum_{i=0}^{Q-1}\kappa_{r,i}\right)\mu_X
    =\mu_X+\sum_{i=0}^{Q-1}\kappa_{r,i}(Z_{-i}-\mu_X).
    \label{eq:tc-mean-equivalence}
\end{equation}
This is equivalent to subtracting the input mean, applying the same recurrence, and adding the mean back; it neither changes channel scales nor adds coefficients.
If the fitted weights satisfy $\sum_iw_i=1$ exactly, the unrolled weights sum to $1$ at every step and this correction is zero.
If the spectral radius of the recurrence is less than $1$, the base prediction tends to zero, whereas the prediction with mean correction tends to $\mu_X$.

Let $f_0(X)$ denote the prediction including the optional mean correction but excluding the boundary term.
Denote the part of Eq.~\eqref{eq:tinycycle-boundary} that does not contain $g$ by the boundary feature $\Phi(X)_h$.
With $\widehat w$ fixed, fit the scalar gain over the set $\mathcal W$ of complete training windows:
\begin{equation}
    \widehat g=\operatorname{clip}_{[0,1]}
    \frac{\sum_{(X,Y)\in\mathcal W}\langle Y-f_0(X),\Phi(X)\rangle_F}
         {\sum_{(X,Y)\in\mathcal W}\|\Phi(X)\|_F^2}
    \label{eq:tc-boundary-fit}
\end{equation}
Here, $\operatorname{clip}_{[0,1]}$ clips the result to $[0,1]$; if the denominator does not exceed $10^{-30}$, we set $\widehat g=0$.
This stage directly uses the multistep residuals of the standardized windows, without further weighting by $s_j$.
The final output is $f_0(X)+\widehat g\Phi(X)$, and every model stores $g$, even if its fitted value is zero.
The boundary term is not fed back into subsequent blocks, and
\begin{equation}
    \|\widehat g\Phi(X)_h\|_2
    \le\|d_X\|_2\exp\!\left(-\frac{h}{\tau P}\right)\longrightarrow0,
    \label{eq:tc-boundary-limit}
\end{equation}
It therefore supplements near-term offsets without changing the limit determined by the base prediction and mean correction.

\subsection{Computation and Acceleration}
\label{app:tc-cost}

Let $J=\lceil L/P\rceil$. Direct blockwise recurrence costs $O(JQPc)$ operations.
The implementation first unrolls the recurrence into a kernel $\kappa\in\mathbb R^{J\times Q}$ acting on historical blocks,
and then generates the outputs for all channels simultaneously.
Constructing this kernel recursively from $Q$ basis vectors costs $O(JQ^2)$ operations.
Applying it to a single window costs $O(JQPc)$, with an additional $O(Hc+Lc)$ for the mean and boundary corrections.
All windows in the same batch share this kernel.

With $M=|\mathcal T|$ training time points in the first stage,
accumulating the $Q\times Q$ matrix $G$ costs $O(McQ^2)$ operations.
Constructing the sharing penalty costs $O(Q^2)$, and solving the regularized linear system costs $O(Q^3)$.
The second stage generates predictions for $|\mathcal W|$ complete training windows,
then accumulates the two inner products in Eq.~\eqref{eq:tc-boundary-fit} and solves for one scalar.

For a batch size of $B_{\mathrm{batch}}$, the working memory for the prediction kernel and batched prediction is
$O(Q^2+JQ+B_{\mathrm{batch}}(H+L)c)$.

\subsection{Training Sampling and Shared Configurations}
\label{app:tc-configuration}
\label{app:tinycycle-configuration}
\label{app:tinycycle-current}

The original shared configurations of TinyCycle use the search space in Table~\ref{tab:tinycycle_search_space}, with one hyperparameter configuration selected jointly across the four forecast horizons for each dataset. The original number of historical cycles satisfies $1\leq Q\leq\min(29,\lfloor720/P\rfloor)$.

\begin{table}[htbp]
    \centering
    \small
    \caption{Search space and fitting settings for the original shared configurations of TinyCycle.}
    \label{tab:tinycycle_search_space}
    \renewcommand{\arraystretch}{1.15}
\fontsize{8}{9}\selectfont
\setlength{\tabcolsep}{2.3pt}
\begin{tabular}{@{}lc@{}}
        \toprule
        Setting & Values or rule \\
        \midrule
        Forecast horizon $L$ & $\{96,192,336,720\}$ \\
        Period length $P$ & $\{4,8,24,96\}$ \\
        Sharing strength $\lambda$ & $0,0.001,0.003,0.01,0.03,0.1,0.3,$  $1,3,10,30,100,300,1000,3000,10000$ \\
        Age weights & $a_i=((i+1)/Q)^2$, indexed from recent to distant \\
        Window-mean correction $\eta$ & $0$ or $1$ \\
        Boundary decay scale $\tau$ & $\{1,3,7,14,28\}$ cycles \\
        Boundary gain $g$ & Fitted on the training set and constrained to $[0,1]$ \\
        Weight sum and signs & No constraint on the weight sum or nonnegativity \\
        Stored fitted coefficients & $Q$ cycle coefficients and one boundary gain, totaling $Q+1\leq30$ \\
        \bottomrule
    \end{tabular}
\end{table}

\paragraph{Training sampling.}
The training sequence is indexed from zero and has length $T_{\mathrm{train}}$.
For a fixed $P$, let
\(
    r_P=P\lfloor720/P\rfloor.
\)
The candidate time points for fitting the cycle coefficients are $t=r_P,\ldots,T_{\mathrm{train}}-1$;
the candidate origins for fitting the boundary gain are $t=r_P,\ldots,T_{\mathrm{train}}-L$,
with each window using history $[t-QP,t)$ and future $[t,t+L)$.
Each set is sampled at evenly spaced positions, rounded to the nearest integer, and deduplicated. When there are more than 4096 positions, at most 4096 are retained; otherwise, all are retained.
This gives the time-point set $\mathcal T$ and complete-window set $\mathcal W$, respectively, both retaining all channels.
Different values of $Q$ for the same period length share candidate training targets, and the target values in both stages lie within the training interval.

Standardization parameters are estimated only from the training interval, and the validation set is used only for hyperparameter selection.
After selection, fitting still uses only the training set; validation data are not incorporated into training.

\section{Additional Material for the Preliminary Experiments}
\label{app:pre_exp_add}

\subsection{Statistical Protocol and Results for Periodic Association}
\label{app:periodic-association}

\paragraph{Degree of periodic repetition.}
For an output $Z\in\{Y,\widehat Y\}$, define
\begin{equation}
    C^{Z}_{i,h}=\frac{1}{|\mathcal C|}\sum_{j\in\mathcal C}
    \left|\operatorname{Corr}_{o}(X_{o,i,j},Z_{o,h,j})\right|,
    \qquad \widetilde C^{Z}_{i,h}=C^{Z}_{i,h}-\frac1L\sum_{s=1}^{L}C^{Z}_{i,s},
\end{equation}
Here, $o$ is the forecast origin, $i$ is the historical position, $h$ is the output step, and $\mathcal C$ is the set of channels for which the correlation is defined.
The absolute value is taken within each channel before averaging across channels, preventing cancellation between opposite directions.
For each input position, apply the same phase projection along the output steps to compute
\begin{equation}
    \eta_P(Z)=\frac{\|\widetilde C^{Z}\Pi_P\|_F^2}
    {\|\widetilde C^{Z}\|_F^2}.
    \label{eq:association-periodicity}
\end{equation}
Here, $\Pi_P$ acts on the output axis of the correlation matrix.
The row means have been removed, so a constant background does not contribute to the numerator.

The most recent 336 historical positions are used as a common reference, and the daily period $P$ is specified by the sampling interval.
The proportion is computed for each model before equally weighted aggregation over models and datasets; repeated references to the same true future are not counted as additional samples.
The signed sensitivity analysis retains the sign of Pearson correlation before averaging across channels
to examine the effect of rectifying alternating positive and negative correlations by taking absolute values.
For the sensitivity analysis with window-mean removal, the means of the model's actual input window and the 720-step output are subtracted separately for each origin and channel, after which the most recent 336 historical positions are retained to recompute the correlation matrix.
For the sensitivity analysis removing linear variation from correlation maps, a line is fitted to and subtracted from each row along the output steps before computing Eq.~\eqref{eq:association-periodicity}.
This examines the effect of slowly varying backgrounds in the maps; it does not amount to refitting models on detrended original time series.
Under this protocol, the mean proportions for the models and the true future are 89.54\% and 84.08\%, respectively.

\begin{table}[htbp]
\centering
\small
\caption{Fraction of periodic recurrence in history--output association maps over all valid test forecast origins (\%).}
\label{tab:periodic-association}
\fontsize{9}{10}\selectfont
\setlength{\tabcolsep}{2.3pt}
\begin{tabular}{@{}l*{6}{c}@{}}
\toprule
 & & \multicolumn{2}{c}{Raw absolute correlation} & Model & Model & Model \\
Dataset & $P$ & True future & Model & Signed & Demeaned & Periodic amplitude \\
\midrule
ETTh1 & 24 & 89.60 & 96.87 & 98.64 & 94.16 & 0.131 \\
ETTh2 & 24 & 29.10 & 74.38 & 73.83 & 65.53 & 0.062 \\
ETTm1 & 96 & 93.53 & 90.15 & 90.48 & 86.75 & 0.148 \\
ETTm2 & 96 & 34.43 & 67.00 & 66.95 & 51.46 & 0.060 \\
Weather & 144 & 34.35 & 78.58 & 84.92 & 57.41 & 0.070 \\
Electricity & 24 & 99.02 & 99.28 & 99.74 & 99.06 & 0.203 \\
Traffic & 24 & 94.52 & 95.23 & 98.91 & 95.09 & 0.177 \\
\bottomrule
\end{tabular}
\end{table}

For the original absolute-correlation maps, the mean proportions for the models and the true future are 85.93\% and 67.79\%, respectively; the model proportion exceeds one half in 73/77 settings.
After demeaning using the actual input window, the mean proportions for the models and the paired true future are 78.50\% and 79.76\%, respectively;
when the history is also demeaned over the common 336 steps, they are 79.01\% and 80.83\%.
Under the signed protocol, the mean proportions for the models and the true future in the original windows are 87.64\% and 70.04\%, respectively;
after window-mean removal using the actual input, they are 88.00\% and 88.20\%.

\subsection{Visual Comparison with Moving-Average Decomposition}
\label{app:ma-decomposition-comparison}

\begin{figure}[htbp]
    \centering
    \includegraphics[width=\linewidth]{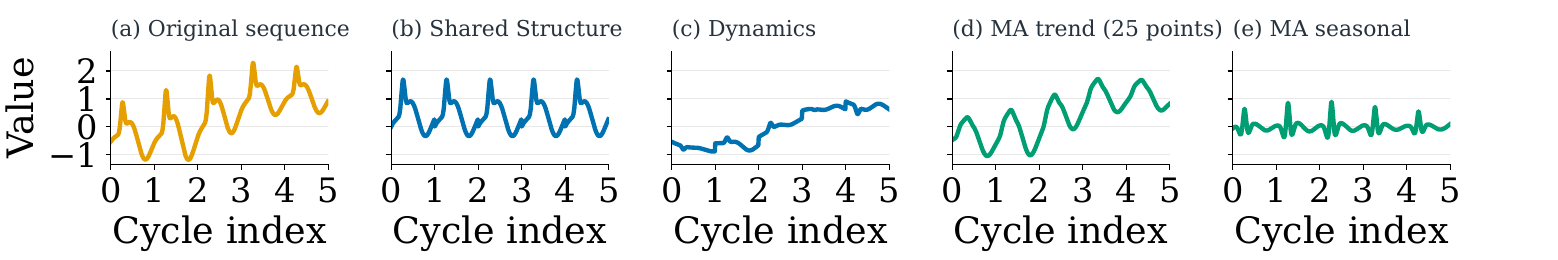}
    \caption{Comparison of the Structure--Dynamics and MA decompositions of the same analytical trajectory. From left to right, (a) is the true trajectory in Figure~\ref{fig:prediction-decomposition}; (b--c) show Structure and Dynamics; and (d--e) show the trend and seasonal component obtained with a 25-point moving average. All panels use the same axis scales and display five consecutive cycles.}
    \label{fig:ma-decomposition-comparison}
\end{figure}

Figure~\ref{fig:ma-decomposition-comparison} uses the same true analytical trajectory as Figure~\ref{fig:prediction-decomposition}, comprising five cycles with 96 points per cycle, and decomposes it into Structure and Dynamics using Eq.~\eqref{eq:phase-state}.
The moving-average (MA) decomposition extracts the trend with a centered 25-point average, repeating each endpoint 12 times for padding; the seasonal component is the original trajectory minus the trend~\citep{autoformer}.
In both decompositions, adding the two components recovers the original trajectory.

Structure retains recurring spikes, while level changes across cycles enter the Dynamic component. Because the 25-point MA window is shorter than the 96-point period, the trend still retains broad periodic fluctuations, while spikes appear mainly in the seasonal component.
The two decompositions partition the trajectory according to sharing across cycles and the local smoothing scale, respectively.

\section{Complete Experimental Results}
\label{app:main-results}
\begin{table}[htbp]
\centering
\footnotesize
\caption{Per-task MSE and MAE. Red and blue indicate the best and second-best values within TinyCycle, MixLinear, SparseTSF, and TimeBase, respectively. Underlining marks the top three ranks among all \tcRevision{fourteen models. MixLinear, SparseTSF, TimeBase and CycleNet are implemented on 13490F CPUs with TinyCycle and other baselines are from \citet{timebase,phaseformer}.}}
\label{tab:eight_models_per_task}
\renewcommand{\arraystretch}{0.96}
\setlength{\aboverulesep}{0.3pt}
\setlength{\belowrulesep}{0.5pt}
\fontsize{4.2}{6}\selectfont
\setlength{\tabcolsep}{1.75pt}
\begin{tabular}{@{}lc*{28}{c}@{}}
\toprule
\multirow{2}{*}{Dataset} & \multirow{2}{*}{$H$} & \multicolumn{2}{c}{TinyCycle} & \multicolumn{2}{c}{MixLinear} & \multicolumn{2}{c}{SparseTSF} & \multicolumn{2}{c}{TimeBase} & \multicolumn{2}{c}{\tcRevision{CycleNet (L)}} & \multicolumn{2}{c}{PatchTST} & \multicolumn{2}{c}{iTransformer} & \multicolumn{2}{c}{TimeMixer} & \multicolumn{2}{c}{DLinear} & \multicolumn{2}{c}{GTR} & \multicolumn{2}{c}{PhaseFormer} & \multicolumn{2}{c}{Chronos-2} & \multicolumn{2}{c}{Moirai-2} & \multicolumn{2}{c}{Toto2-1B} \\
\cmidrule(lr){3-4}\cmidrule(lr){5-6}\cmidrule(lr){7-8}\cmidrule(lr){9-10}\cmidrule(lr){11-12}\cmidrule(lr){13-14}\cmidrule(lr){15-16}\cmidrule(lr){17-18}\cmidrule(lr){19-20}\cmidrule(lr){21-22}\cmidrule(lr){23-24}\cmidrule(lr){25-26}\cmidrule(lr){27-28}\cmidrule(lr){29-30}
 &  & MSE & MAE & MSE & MAE & MSE & MAE & MSE & MAE & \tcRevision{MSE} & \tcRevision{MAE} & MSE & MAE & MSE & MAE & MSE & MAE & MSE & MAE & MSE & MAE & MSE & MAE & MSE & MAE & MSE & MAE & MSE & MAE \\
\midrule
\multirow{5}{*}{ETTh1}
 & 96 & \textcolor{blue}{\underline{0.353}} & 0.393 & \textcolor{red}{\underline{0.352}} & \textcolor{red}{0.383} & 0.362 & 0.389 & 0.367 & \textcolor{blue}{0.383} & \tcRevision{0.378} & \tcRevision{0.401} & 0.379 & 0.410 & 0.395 & 0.426 & 0.408 & 0.429 & 0.395 & 0.419 & 0.381 & 0.409 & \underline{0.360} & 0.386 & 0.362 & \underline{0.370} & 0.376 & \underline{0.376} & 0.374 & \underline{0.370} \\
 & 192 & \textcolor{red}{\underline{0.386}} & 0.416 & \textcolor{blue}{\underline{0.397}} & 0.425 & 0.402 & \textcolor{blue}{0.411} & \underline{0.399} & \textcolor{red}{\underline{0.406}} & \tcRevision{0.416} & \tcRevision{0.425} & 0.417 & 0.435 & 0.429 & 0.449 & 0.435 & 0.444 & 0.439 & 0.450 & 0.420 & 0.434 & 0.406 & 0.411 & 0.407 & \underline{0.401} & 0.426 & 0.406 & 0.420 & \underline{0.400} \\
 & 336 & \textcolor{red}{\underline{0.406}} & \textcolor{blue}{0.433} & \textcolor{blue}{\underline{0.412}} & 0.434 & \underline{0.432} & \textcolor{red}{0.427} & 0.441 & 0.433 & \tcRevision{0.451} & \tcRevision{0.448} & 0.444 & 0.455 & 0.493 & 0.493 & 0.464 & 0.462 & 0.467 & 0.470 & 0.445 & 0.449 & 0.443 & 0.436 & 0.436 & \underline{0.421} & 0.471 & \underline{0.425} & 0.448 & \underline{0.417} \\
 & 720 & 0.431 & 0.468 & \textcolor{red}{\underline{0.423}} & \textcolor{blue}{0.456} & \textcolor{blue}{\underline{0.426}} & \textcolor{red}{0.446} & 0.461 & 0.465 & \tcRevision{0.477} & \tcRevision{0.482} & 0.468 & 0.484 & 0.674 & 0.598 & 0.463 & 0.477 & 0.512 & 0.524 & 0.478 & 0.480 & \underline{0.421} & \underline{0.443} & 0.451 & 0.449 & 0.509 & \underline{0.446} & 0.434 & \underline{0.430} \\
 & \textit{Avg.} & \textcolor{red}{\underline{0.394}} & 0.427 & \textcolor{blue}{\underline{0.396}} & 0.425 & \underline{0.406} & \textcolor{red}{0.418} & 0.417 & \textcolor{blue}{0.422} & \tcRevision{0.430} & \tcRevision{0.439} & 0.427 & 0.446 & 0.498 & 0.492 & 0.443 & 0.453 & 0.453 & 0.466 & 0.431 & 0.443 & 0.407 & 0.419 & 0.414 & \underline{0.410} & 0.446 & \underline{0.413} & 0.419 & \underline{0.404} \\
\midrule
\multirow{5}{*}{ETTh2}
 & 96 & \textcolor{red}{0.283} & \textcolor{red}{0.336} & 0.286 & \textcolor{blue}{0.341} & \textcolor{blue}{0.284} & 0.342 & 0.300 & 0.354 & \tcRevision{\underline{0.272}} & \tcRevision{0.338} & \underline{0.278} & 0.341 & 0.306 & 0.362 & 0.310 & 0.374 & 0.323 & 0.382 & \underline{0.278} & 0.346 & \tcRevision{0.283} & 0.344 & 0.290 & \underline{0.322} & 0.295 & \underline{0.327} & 0.288 & \underline{0.318} \\
 & 192 & \tcRevision{0.342} & \textcolor{red}{0.375} & \textcolor{blue}{\underline{0.341}} & 0.378 & \textcolor{red}{\underline{0.339}} & \textcolor{blue}{0.377} & 0.349 & 0.389 & \tcRevision{\underline{0.334}} & \tcRevision{0.381} & 0.345 & 0.383 & 0.403 & 0.419 & 0.353 & 0.398 & 0.408 & 0.432 & 0.370 & 0.401 & 0.344 & 0.383 & 0.364 & \underline{0.372} & 0.365 & \underline{0.372} & 0.365 & \underline{0.368} \\
 & 336 & 0.369 & 0.400 & \textcolor{red}{\underline{0.358}} & \textcolor{red}{\underline{0.396}} & \textcolor{blue}{\underline{0.360}} & \textcolor{blue}{\underline{0.398}} & 0.372 & 0.412 & \tcRevision{\underline{0.362}} & \tcRevision{0.408} & 0.370 & 0.407 & 0.460 & 0.458 & 0.381 & 0.418 & 0.495 & 0.488 & 0.385 & 0.421 & \tcRevision{0.367} & 0.405 & 0.379 & \underline{0.395} & 0.403 & 0.404 & 0.400 & 0.398 \\
 & 720 & \underline{0.391} & 0.427 & \textcolor{blue}{\underline{0.381}} & \textcolor{blue}{0.424} & \textcolor{red}{\underline{0.379}} & \textcolor{red}{\underline{0.423}} & 0.402 & 0.448 & \tcRevision{0.415} & \tcRevision{0.449} & 0.403 & 0.440 & 0.433 & 0.463 & 0.433 & 0.456 & 0.833 & 0.646 & 0.411 & 0.446 & 0.419 & 0.450 & 0.396 & \underline{0.423} & 0.427 & 0.430 & 0.407 & \underline{0.418} \\
 & \textit{Avg.} & \tcRevision{0.346} & \textcolor{red}{0.385} & \textcolor{blue}{\underline{0.342}} & \textcolor{blue}{0.385} & \textcolor{red}{\underline{0.340}} & 0.385 & 0.356 & 0.401 & \tcRevision{\underline{0.346}} & \tcRevision{0.394} & 0.349 & 0.393 & 0.401 & 0.426 & 0.369 & 0.412 & 0.515 & 0.487 & 0.361 & 0.403 & 0.353 & 0.395 & 0.357 & \underline{0.378} & 0.372 & \underline{0.384} & 0.365 & \underline{0.376} \\
\midrule
\multirow{5}{*}{ETTm1}
 & 96 & \textcolor{red}{0.307} & \textcolor{red}{0.351} & 0.325 & 0.358 & 0.366 & 0.393 & \textcolor{blue}{0.321} & \textcolor{blue}{0.353} & \tcRevision{0.315} & \tcRevision{0.359} & \underline{0.297} & 0.352 & 0.319 & 0.371 & 0.326 & 0.369 & 0.315 & 0.359 & \underline{0.293} & 0.349 & \underline{0.298} & 0.344 & 0.304 & \underline{0.319} & 0.331 & \underline{0.330} & 0.303 & \underline{0.313} \\
 & 192 & \textcolor{red}{\underline{0.334}} & \textcolor{blue}{0.366} & 0.381 & 0.400 & 0.377 & 0.397 & \textcolor{blue}{0.339} & \textcolor{red}{\underline{0.364}} & \tcRevision{\underline{0.336}} & \tcRevision{0.369} & 0.337 & 0.376 & 0.349 & 0.389 & 0.358 & 0.389 & 0.347 & 0.381 & \tcRevision{0.336} & 0.371 & \underline{0.331} & 0.364 & 0.367 & \underline{0.357} & 0.393 & 0.366 & 0.374 & \underline{0.351} \\
 & 336 & \textcolor{red}{\underline{0.362}} & \textcolor{blue}{0.383} & 0.397 & 0.407 & 0.398 & 0.408 & \textcolor{blue}{0.368} & \textcolor{red}{\underline{0.381}} & \tcRevision{\underline{0.365}} & \tcRevision{0.386} & \tcRevision{0.366} & 0.396 & 0.382 & 0.410 & 0.383 & 0.406 & 0.373 & 0.394 & 0.369 & 0.391 & \underline{0.359} & \underline{0.381} & 0.404 & 0.383 & 0.443 & 0.396 & 0.424 & \underline{0.379} \\
 & 720 & \textcolor{blue}{\underline{0.415}} & 0.415 & \textcolor{red}{\underline{0.413}} & \textcolor{red}{\underline{0.410}} & 0.439 & 0.427 & 0.422 & \textcolor{blue}{\underline{0.410}} & \tcRevision{\underline{0.410}} & \tcRevision{\underline{0.412}} & 0.422 & 0.422 & 0.448 & 0.448 & 0.474 & 0.453 & 0.424 & 0.425 & 0.435 & 0.428 & \tcRevision{0.417} & \tcRevision{0.413} & 0.480 & 0.429 & 0.524 & 0.438 & 0.494 & 0.420 \\
 & \textit{Avg.} & \textcolor{red}{\underline{0.355}} & \textcolor{blue}{0.379} & 0.379 & 0.394 & 0.395 & 0.406 & \textcolor{blue}{0.363} & \textcolor{red}{0.377} & \tcRevision{0.356} & \tcRevision{0.381} & \underline{0.356} & 0.387 & 0.375 & 0.405 & 0.385 & 0.404 & 0.365 & 0.390 & 0.358 & 0.385 & \underline{0.351} & \underline{0.376} & 0.389 & \underline{0.372} & 0.423 & 0.383 & 0.399 & \underline{0.366} \\
\midrule
\multirow{5}{*}{ETTm2}
 & 96 & \textcolor{red}{0.172} & \textcolor{red}{0.258} & \textcolor{blue}{0.200} & \textcolor{blue}{0.278} & 0.211 & 0.292 & 0.224 & 0.292 & \tcRevision{\underline{0.160}} & \tcRevision{\underline{0.249}} & \underline{0.165} & 0.256 & 0.182 & 0.276 & 0.169 & 0.261 & 0.178 & 0.273 & 0.170 & 0.260 & 0.170 & 0.260 & \underline{0.169} & \underline{0.235} & 0.188 & \tcRevision{0.251} & \tcRevision{0.169} & \underline{0.233} \\
 & 192 & \textcolor{red}{\underline{0.224}} & \textcolor{red}{\tcRevisionHighlight{0.294}} & \textcolor{blue}{0.251} & \textcolor{blue}{0.317} & 0.252 & 0.318 & 0.262 & 0.319 & \tcRevision{\underline{0.216}} & \tcRevision{\underline{0.290}} & \underline{0.217} & 0.294 & 0.249 & 0.320 & \tcRevision{0.231} & 0.304 & 0.282 & 0.359 & 0.232 & 0.303 & 0.233 & 0.301 & 0.243 & \underline{0.287} & 0.280 & 0.309 & 0.239 & \underline{0.281} \\
 & 336 & \textcolor{red}{\underline{0.274}} & \textcolor{red}{\underline{0.327}} & \textcolor{blue}{0.294} & \textcolor{blue}{0.345} & 0.295 & 0.346 & 0.304 & 0.348 & \tcRevision{\underline{0.267}} & \tcRevision{\underline{0.324}} & \underline{0.270} & \tcRevision{0.329} & 0.303 & 0.355 & 0.283 & 0.338 & 0.296 & 0.359 & 0.286 & 0.338 & \tcRevision{0.281} & 0.334 & 0.309 & 0.332 & 0.393 & 0.369 & 0.302 & \underline{0.324} \\
 & 720 & \textcolor{red}{0.362} & \textcolor{red}{0.381} & 0.366 & \textcolor{blue}{0.385} & \textcolor{blue}{0.365} & 0.389 & 0.375 & 0.396 & \tcRevision{\underline{0.357}} & \tcRevision{0.385} & \underline{0.352} & \underline{0.381} & 0.376 & 0.402 & \tcRevision{0.358} & 0.386 & 0.414 & 0.433 & 0.360 & 0.392 & \underline{0.353} & \underline{0.381} & 0.393 & 0.388 & 0.507 & 0.435 & 0.389 & \underline{0.380} \\
 & \textit{Avg.} & \textcolor{red}{\underline{0.258}} & \textcolor{red}{0.315} & \textcolor{blue}{0.278} & \textcolor{blue}{0.331} & 0.281 & 0.336 & 0.291 & 0.338 & \tcRevision{\underline{0.250}} & \tcRevision{\underline{0.312}} & \underline{0.251} & \tcRevision{0.315} & 0.278 & 0.338 & 0.260 & 0.322 & 0.293 & 0.356 & 0.262 & 0.323 & \tcRevision{0.259} & 0.319 & 0.278 & \underline{0.310} & 0.342 & 0.341 & 0.275 & \underline{0.305} \\
\midrule
\midrule
\multirow{5}{*}{Weather}
 & 96 & 0.181 & 0.241 & 0.199 & 0.260 & \textcolor{blue}{0.179} & \textcolor{blue}{0.235} & \textcolor{red}{0.158} & \textcolor{red}{0.216} & \tcRevision{0.168} & \tcRevision{0.221} & \underline{0.149} & 0.199 & 0.159 & 0.212 & 0.163 & 0.223 & 0.174 & 0.242 & \underline{0.146} & 0.200 & \underline{0.148} & \underline{0.194} & 0.154 & \underline{0.175} & 0.173 & 0.202 & 0.151 & \underline{0.180} \\
 & 192 & 0.222 & 0.277 & 0.231 & 0.284 & \textcolor{blue}{0.220} & \textcolor{blue}{0.267} & \textcolor{red}{0.199} & \textcolor{red}{0.254} & \tcRevision{0.211} & \tcRevision{0.257} & \underline{0.193} & 0.243 & 0.203 & 0.252 & 0.201 & 0.255 & 0.215 & 0.277 & \underline{0.198} & 0.248 & \underline{0.193} & \underline{0.237} & 0.215 & \underline{0.229} & 0.220 & 0.247 & 0.198 & \underline{0.228} \\
 & 336 & 0.266 & 0.313 & 0.282 & 0.320 & \textcolor{blue}{0.264} & \textcolor{blue}{0.301} & \textcolor{red}{0.248} & \textcolor{red}{0.293} & \tcRevision{0.256} & \tcRevision{0.291} & \underline{0.240} & \underline{0.281} & 0.253 & 0.291 & 0.258 & 0.300 & 0.262 & 0.319 & \underline{0.244} & 0.285 & \underline{0.246} & 0.281 & 0.290 & \underline{0.278} & 0.285 & 0.293 & 0.254 & \underline{0.272} \\
 & 720 & \textcolor{blue}{0.323} & 0.361 & 0.330 & 0.347 & 0.324 & \textcolor{blue}{0.342} & \textcolor{red}{\underline{0.315}} & \textcolor{red}{0.338} & \tcRevision{0.320} & \tcRevision{0.337} & \underline{0.312} & 0.334 & 0.317 & 0.337 & 0.329 & 0.348 & 0.319 & 0.359 & 0.323 & 0.339 & \underline{0.317} & \underline{0.333} & 0.414 & \underline{0.332} &  &  & 0.328 & \underline{0.324} \\
 & \textit{Avg.} & 0.248 & 0.298 & 0.261 & 0.303 & \textcolor{blue}{0.247} & \textcolor{blue}{0.286} & \textcolor{red}{0.230} & \textcolor{red}{0.275} & \tcRevision{0.239} & \tcRevision{0.276} & \underline{0.224} & 0.264 & 0.233 & 0.273 & 0.238 & 0.282 & 0.243 & 0.299 & \underline{0.228} & 0.268 & \underline{0.226} & \underline{0.261} & 0.268 & \underline{0.254} &  &  & 0.233 & \underline{0.251} \\
\midrule
\multirow{5}{*}{Electricity}
 & 96 & \textcolor{red}{0.137} & \textcolor{red}{0.233} & 0.139 & 0.234 & \textcolor{blue}{0.139} & 0.234 & 0.140 & \textcolor{blue}{0.234} & \tcRevision{0.133} & \tcRevision{0.229} & 0.130 & 0.224 & 0.134 & 0.229 & 0.135 & 0.237 & 0.133 & 0.230 & 0.127 & 0.222 & 0.129 & 0.221 & \underline{0.126} & \underline{0.210} & \underline{0.126} & \underline{0.212} & \underline{0.125} & \underline{0.209} \\
 & 192 & \textcolor{red}{0.151} & \textcolor{red}{0.245} & 0.154 & 0.249 & \textcolor{blue}{0.151} & \textcolor{blue}{0.245} & 0.155 & 0.247 & \tcRevision{0.148} & \tcRevision{0.242} & 0.147 & 0.241 & 0.153 & 0.247 & 0.156 & 0.256 & 0.147 & 0.244 & \underline{0.145} & 0.240 & 0.146 & 0.236 & 0.145 & \underline{0.228} & \underline{0.144} & \underline{0.230} & \underline{0.141} & \underline{0.225} \\
 & 336 & \textcolor{blue}{0.167} & \textcolor{blue}{0.262} & 0.171 & 0.265 & \textcolor{red}{0.166} & \textcolor{red}{0.261} & 0.170 & 0.262 & \tcRevision{0.164} & \tcRevision{0.259} & \underline{0.162} & \underline{0.257} & 0.167 & 0.263 & 0.170 & 0.271 & \underline{0.162} & 0.261 & \underline{0.161} & 0.258 & 0.165 & 0.257 & 0.165 & \underline{0.248} &  &  & \underline{0.159} & \underline{0.244} \\
 & 720 & \textcolor{blue}{0.205} & 0.298 & 0.210 & 0.299 & \textcolor{red}{0.205} & \textcolor{red}{0.295} & 0.211 & \textcolor{blue}{0.296} & \tcRevision{0.203} & \tcRevision{0.292} & \underline{0.197} & 0.288 & \underline{0.188} & \underline{0.284} & 0.215 & 0.311 & 0.198 & 0.292 & \underline{0.195} & 0.291 & 0.200 & 0.288 & 0.208 & \underline{0.285} &  &  & 0.198 & \underline{0.279} \\
 & \textit{Avg.} & \textcolor{red}{0.165} & \textcolor{blue}{0.260} & 0.168 & 0.262 & \textcolor{blue}{0.165} & \textcolor{red}{0.259} & 0.169 & 0.260 & \tcRevision{0.162} & \tcRevision{0.255} & \underline{0.159} & 0.253 & 0.161 & 0.256 & 0.169 & 0.269 & 0.160 & 0.257 & \underline{0.157} & 0.253 & 0.160 & \underline{0.251} & 0.161 & \underline{0.243} &  &  & \underline{0.156} & \underline{0.239} \\
\midrule
\multirow{5}{*}{Traffic}
 & 96 & 0.391 & \textcolor{blue}{0.269} & \textcolor{blue}{0.391} & 0.270 & \textcolor{red}{0.389} & \textcolor{red}{0.266} & 0.399 & 0.275 & \tcRevision{0.384} & \tcRevision{0.267} & 0.369 & 0.255 & \underline{0.345} & 0.250 & 0.462 & 0.285 & 0.422 & 0.327 & 0.370 & 0.255 & 0.366 & 0.235 & \underline{0.347} & \underline{0.216} & 0.348 & \underline{0.221} & \underline{0.347} & \underline{0.215} \\
 & 192 & \textcolor{blue}{0.402} & \textcolor{blue}{0.273} & 0.404 & 0.276 & \textcolor{red}{0.398} & \textcolor{red}{0.270} & 0.407 & 0.276 & \tcRevision{0.396} & \tcRevision{0.272} & 0.383 & 0.261 & \underline{0.360} & 0.259 & 0.473 & 0.296 & 0.434 & 0.332 & 0.397 & 0.282 & 0.383 & 0.242 & 0.374 & \underline{0.229} & \underline{0.370} & \underline{0.232} & \underline{0.374} & \underline{0.227} \\
 & 336 & \textcolor{blue}{0.416} & \textcolor{blue}{0.280} & 0.416 & 0.282 & \textcolor{red}{0.411} & \textcolor{red}{0.276} & 0.418 & 0.281 & \tcRevision{0.408} & \tcRevision{0.279} & 0.397 & 0.268 & \underline{0.369} & 0.266 & 0.498 & 0.296 & 0.449 & 0.338 & 0.409 & 0.286 & \underline{0.394} & \underline{0.250} & 0.396 & \underline{0.239} &  &  & \underline{0.393} & \underline{0.237} \\
 & 720 & 0.455 & 0.302 & \textcolor{blue}{0.452} & 0.301 & \textcolor{red}{0.447} & \textcolor{red}{0.296} & 0.455 & \textcolor{blue}{0.299} & \tcRevision{0.445} & \tcRevision{0.301} & \underline{0.434} & 0.289 & \underline{0.394} & 0.280 & 0.506 & 0.313 & 0.491 & 0.359 & 0.455 & 0.312 & \underline{0.435} & \underline{0.272} & 0.440 & \underline{0.264} &  &  & 0.436 & \underline{0.261} \\
 & \textit{Avg.} & 0.416 & \textcolor{blue}{0.281} & \textcolor{blue}{0.416} & 0.282 & \textcolor{red}{0.411} & \textcolor{red}{0.277} & 0.420 & 0.283 & \tcRevision{0.408} & \tcRevision{0.280} & 0.396 & 0.268 & \underline{0.367} & 0.264 & 0.485 & 0.298 & 0.449 & 0.339 & 0.408 & 0.284 & 0.395 & \underline{0.250} & \underline{0.390} & \underline{0.237} &  &  & \underline{0.387} & \underline{0.235} \\
\midrule
\multirow{5}{*}{Exchange}
 & 96 & \textcolor{red}{0.086} & \textcolor{red}{\underline{0.205}} & \textcolor{blue}{0.099} & \textcolor{blue}{0.225} & 0.139 & 0.273 & 0.134 & 0.265 & \tcRevision{0.093} & \tcRevision{0.217} & \underline{0.083} & 0.211 & 0.096 & 0.244 & 0.092 & 0.219 & 0.096 & 0.243 & \underline{0.085} & 0.208 & 0.095 & 0.221 & \underline{0.084} & \underline{0.199} & 0.089 & 0.209 & 0.087 & \underline{0.204} \\
 & 192 & \textcolor{red}{0.180} & \textcolor{red}{\underline{0.303}} & \textcolor{blue}{0.191} & \textcolor{blue}{0.316} & 0.246 & 0.364 & 0.244 & 0.353 & \tcRevision{0.195} & \tcRevision{0.314} & \underline{0.168} & 0.307 & \underline{0.169} & 0.325 & 0.205 & 0.326 & \underline{0.169} & 0.310 & 0.200 & 0.327 & 0.246 & 0.365 & \underline{0.176} & \underline{0.295} & 0.190 & 0.307 & 0.181 & \underline{0.302} \\
 & 336 & \textcolor{red}{0.334} & \textcolor{red}{0.421} & \textcolor{blue}{0.343} & \textcolor{blue}{0.426} & 0.459 & 0.505 & 0.456 & 0.486 & \tcRevision{0.378} & \tcRevision{0.440} & 0.362 & 0.413 & \underline{0.312} & \underline{0.399} & 0.370 & 0.442 & 0.344 & 0.438 & 0.395 & 0.449 & 0.427 & 0.482 & \underline{0.329} & \underline{0.411} & 0.339 & 0.421 & \underline{0.321} & \underline{0.410} \\
 & 720 & \textcolor{red}{0.938} & \textcolor{red}{0.724} & 1.060 & 0.788 & \textcolor{blue}{0.991} & \textcolor{blue}{0.768} & 1.497 & 0.926 & \tcRevision{1.100} & \tcRevision{0.803} & \underline{0.659} & \underline{0.670} & \underline{0.619} & \underline{0.635} & 0.996 & 0.746 & \underline{0.637} & \underline{0.648} & 1.158 & 0.805 & 1.178 & 0.823 & 0.919 & 0.719 & 0.828 & 0.678 & 0.845 & 0.680 \\
 & \textit{Avg.} & \textcolor{red}{0.385} & \textcolor{red}{0.413} & \textcolor{blue}{0.423} & \textcolor{blue}{0.439} & 0.458 & 0.478 & 0.583 & 0.508 & \tcRevision{0.442} & \tcRevision{0.443} & \underline{0.318} & \underline{0.400} & \underline{0.299} & \underline{0.401} & 0.416 & 0.433 & \underline{0.312} & 0.410 & 0.460 & 0.447 & 0.486 & 0.473 & 0.377 & 0.406 & 0.362 & 0.404 & 0.358 & \underline{0.399} \\
\midrule
\multicolumn{2}{l}{\textbf{Average}}
 & \textcolor{red}{\underline{0.321}} & \textcolor{red}{0.345} & \textcolor{blue}{0.333} & \textcolor{blue}{0.352} & 0.338 & 0.356 & 0.354 & 0.358 & \tcRevision{0.329} & \tcRevision{0.348} & \underline{0.310} & \underline{0.341} & 0.326 & 0.357 & 0.346 & 0.359 & 0.349 & 0.375 & 0.333 & 0.351 & 0.330 & 0.343 & 0.329 & \underline{0.326} &  &  & \underline{0.324} & \underline{0.322} \\
\multicolumn{2}{l}{\textbf{w/o Exchange}}
 & \textcolor{red}{\underline{0.312}} & \textcolor{red}{0.335} & \textcolor{blue}{0.320} & 0.340 & 0.321 & 0.338 & 0.321 & \textcolor{blue}{0.337} & \tcRevision{0.313} & \tcRevision{0.334} & \underline{0.309} & 0.332 & 0.330 & 0.350 & 0.336 & 0.348 & 0.354 & 0.371 & 0.315 & 0.337 & \underline{0.307} & \underline{0.324} & 0.322 & \underline{0.315} &  &  & 0.319 & \underline{0.311} \\
\bottomrule
\end{tabular}
\par\smallskip
\end{table}

\begingroup
\edef\tcParentTableNumber{\thetable}
\renewcommand{\thetable}{\tcParentTableNumber a}
\renewcommand{\theHtable}{\arabic{table}.published-ar}
\begin{table}[htbp]
\centering
\renewcommand{\tcRevisionTextColor}{black}
\hypersetup{linkcolor=black,citecolor=black}
\caption{\tcRevision{Test MSE and MAE over 32 tasks for TinyCycle and the autoregressive baselines. AutoAR uses one difference and 719 lags in our evaluation on all eight datasets. AutoARIMA uses the preceding 720 observations and an AR order limit of 719 on all eight datasets. The per-channel configuration is selected by mean validation MSE across the four horizons. \textcolor{red}{Red} marks the lowest value for each metric in each row.}} 
\label{tab:published-ar-accuracy}
\footnotesize
\setlength{\tabcolsep}{6pt}
\begin{tabular}{@{}lc*{6}{r}@{}}
\toprule
\multirow{2}{*}{\tcRevision{Dataset}} & \multirow{2}{*}{\tcRevision{$H$}}
& \multicolumn{2}{c}{\tcRevision{TinyCycle}} & \multicolumn{2}{c}{\tcRevision{AutoAR}}
& \multicolumn{2}{c}{\tcRevision{AutoARIMA}} \\
\cmidrule(lr){3-4}\cmidrule(lr){5-6}\cmidrule(lr){7-8}
& & \tcRevision{MSE} & \tcRevision{MAE} & \tcRevision{MSE} & \tcRevision{MAE} & \tcRevision{MSE} & \tcRevision{MAE} \\
\midrule
\multirow{4}{*}{\tcRevision{ETTh1}} & \tcRevision{96} & \tcRevision{\textcolor{red}{0.3529}} & \tcRevision{0.3926} & \tcRevision{0.3623} & \tcRevision{\textcolor{red}{0.3917}} & \tcRevision{0.8863} & \tcRevision{0.5781} \\
 & \tcRevision{192} & \tcRevision{\textcolor{red}{0.3859}} & \tcRevision{0.4162} & \tcRevision{0.3954} & \tcRevision{\textcolor{red}{0.4129}} & \tcRevision{0.9409} & \tcRevision{0.6062} \\
 & \tcRevision{336} & \tcRevision{\textcolor{red}{0.4058}} & \tcRevision{0.4327} & \tcRevision{0.4165} & \tcRevision{\textcolor{red}{0.4275}} & \tcRevision{0.9706} & \tcRevision{0.6264} \\
 & \tcRevision{720} & \tcRevision{0.4315} & \tcRevision{0.4675} & \tcRevision{\textcolor{red}{0.4308}} & \tcRevision{\textcolor{red}{0.4541}} & \tcRevision{0.9902} & \tcRevision{0.6432} \\
\midrule
\multirow{4}{*}{\tcRevision{ETTh2}} & \tcRevision{96} & \tcRevision{0.2835} & \tcRevision{0.3356} & \tcRevision{\textcolor{red}{0.2689}} & \tcRevision{\textcolor{red}{0.3349}} & \tcRevision{0.3636} & \tcRevision{0.3856} \\
 & \tcRevision{192} & \tcRevision{0.3416} & \tcRevision{\textcolor{red}{0.3754}} & \tcRevision{\textcolor{red}{0.3321}} & \tcRevision{0.3776} & \tcRevision{0.4546} & \tcRevision{0.4357} \\
 & \tcRevision{336} & \tcRevision{0.3687} & \tcRevision{\textcolor{red}{0.4000}} & \tcRevision{\textcolor{red}{0.3582}} & \tcRevision{0.4035} & \tcRevision{0.5075} & \tcRevision{0.4720} \\
 & \tcRevision{720} & \tcRevision{\textcolor{red}{0.3905}} & \tcRevision{\textcolor{red}{0.4271}} & \tcRevision{0.3973} & \tcRevision{0.4419} & \tcRevision{0.5040} & \tcRevision{0.4798} \\
\midrule
\multirow{4}{*}{\tcRevision{ETTm1}} & \tcRevision{96} & \tcRevision{0.3071} & \tcRevision{0.3514} & \tcRevision{\textcolor{red}{0.2996}} & \tcRevision{\textcolor{red}{0.3443}} & \tcRevision{1.1568} & \tcRevision{0.6191} \\
 & \tcRevision{192} & \tcRevision{\textcolor{red}{0.3341}} & \tcRevision{0.3660} & \tcRevision{0.3346} & \tcRevision{\textcolor{red}{0.3652}} & \tcRevision{1.1922} & \tcRevision{0.6405} \\
 & \tcRevision{336} & \tcRevision{\textcolor{red}{0.3624}} & \tcRevision{\textcolor{red}{0.3827}} & \tcRevision{0.3646} & \tcRevision{0.3836} & \tcRevision{1.2107} & \tcRevision{0.6554} \\
 & \tcRevision{720} & \tcRevision{\textcolor{red}{0.4147}} & \tcRevision{0.4146} & \tcRevision{0.4190} & \tcRevision{\textcolor{red}{0.4144}} & \tcRevision{1.2444} & \tcRevision{0.6766} \\
\midrule
\multirow{4}{*}{\tcRevision{ETTm2}} & \tcRevision{96} & \tcRevision{0.1720} & \tcRevision{0.2581} & \tcRevision{\textcolor{red}{0.1601}} & \tcRevision{\textcolor{red}{0.2498}} & \tcRevision{0.2502} & \tcRevision{0.3181} \\
 & \tcRevision{192} & \tcRevision{0.2238} & \tcRevision{0.2937} & \tcRevision{\textcolor{red}{0.2152}} & \tcRevision{\textcolor{red}{0.2883}} & \tcRevision{0.3228} & \tcRevision{0.3616} \\
 & \tcRevision{336} & \tcRevision{0.2743} & \tcRevision{0.3270} & \tcRevision{\textcolor{red}{0.2677}} & \tcRevision{\textcolor{red}{0.3237}} & \tcRevision{0.3931} & \tcRevision{0.4009} \\
 & \tcRevision{720} & \tcRevision{0.3624} & \tcRevision{0.3813} & \tcRevision{\textcolor{red}{0.3572}} & \tcRevision{\textcolor{red}{0.3792}} & \tcRevision{0.5005} & \tcRevision{0.4576} \\
\midrule
\multirow{4}{*}{\tcRevision{Weather}} & \tcRevision{96} & \tcRevision{0.1809} & \tcRevision{0.2409} & \tcRevision{\textcolor{red}{0.1685}} & \tcRevision{\textcolor{red}{0.2215}} & \tcRevision{0.2096} & \tcRevision{0.2517} \\
 & \tcRevision{192} & \tcRevision{0.2220} & \tcRevision{0.2766} & \tcRevision{\textcolor{red}{0.2114}} & \tcRevision{\textcolor{red}{0.2583}} & \tcRevision{0.2530} & \tcRevision{0.2897} \\
 & \tcRevision{336} & \tcRevision{0.2656} & \tcRevision{0.3126} & \tcRevision{\textcolor{red}{0.2571}} & \tcRevision{\textcolor{red}{0.2931}} & \tcRevision{0.3186} & \tcRevision{0.3360} \\
 & \tcRevision{720} & \tcRevision{0.3235} & \tcRevision{0.3607} & \tcRevision{\textcolor{red}{0.3226}} & \tcRevision{\textcolor{red}{0.3397}} & \tcRevision{0.4090} & \tcRevision{0.3926} \\
\midrule
\multirow{4}{*}{\tcRevision{Electricity}} & \tcRevision{96} & \tcRevision{0.1375} & \tcRevision{0.2325} & \tcRevision{\textcolor{red}{0.1338}} & \tcRevision{\textcolor{red}{0.2288}} & \tcRevision{1.1528} & \tcRevision{0.8121} \\
 & \tcRevision{192} & \tcRevision{0.1508} & \tcRevision{0.2452} & \tcRevision{\textcolor{red}{0.1487}} & \tcRevision{\textcolor{red}{0.2422}} & \tcRevision{1.1823} & \tcRevision{0.8303} \\
 & \tcRevision{336} & \tcRevision{0.1666} & \tcRevision{0.2624} & \tcRevision{\textcolor{red}{0.1656}} & \tcRevision{\textcolor{red}{0.2599}} & \tcRevision{1.2157} & \tcRevision{0.8466} \\
 & \tcRevision{720} & \tcRevision{\textcolor{red}{0.2054}} & \tcRevision{0.2982} & \tcRevision{0.2071} & \tcRevision{\textcolor{red}{0.2960}} & \tcRevision{1.2666} & \tcRevision{0.8681} \\
\midrule
\multirow{4}{*}{\tcRevision{Traffic}} & \tcRevision{96} & \tcRevision{0.3912} & \tcRevision{\textcolor{red}{0.2686}} & \tcRevision{\textcolor{red}{0.3875}} & \tcRevision{0.2739} & \tcRevision{1.4981} & \tcRevision{0.8079} \\
 & \tcRevision{192} & \tcRevision{0.4023} & \tcRevision{\textcolor{red}{0.2728}} & \tcRevision{\textcolor{red}{0.4019}} & \tcRevision{0.2793} & \tcRevision{1.5301} & \tcRevision{0.8219} \\
 & \tcRevision{336} & \tcRevision{\textcolor{red}{0.4157}} & \tcRevision{\textcolor{red}{0.2799}} & \tcRevision{0.4162} & \tcRevision{0.2878} & \tcRevision{1.5610} & \tcRevision{0.8322} \\
 & \tcRevision{720} & \tcRevision{0.4547} & \tcRevision{\textcolor{red}{0.3022}} & \tcRevision{\textcolor{red}{0.4540}} & \tcRevision{0.3121} & \tcRevision{1.6024} & \tcRevision{0.8441} \\
\midrule
\multirow{4}{*}{\tcRevision{Exchange}} & \tcRevision{96} & \tcRevision{0.0862} & \tcRevision{0.2052} & \tcRevision{0.0940} & \tcRevision{0.2124} & \tcRevision{\textcolor{red}{0.0811}} & \tcRevision{\textcolor{red}{0.1962}} \\
 & \tcRevision{192} & \tcRevision{0.1804} & \tcRevision{0.3032} & \tcRevision{0.2042} & \tcRevision{0.3187} & \tcRevision{\textcolor{red}{0.1672}} & \tcRevision{\textcolor{red}{0.2881}} \\
 & \tcRevision{336} & \tcRevision{0.3338} & \tcRevision{0.4209} & \tcRevision{0.3893} & \tcRevision{0.4553} & \tcRevision{\textcolor{red}{0.3062}} & \tcRevision{\textcolor{red}{0.3982}} \\
 & \tcRevision{720} & \tcRevision{0.9378} & \tcRevision{0.7238} & \tcRevision{1.1269} & \tcRevision{0.8147} & \tcRevision{\textcolor{red}{0.8181}} & \tcRevision{\textcolor{red}{0.6892}} \\
\midrule
\multicolumn{2}{l}{\textbf{\tcRevision{Average}}} & \tcRevision{\textcolor{red}{0.3208}} & \tcRevision{\textcolor{red}{0.3446}} & \tcRevision{0.3271} & \tcRevision{0.3464} & \tcRevision{0.7956} & \tcRevision{0.5582} \\
\bottomrule
\end{tabular}
\end{table}
\addtocounter{table}{-1}
\endgroup


\paragraph{Efficiency by forecast horizon.}
Table~\ref{tab:efficiency-by-horizon} expands the results in Table~\ref{tab:efficiency} into eight datasets and four forecast horizons, using the same model configurations and four-core CPU timing. Params counts the stored real-valued scalars, including the boundary gain for TinyCycle and counting each complex-valued parameter in MixLinear as two real-valued scalars. Train measures the time for fitting the selected configuration or completing all training epochs, excluding data loading, standardization, initialization, \tcRevision{validation scoring}, and search. Test includes forecasting at all valid test origins and channels, error aggregation, and compressed storage of the results for each origin, as well as construction of the prediction cache for TinyCycle; one-time library compilation and loading are measured separately. TinyCycle's Test time is the median of three measurements for each task, whereas the other Test times and all Train times retain a single complete measurement. Average is the equally weighted average over the eight datasets at the same forecast horizon, and \tcRevision{Overall is the equally weighted average over all 32 tasks.}

\tcRevision{All AutoAR results in this paper use 720 raw observations, one difference, and 719 lags. Pooled ordinary least squares fits 719 coefficients shared across channels and one intercept, for 720 parameters. }

\begin{table}[htbp]
\centering
\caption{Efficiency by forecast horizon for Table~\ref{tab:efficiency}. \tcRevision{Params counts stored real-valued parameters. Train and Test are in seconds per task.} \tcRevision{Red and blue mark the two lowest distinct values for each metric across all six models, using unrounded values.} }
\label{tab:efficiency-by-horizon}
\renewcommand{\arraystretch}{1.04}
\fontsize{7}{8.1}\selectfont
\setlength{\tabcolsep}{1.25pt}
\begin{adjustbox}{max width=\linewidth}
\begin{tabular}{@{}lc*{18}{r}@{}}
\toprule
\multirow{2}{*}{Dataset} & \multirow{2}{*}{$H$}
& \multicolumn{3}{c}{TinyCycle} & \multicolumn{3}{c}{MixLinear}
& \multicolumn{3}{c}{SparseTSF} & \multicolumn{3}{c}{TimeBase}
& \multicolumn{3}{c}{\tcRevision{AutoAR}}
& \multicolumn{3}{c}{\tcRevision{AutoARIMA}} \\
\cmidrule(lr){3-5}\cmidrule(lr){6-8}\cmidrule(lr){9-11}\cmidrule(lr){12-14}\cmidrule(lr){15-17}\cmidrule(lr){18-20}
& & Params & Train & Test & Params & Train & Test & Params & Train & Test & Params & Train & Test
  & \tcRevision{Params} & \tcRevision{Train} & \tcRevision{Test}
  & \tcRevision{Params} & \tcRevision{Train} & \tcRevision{Test} \\
\midrule
\multirow{4}{*}{ETTh1} & 96 & \textcolor{red}{31} & \textcolor{red}{\tcRevisionHighlight{0.035}} & \textcolor{red}{0.003} & \tcRevision{69} & 9.323 & 0.068 & 145 & 4.274 & 0.049 & 214 & \tcRevision{2.147} & \textcolor{blue}{\tcRevision{0.015}} & \tcRevision{720} & \textcolor{blue}{\tcRevisionHighlight{0.096}} & \tcRevision{0.176} & \textcolor{blue}{\tcRevisionHighlight{51}} & \tcRevision{1.296} & \tcRevision{0.022} \\
 & 192 & \textcolor{red}{31} & \textcolor{red}{0.032} & \textcolor{red}{0.004} & \tcRevision{113} & 8.399 & 0.073 & 265 & 3.525 & 0.050 & 242 & \tcRevision{1.358} & \textcolor{blue}{0.017} & \tcRevision{720} & \textcolor{blue}{\tcRevisionHighlight{0.057}} & \tcRevision{0.054} & \textcolor{blue}{\tcRevisionHighlight{51}} & \tcRevision{1.312} & \tcRevision{0.025} \\
 & 336 & \textcolor{red}{31} & \textcolor{red}{\tcRevisionHighlight{0.041}} & \textcolor{red}{0.004} & \tcRevision{137} & 12.829 & 0.071 & 445 & 3.881 & 0.053 & 284 & \tcRevision{1.393} & \textcolor{blue}{\tcRevision{0.020}} & \tcRevision{720} & \textcolor{blue}{\tcRevisionHighlight{0.058}} & \tcRevision{0.079} & \textcolor{blue}{\tcRevisionHighlight{51}} & \tcRevision{1.268} & \tcRevision{0.023} \\
 & 720 & \textcolor{red}{31} & \textcolor{blue}{\tcRevisionHighlight{0.089}} & \textcolor{red}{0.006} & \tcRevision{293} & 12.316 & 0.088 & 925 & 4.074 & 0.054 & 396 & \tcRevision{1.232} & \textcolor{blue}{\tcRevision{0.028}} & \tcRevision{720} & \textcolor{red}{\tcRevisionHighlight{0.058}} & \tcRevision{0.132} & \textcolor{blue}{\tcRevisionHighlight{51}} & \tcRevision{1.253} & \tcRevision{0.040} \\
\midrule
\multirow{4}{*}{ETTh2} & 96 & \textcolor{red}{31} & \textcolor{red}{0.034} & \textcolor{red}{0.003} & \tcRevision{141} & 3.970 & 0.065 & 145 & 3.224 & 0.049 & 214 & \tcRevision{1.239} & \textcolor{blue}{\tcRevision{0.015}} & \tcRevision{720} & \textcolor{blue}{\tcRevisionHighlight{0.168}} & \tcRevision{0.128} & \textcolor{blue}{\tcRevisionHighlight{38}} & \tcRevision{0.336} & \tcRevision{0.018} \\
 & 192 & \textcolor{red}{31} & \textcolor{red}{0.034} & \textcolor{red}{0.004} & 169 & 5.248 & 0.073 & 265 & 4.784 & 0.050 & \tcRevision{164} & \tcRevision{1.627} & \textcolor{blue}{0.017} & \tcRevision{720} & \textcolor{blue}{\tcRevisionHighlight{0.065}} & \tcRevision{0.050} & \textcolor{blue}{\tcRevisionHighlight{38}} & \tcRevision{0.333} & \tcRevision{0.019} \\
 & 336 & \textcolor{red}{31} & \textcolor{red}{0.035} & \textcolor{red}{0.004} & \tcRevision{189} & 6.342 & 0.077 & 445 & 3.113 & 0.051 & 284 & \tcRevision{0.907} & \textcolor{blue}{\tcRevision{0.020}} & \tcRevision{720} & \textcolor{blue}{\tcRevisionHighlight{0.063}} & \tcRevision{0.079} & \textcolor{blue}{\tcRevisionHighlight{38}} & \tcRevision{0.350} & \tcRevision{0.027} \\
 & 720 & \textcolor{red}{31} & \textcolor{blue}{\tcRevisionHighlight{0.068}} & \textcolor{red}{0.006} & \tcRevision{293} & 9.465 & 0.088 & 925 & 7.262 & 0.054 & 396 & \tcRevision{1.061} & \textcolor{blue}{0.028} & \tcRevision{720} & \textcolor{red}{\tcRevisionHighlight{0.059}} & \tcRevision{0.134} & \textcolor{blue}{\tcRevisionHighlight{38}} & \tcRevision{0.313} & \tcRevision{0.031} \\
\midrule
\multirow{4}{*}{ETTm1} & 96 & \textcolor{red}{8} & \textcolor{red}{0.021} & \textcolor{red}{0.010} & 139 & 48.730 & 0.555 & \tcRevision{105} & 22.818 & 0.502 & 181 & \tcRevision{15.816} & \tcRevision{0.124} & \tcRevision{720} & \textcolor{blue}{\tcRevisionHighlight{0.230}} & \tcRevision{0.152} & \textcolor{blue}{\tcRevisionHighlight{50}} & \tcRevision{3.858} & \textcolor{blue}{\tcRevisionHighlight{0.064}} \\
 & 192 & \textcolor{red}{8} & \textcolor{red}{0.022} & \textcolor{red}{0.014} & 149 & 67.546 & 0.662 & \tcRevision{113} & 59.085 & 0.507 & 222 & \tcRevision{12.537} & \tcRevision{0.164} & \tcRevision{720} & \textcolor{blue}{\tcRevisionHighlight{0.227}} & \tcRevision{0.200} & \textcolor{blue}{\tcRevisionHighlight{50}} & \tcRevision{3.918} & \textcolor{blue}{\tcRevisionHighlight{0.071}} \\
 & 336 & \textcolor{red}{8} & \textcolor{red}{0.025} & \textcolor{red}{0.015} & 157 & 67.665 & 0.625 & \tcRevision{129} & 35.914 & 0.521 & 264 & \tcRevision{20.608} & \tcRevision{0.174} & \tcRevision{720} & \textcolor{blue}{\tcRevisionHighlight{0.224}} & \tcRevision{0.314} & \textcolor{blue}{\tcRevisionHighlight{50}} & \tcRevision{3.872} & \textcolor{blue}{\tcRevisionHighlight{0.084}} \\
 & 720 & \textcolor{red}{8} & \textcolor{red}{0.082} & \textcolor{red}{0.023} & 179 & 59.348 & 0.747 & \tcRevision{161} & 31.275 & 0.547 & 348 & \tcRevision{22.239} & \tcRevision{0.205} & \tcRevision{720} & \textcolor{blue}{\tcRevisionHighlight{0.226}} & \tcRevision{0.594} & \textcolor{blue}{\tcRevisionHighlight{50}} & \tcRevision{3.917} & \textcolor{blue}{\tcRevisionHighlight{0.120}} \\
\midrule
\multirow{4}{*}{ETTm2} & 96 & \textcolor{red}{8} & \textcolor{red}{0.021} & \textcolor{red}{0.010} & 111 & 32.824 & 0.520 & \tcRevision{105} & 22.811 & 0.502 & 201 & \tcRevision{10.864} & \tcRevision{0.137} & \tcRevision{720} & \textcolor{blue}{\tcRevisionHighlight{0.224}} & \tcRevision{0.196} & \textcolor{blue}{\tcRevisionHighlight{59}} & \tcRevision{5.180} & \textcolor{blue}{\tcRevisionHighlight{0.049}} \\
 & 192 & \textcolor{red}{8} & \textcolor{red}{0.025} & \textcolor{red}{0.012} & 121 & 29.631 & 0.636 & \tcRevision{113} & 56.537 & 0.521 & 222 & \tcRevision{24.356} & \tcRevision{0.152} & \tcRevision{720} & \textcolor{blue}{\tcRevisionHighlight{0.238}} & \tcRevision{0.217} & \textcolor{blue}{\tcRevisionHighlight{59}} & \tcRevision{5.023} & \textcolor{blue}{\tcRevisionHighlight{0.064}} \\
 & 336 & \textcolor{red}{8} & \textcolor{red}{0.033} & \textcolor{red}{0.015} & \tcRevision{129} & 58.615 & 0.607 & \tcRevision{129} & 33.466 & 0.530 & 264 & \tcRevision{21.959} & \tcRevision{0.209} & \tcRevision{720} & \textcolor{blue}{\tcRevisionHighlight{0.236}} & \tcRevision{0.336} & \textcolor{blue}{\tcRevisionHighlight{59}} & \tcRevision{4.941} & \textcolor{blue}{\tcRevisionHighlight{0.071}} \\
 & 720 & \textcolor{red}{8} & \textcolor{red}{0.046} & \textcolor{red}{0.023} & \tcRevision{151} & 48.743 & 0.703 & 161 & 60.488 & 0.555 & 348 & \tcRevision{33.252} & \tcRevision{0.231} & \tcRevision{720} & \textcolor{blue}{\tcRevisionHighlight{0.236}} & \tcRevision{0.638} & \textcolor{blue}{\tcRevisionHighlight{59}} & \tcRevision{5.004} & \textcolor{blue}{\tcRevisionHighlight{0.117}} \\
\midrule
\multirow{4}{*}{Weather} & 96 & \textcolor{red}{31} & \textcolor{red}{0.037} & \textcolor{red}{0.015} & \textcolor{blue}{69} & 96.714 & 0.752 & 145 & \tcRevision{49.838} & 0.568 & 4494 & 57.298 & \tcRevision{0.239} & \tcRevision{720} & \textcolor{blue}{\tcRevisionHighlight{0.259}} & \tcRevision{0.400} & \tcRevision{141} & \tcRevision{8.144} & \textcolor{blue}{\tcRevisionHighlight{0.107}} \\
 & 192 & \textcolor{red}{31} & \textcolor{red}{0.062} & \textcolor{red}{0.019} & \textcolor{blue}{97} & 97.794 & 0.852 & 265 & \tcRevision{45.832} & 0.608 & 5082 & 56.134 & \tcRevision{0.261} & \tcRevision{720} & \textcolor{blue}{\tcRevisionHighlight{0.264}} & \tcRevision{0.579} & \tcRevision{141} & \tcRevision{8.341} & \textcolor{blue}{\tcRevisionHighlight{0.136}} \\
 & 336 & \textcolor{red}{31} & \textcolor{red}{0.076} & \textcolor{red}{0.027} & \textcolor{blue}{\tcRevision{133}} & 214.793 & 0.958 & 445 & 41.415 & 0.656 & 5964 & \tcRevision{39.377} & \tcRevision{0.328} & \tcRevision{720} & \textcolor{blue}{\tcRevisionHighlight{0.266}} & \tcRevision{0.872} & \tcRevision{141} & \tcRevision{8.154} & \textcolor{blue}{\tcRevisionHighlight{0.165}} \\
 & 720 & \textcolor{red}{31} & \textcolor{red}{0.202} & \textcolor{red}{0.052} & \tcRevision{221} & 210.597 & 1.336 & 925 & \tcRevision{77.908} & 0.857 & 8316 & 80.803 & \tcRevision{0.534} & \tcRevision{720} & \textcolor{blue}{\tcRevisionHighlight{0.262}} & \tcRevision{1.727} & \textcolor{blue}{\tcRevisionHighlight{141}} & \tcRevision{8.286} & \textcolor{blue}{\tcRevisionHighlight{0.301}} \\
\midrule
\multirow{4}{*}{Electricity} & 96 & \textcolor{red}{31} & \textcolor{red}{0.576} & \textcolor{red}{0.058} & \textcolor{blue}{141} & 2292.974 & 10.543 & 145 & \tcRevision{344.700} & 7.032 & 214 & 429.415 & \tcRevision{2.892} & \tcRevision{720} & \textcolor{blue}{\tcRevisionHighlight{1.895}} & \tcRevision{3.010} & \tcRevision{2289} & \tcRevision{49.558} & \textcolor{blue}{\tcRevisionHighlight{0.958}} \\
 & 192 & \textcolor{red}{31} & \textcolor{red}{0.802} & \textcolor{red}{0.102} & \textcolor{blue}{153} & 1712.410 & 9.960 & 265 & 620.412 & 7.619 & 242 & \tcRevision{491.471} & \tcRevision{2.969} & \tcRevision{720} & \textcolor{blue}{\tcRevisionHighlight{1.863}} & \tcRevision{4.508} & \tcRevision{2289} & \tcRevision{51.611} & \textcolor{blue}{\tcRevisionHighlight{1.152}} \\
 & 336 & \textcolor{red}{31} & \textcolor{red}{0.944} & \textcolor{red}{0.157} & \textcolor{blue}{189} & 2319.988 & 10.691 & 445 & \tcRevision{724.993} & 9.267 & 284 & 884.476 & \tcRevision{5.224} & \tcRevision{720} & \textcolor{blue}{\tcRevisionHighlight{1.877}} & \tcRevision{6.452} & \tcRevision{2289} & \tcRevision{50.791} & \textcolor{blue}{\tcRevisionHighlight{1.301}} \\
 & 720 & \textcolor{red}{31} & \textcolor{red}{1.491} & \textcolor{red}{0.296} & \textcolor{blue}{\tcRevisionHighlight{277}} & 4096.670 & 20.838 & 925 & 854.657 & 11.684 & 396 & \tcRevision{686.853} & \tcRevision{8.302} & \tcRevision{720} & \textcolor{blue}{\tcRevisionHighlight{1.868}} & \tcRevision{11.712} & \tcRevision{2289} & \tcRevision{50.674} & \textcolor{blue}{\tcRevisionHighlight{2.063}} \\
\midrule
\multirow{4}{*}{Traffic} & 96 & \textcolor{red}{31} & \textcolor{red}{1.846} & \textcolor{red}{0.097} & \textcolor{blue}{141} & 2316.290 & 16.723 & 145 & 1586.338 & 13.280 & 214 & \tcRevision{312.620} & \tcRevision{4.751} & \tcRevision{720} & \textcolor{blue}{\tcRevisionHighlight{3.381}} & \tcRevision{5.856} & \tcRevision{5547} & \tcRevision{129.017} & \textcolor{blue}{\tcRevisionHighlight{1.863}} \\
 & 192 & \textcolor{red}{31} & \textcolor{red}{2.395} & \textcolor{red}{0.170} & \textcolor{blue}{153} & 4444.128 & 16.276 & 265 & 996.346 & 13.678 & 320 & \tcRevision{544.448} & \tcRevision{4.988} & \tcRevision{720} & \textcolor{blue}{\tcRevisionHighlight{3.464}} & \tcRevision{8.507} & \tcRevision{5547} & \tcRevision{129.259} & \textcolor{blue}{\tcRevisionHighlight{2.236}} \\
 & 336 & \textcolor{red}{31} & \textcolor{red}{2.597} & \textcolor{red}{0.309} & \textcolor{blue}{\tcRevisionHighlight{205}} & 3333.356 & 27.664 & 445 & 1323.529 & 17.069 & 689 & \tcRevision{1223.196} & \tcRevision{10.234} & \tcRevision{720} & \textcolor{blue}{\tcRevisionHighlight{3.407}} & \tcRevision{12.221} & \tcRevision{5547} & \tcRevision{128.134} & \textcolor{blue}{\tcRevisionHighlight{2.509}} \\
 & 720 & \textcolor{red}{31} & \textcolor{blue}{\tcRevisionHighlight{5.022}} & \textcolor{red}{0.553} & \textcolor{blue}{\tcRevisionHighlight{293}} & 3501.886 & 34.286 & 925 & 1723.653 & 20.692 & 518 & \tcRevision{1713.316} & \tcRevision{13.841} & \tcRevision{720} & \textcolor{red}{\tcRevisionHighlight{3.376}} & \tcRevision{19.798} & \tcRevision{5547} & \tcRevision{126.575} & \textcolor{blue}{\tcRevisionHighlight{3.749}} \\
\midrule
\multirow{4}{*}{Exchange} & 96 & \textcolor{red}{31} & \textcolor{red}{\tcRevisionHighlight{0.026}} & \textcolor{red}{0.002} & \textcolor{blue}{\tcRevision{69}} & 8.466 & 0.037 & 145 & 3.628 & 0.028 & 1712 & \tcRevision{1.036} & \textcolor{blue}{\tcRevision{0.012}} & \tcRevision{720} & \textcolor{blue}{\tcRevisionHighlight{0.036}} & \tcRevision{0.115} & \textcolor{red}{\tcRevisionHighlight{31}} & \tcRevision{0.112} & \tcRevision{0.016} \\
 & 192 & \textcolor{red}{31} & \textcolor{red}{\tcRevisionHighlight{0.029}} & \textcolor{red}{0.002} & \textcolor{blue}{\tcRevision{97}} & 5.439 & 0.038 & 265 & 3.165 & 0.028 & 1936 & \tcRevision{2.009} & \textcolor{blue}{\tcRevision{0.012}} & \tcRevision{720} & \textcolor{blue}{\tcRevisionHighlight{0.036}} & \tcRevision{0.034} & \textcolor{red}{\tcRevisionHighlight{31}} & \tcRevision{0.112} & \tcRevision{0.018} \\
 & 336 & \textcolor{red}{31} & \textcolor{red}{\tcRevisionHighlight{0.033}} & \textcolor{red}{0.002} & \textcolor{blue}{\tcRevision{133}} & 4.169 & 0.037 & 445 & \tcRevision{1.121} & 0.027 & 2272 & 1.469 & \textcolor{blue}{\tcRevision{0.013}} & \tcRevision{720} & \textcolor{blue}{\tcRevisionHighlight{0.035}} & \tcRevision{0.050} & \textcolor{red}{\tcRevisionHighlight{31}} & \tcRevision{0.106} & \tcRevision{0.019} \\
 & 720 & \textcolor{red}{31} & \textcolor{blue}{\tcRevisionHighlight{0.049}} & \textcolor{red}{0.003} & \textcolor{blue}{\tcRevision{221}} & 4.487 & 0.037 & 925 & 1.226 & 0.022 & 3168 & \tcRevision{1.035} & \textcolor{blue}{0.014} & \tcRevision{720} & \textcolor{red}{\tcRevisionHighlight{0.035}} & \tcRevision{0.069} & \textcolor{red}{\tcRevisionHighlight{31}} & \tcRevision{0.107} & \tcRevision{0.027} \\
\midrule
\multirow{4}{*}{Average} & 96 & \textcolor{red}{25} & \textcolor{red}{0.324} & \textcolor{red}{0.025} & \textcolor{blue}{110} & 601.161 & 3.658 & 135 & 254.704 & 2.751 & 931 & \tcRevision{103.804} & \tcRevision{1.023} & \tcRevision{720} & \textcolor{blue}{\tcRevisionHighlight{0.786}} & \tcRevision{1.254} & \tcRevision{1026} & \tcRevision{24.688} & \textcolor{blue}{\tcRevisionHighlight{0.387}} \\
 & 192 & \textcolor{red}{25} & \textcolor{red}{0.425} & \textcolor{red}{0.041} & \textcolor{blue}{132} & 796.324 & 3.571 & 227 & 223.711 & 2.883 & 1054 & \tcRevision{141.743} & \tcRevision{1.073} & \tcRevision{720} & \textcolor{blue}{\tcRevisionHighlight{0.777}} & \tcRevision{1.769} & \tcRevision{1026} & \tcRevision{24.989} & \textcolor{blue}{\tcRevisionHighlight{0.465}} \\
 & 336 & \textcolor{red}{25} & \textcolor{red}{0.473} & \textcolor{red}{0.067} & \textcolor{blue}{159} & 752.220 & 5.091 & 366 & \tcRevision{270.929} & 3.522 & 1288 & 274.173 & \tcRevision{2.028} & \tcRevision{720} & \textcolor{blue}{\tcRevisionHighlight{0.771}} & \tcRevision{2.550} & \tcRevision{1026} & \tcRevision{24.702} & \textcolor{blue}{\tcRevisionHighlight{0.525}} \\
 & 720 & \textcolor{red}{25} & \textcolor{blue}{\tcRevisionHighlight{0.881}} & \textcolor{red}{0.120} & \textcolor{blue}{\tcRevisionHighlight{241}} & 992.939 & 7.265 & 734 & 345.068 & 4.308 & 1736 & \tcRevision{317.474} & \tcRevision{2.898} & \tcRevision{720} & \textcolor{red}{\tcRevisionHighlight{0.765}} & \tcRevision{4.350} & \tcRevision{1026} & \tcRevision{24.516} & \textcolor{blue}{\tcRevisionHighlight{0.806}} \\
\midrule
\textbf{Overall} & All & \textcolor{red}{25} & \textcolor{red}{0.526} & \textcolor{red}{0.063} & \textcolor{blue}{160} & 785.661 & 4.896 & 366 & 273.603 & 3.366 & 1252 & \tcRevision{209.299} & \tcRevision{1.755} & \tcRevision{720} & \textcolor{blue}{\tcRevisionHighlight{0.775}} & \tcRevision{2.481} & \tcRevision{1026} & \tcRevision{24.723} & \textcolor{blue}{\tcRevisionHighlight{0.546}} \\
\bottomrule
\end{tabular}
\end{adjustbox}
\end{table}

\subsection{Model Performance under Hyperparameter Search}
\label{app:maxlookback-original-baselines}

Table~\ref{tab:maxlookback-original-baselines} reports the parameter search results. For TinyCycle, we fix $Q=\lfloor720/P\rfloor$ for each candidate period $P\in\{4,8,24,96\}$, using the longest lookback window of complete cycles that does not exceed 720 steps.
The candidate ranges for the sharing strength, mean-correction switch, and boundary-decay scale follow Appendix~\ref{app:tc-configuration}, giving 640 candidate shared configurations per dataset.
The validation MSE for each forecast horizon is divided by the minimum validation MSE for that horizon in the new candidate space, and the normalized values are averaged equally over the four horizons to select a single set of hyperparameters.
Standardization, cycle coefficients, and the boundary gain for each horizon are fitted using only the training set; the validation set is not merged into the training set for refitting after hyperparameter selection.
For $P=4,8$, the first training sample origin is moved to 720 to accommodate the extended lookback window; all other fitting rules remain unchanged.
The selected configurations are $P=24,Q=30$ for ETTh1, $P=8,Q=90$ for Weather, and $P=4,Q=180$ for the other six datasets; the actual input length is 720 steps for all eight datasets.

\tcRevision{SparseTSF, TimeBase, and MixLinear} retain the periods and training hyperparameters from the original code experiments, without matching TinyCycle's period, and all use 720-step inputs.
SparseTSF uses its linear version and, like TimeBase, retains fixed configurations; for MixLinear, the original candidates are selected by validation MSE on ETTm2, Weather, and Exchange, while fixed configurations are retained on the other datasets.
Exchange retains the extended configurations specified in the original experiment, and all three baselines select trained weights by validation MSE.
Parameter counts are measured in real-valued scalars: TinyCycle has $Q$ cycle coefficients and one boundary gain, each complex-valued parameter in MixLinear counts as two real-valued scalars, and structural hyperparameters are excluded.

\begin{table}[htbp]
\centering
\caption{TinyCycle with hyperparameters reselected on validation data after extending the lookback, compared with \tcRevision{five baselines}. $L$ is the forecast horizon and $N_\theta$ is the number of real-valued parameters. Avg. is the equally weighted mean over four horizons for each dataset; Average is the equally weighted mean over all 32 tasks. Boldface marks the lowest value for each metric in each row, based on unrounded values. }
\label{tab:maxlookback-original-baselines}
\renewcommand{\arraystretch}{1.08}
\fontsize{6.5}{7.4}\selectfont
\setlength{\tabcolsep}{1.55pt}
\begin{tabular}{@{}lc*{18}{c}@{}}
\toprule
\multirow{2}{*}{Dataset} & \multirow{2}{*}{$L$} & \multicolumn{3}{c}{TinyCycle} & \multicolumn{3}{c}{SparseTSF} & \multicolumn{3}{c}{TimeBase} & \multicolumn{3}{c}{MixLinear} & \multicolumn{3}{c}{\tcRevision{AutoARIMA}} & \multicolumn{3}{c}{\tcRevision{AutoAR}} \\
\cmidrule(lr){3-5}\cmidrule(lr){6-8}\cmidrule(lr){9-11}\cmidrule(lr){12-14}\cmidrule(lr){15-17}\cmidrule(lr){18-20}
 &  & MSE & MAE & $N_\theta$ & MSE & MAE & $N_\theta$ & MSE & MAE & $N_\theta$ & MSE & MAE & $N_\theta$ & \tcRevision{MSE} & \tcRevision{MAE} & \tcRevision{$N_\theta$} & \tcRevision{MSE} & \tcRevision{MAE} & \tcRevision{$N_\theta$} \\
\midrule
\multirow{5}{*}{ETTh1} & 96 & 0.353 & 0.393 & \textbf{31} & 0.361 & 0.388 & 145 & 0.361 & 0.384 & 214 & \textbf{0.352} & \textbf{0.383} & 69 & \tcRevision{0.886} & \tcRevision{0.578} & \tcRevision{51} & \tcRevision{0.362} & \tcRevision{0.392} & \tcRevision{720} \\
 & 192 & \textbf{0.386} & 0.416 & \textbf{31} & 0.404 & \tcRevision{\textbf{0.412}} & 265 & 0.410 & 0.415 & 242 & 0.396 & 0.423 & 113 & \tcRevision{0.941} & \tcRevision{0.606} & \tcRevision{51} & \tcRevision{0.395} & \tcRevision{0.413} & \tcRevision{720} \\
 & 336 & 0.406 & 0.433 & \textbf{31} & 0.434 & 0.428 & 445 & \textbf{0.406} & \textbf{0.416} & 284 & 0.411 & 0.434 & 137 & \tcRevision{0.971} & \tcRevision{0.626} & \tcRevision{51} & \tcRevision{0.417} & \tcRevision{0.428} & \tcRevision{720} \\
 & 720 & 0.431 & 0.468 & \textbf{31} & 0.426 & \textbf{0.447} & 925 & 0.462 & 0.461 & 396 & \tcRevision{\textbf{0.425}} & 0.458 & 293 & \tcRevision{0.990} & \tcRevision{0.643} & \tcRevision{51} & \tcRevision{0.431} & \tcRevision{0.454} & \tcRevision{720} \\
 & \textit{Avg.} & \textbf{0.394} & 0.427 & \textbf{31} & 0.406 & \tcRevision{\textbf{0.419}} & 445 & 0.410 & 0.419 & 284 & 0.396 & 0.425 & 153 & \tcRevision{0.947} & \tcRevision{0.613} & \tcRevision{51} & \tcRevision{0.401} & \tcRevision{0.422} & \tcRevision{720} \\
\midrule
\multirow{5}{*}{ETTh2} & 96 & \tcRevision{0.272} & \tcRevision{0.335} & 181 & 0.293 & 0.345 & 145 & 0.295 & 0.352 & 214 & 0.282 & 0.340 & \tcRevision{141} & \tcRevision{0.364} & \tcRevision{0.386} & \tcRevision{\textbf{38}} & \tcRevision{\textbf{0.269}} & \tcRevision{\textbf{0.335}} & \tcRevision{720} \\
 & 192 & \textbf{0.331} & \textbf{0.373} & 181 & 0.340 & 0.378 & 265 & 0.347 & 0.388 & \tcRevision{164} & 0.341 & 0.377 & 169 & \tcRevision{0.455} & \tcRevision{0.436} & \tcRevision{\textbf{38}} & \tcRevision{0.332} & \tcRevision{0.378} & \tcRevision{720} \\
 & 336 & \textbf{0.355} & \textbf{0.394} & \tcRevision{181} & 0.356 & 0.397 & 445 & 0.359 & 0.410 & 284 & 0.357 & 0.396 & 189 & \tcRevision{0.507} & \tcRevision{0.472} & \tcRevision{\textbf{38}} & \tcRevision{0.358} & \tcRevision{0.404} & \tcRevision{720} \\
 & 720 & 0.382 & \textbf{0.423} & \tcRevision{181} & \textbf{0.381} & 0.423 & 925 & 0.400 & 0.449 & 396 & 0.387 & 0.427 & 293 & \tcRevision{0.504} & \tcRevision{0.480} & \tcRevision{\textbf{38}} & \tcRevision{0.397} & \tcRevision{0.442} & \tcRevision{720} \\
 & \textit{Avg.} & \textbf{0.335} & \textbf{0.382} & \tcRevision{181} & 0.342 & 0.386 & 445 & 0.350 & 0.400 & 264.5 & 0.342 & 0.385 & 198 & \tcRevision{0.457} & \tcRevision{0.443} & \tcRevision{\textbf{38}} & \tcRevision{0.339} & \tcRevision{0.389} & \tcRevision{720} \\
\midrule
\multirow{5}{*}{ETTm1} & 96 & \tcRevision{0.310} & \tcRevision{0.354} & \tcRevision{181} & 0.314 & 0.354 & 4325 & 0.318 & 0.360 & 3714 & 0.338 & 0.378 & 1037 & \tcRevision{1.157} & \tcRevision{0.619} & \tcRevision{\textbf{50}} & \tcRevision{\textbf{0.300}} & \tcRevision{\textbf{0.344}} & \tcRevision{720} \\
 & 192 & \tcRevision{0.338} & 0.371 & \tcRevision{181} & 0.339 & \tcRevision{0.368} & 8645 & 0.360 & 0.389 & 4628 & 0.360 & 0.388 & 1343 & \tcRevision{1.192} & \tcRevision{0.640} & \tcRevision{\textbf{50}} & \tcRevision{\textbf{0.335}} & \tcRevision{\textbf{0.365}} & \tcRevision{720} \\
 & 336 & \tcRevision{0.367} & 0.388 & \tcRevision{181} & 0.367 & \tcRevision{0.386} & 15125 & 0.374 & 0.396 & 5384 & 0.390 & 0.407 & 1745 & \tcRevision{1.211} & \tcRevision{0.655} & \tcRevision{\textbf{50}} & \tcRevision{\textbf{0.365}} & \tcRevision{\textbf{0.384}} & \tcRevision{720} \\
 & 720 & 0.419 & 0.420 & \tcRevision{181} & \textbf{0.417} & \textbf{0.412} & 32405 & 0.429 & 0.430 & 4940 & 0.437 & 0.434 & 2741 & \tcRevision{1.244} & \tcRevision{0.677} & \tcRevision{\textbf{50}} & \tcRevision{0.419} & \tcRevision{0.414} & \tcRevision{720} \\
 & \textit{Avg.} & \tcRevision{0.358} & 0.383 & \tcRevision{181} & 0.359 & \tcRevision{0.380} & 15125 & 0.370 & 0.394 & 4666.5 & 0.381 & 0.402 & 1716.5 & \tcRevision{1.201} & \tcRevision{0.648} & \tcRevision{\textbf{50}} & \tcRevision{\textbf{0.354}} & \tcRevision{\textbf{0.377}} & \tcRevision{720} \\
\midrule
\multirow{5}{*}{ETTm2} & 96 & 0.167 & 0.257 & \tcRevision{181} & \tcRevision{0.164} & \tcRevision{0.254} & 4325 & 0.166 & 0.257 & 4124 & 0.179 & 0.271 & 245 & \tcRevision{0.250} & \tcRevision{0.318} & \tcRevision{\textbf{59}} & \tcRevision{\textbf{0.160}} & \tcRevision{\textbf{0.250}} & \tcRevision{720} \\
 & 192 & 0.222 & 0.294 & \tcRevision{181} & \tcRevision{0.217} & \tcRevision{0.291} & 8645 & 0.219 & 0.293 & 4628 & 0.232 & 0.306 & 397 & \tcRevision{0.323} & \tcRevision{0.362} & \tcRevision{\textbf{59}} & \tcRevision{\textbf{0.215}} & \tcRevision{\textbf{0.288}} & \tcRevision{720} \\
 & 336 & 0.274 & 0.329 & \tcRevision{181} & \tcRevision{0.269} & \tcRevision{0.326} & 15125 & 0.271 & 0.328 & 5384 & 0.284 & 0.340 & 625 & \tcRevision{0.393} & \tcRevision{0.401} & \tcRevision{\textbf{59}} & \tcRevision{\textbf{0.268}} & \tcRevision{\textbf{0.324}} & \tcRevision{720} \\
 & 720 & 0.359 & 0.382 & \tcRevision{181} & \textbf{0.351} & \textbf{0.378} & 32405 & 0.353 & 0.382 & 4940 & 0.366 & 0.390 & 1121 & \tcRevision{0.501} & \tcRevision{0.458} & \tcRevision{\textbf{59}} & \tcRevision{0.357} & \tcRevision{0.379} & \tcRevision{720} \\
 & \textit{Avg.} & 0.255 & 0.315 & \tcRevision{181} & 0.250 & \tcRevision{0.312} & 15125 & 0.252 & 0.315 & 4769 & 0.265 & 0.327 & 597 & \tcRevision{0.367} & \tcRevision{0.385} & \tcRevision{\textbf{59}} & \tcRevision{\textbf{0.250}} & \tcRevision{\textbf{0.310}} & \tcRevision{720} \\
\midrule
\multirow{5}{*}{Weather} & 96 & 0.171 & 0.229 & \textbf{91} & 0.170 & 0.224 & 4325 & \textbf{0.145} & \textbf{0.200} & 26334 & 0.179 & 0.237 & 245 & \tcRevision{0.210} & \tcRevision{0.252} & \tcRevision{141} & \tcRevision{0.168} & \tcRevision{0.221} & \tcRevision{720} \\
 & 192 & 0.213 & 0.267 & \textbf{91} & 0.214 & 0.261 & 8645 & \textbf{0.186} & \textbf{0.241} & 29862 & 0.222 & 0.273 & 397 & \tcRevision{0.253} & \tcRevision{0.290} & \tcRevision{141} & \tcRevision{0.211} & \tcRevision{0.258} & \tcRevision{720} \\
 & 336 & 0.258 & 0.305 & \textbf{91} & 0.258 & 0.294 & 15125 & \textbf{0.237} & \textbf{0.282} & 35154 & 0.269 & 0.309 & 625 & \tcRevision{0.319} & \tcRevision{0.336} & \tcRevision{141} & \tcRevision{0.257} & \tcRevision{0.293} & \tcRevision{720} \\
 & 720 & 0.318 & 0.355 & \textbf{91} & 0.321 & 0.340 & 32405 & \textbf{0.308} & \textbf{0.334} & 49266 & 0.330 & 0.351 & 1121 & \tcRevision{0.409} & \tcRevision{0.393} & \tcRevision{141} & \tcRevision{0.323} & \tcRevision{0.340} & \tcRevision{720} \\
 & \textit{Avg.} & 0.240 & 0.289 & \textbf{91} & 0.241 & 0.280 & 15125 & \textbf{0.219} & \textbf{0.264} & 35154 & 0.250 & 0.293 & 597 & \tcRevision{0.298} & \tcRevision{0.318} & \tcRevision{141} & \tcRevision{0.240} & \tcRevision{0.278} & \tcRevision{720} \\
\midrule
\multirow{5}{*}{Electricity} & 96 & \tcRevision{0.135} & \tcRevision{0.232} & 181 & 0.139 & 0.233 & 145 & 0.140 & 0.234 & 214 & 0.139 & 0.233 & \textbf{141} & \tcRevision{1.153} & \tcRevision{0.812} & \tcRevision{2289} & \tcRevision{\textbf{0.134}} & \tcRevision{\textbf{0.229}} & \tcRevision{720} \\
 & 192 & \tcRevision{0.149} & 0.246 & 181 & 0.151 & \tcRevision{0.245} & 265 & 0.155 & 0.247 & 242 & 0.154 & 0.248 & \textbf{153} & \tcRevision{1.182} & \tcRevision{0.830} & \tcRevision{2289} & \tcRevision{\textbf{0.149}} & \tcRevision{\textbf{0.242}} & \tcRevision{720} \\
 & 336 & \textbf{0.164} & 0.263 & \textbf{181} & 0.166 & \tcRevision{0.261} & 445 & 0.170 & 0.263 & 284 & 0.172 & 0.267 & 189 & \tcRevision{1.216} & \tcRevision{0.847} & \tcRevision{2289} & \tcRevision{0.166} & \tcRevision{\textbf{0.260}} & \tcRevision{720} \\
 & 720 & \textbf{0.200} & 0.299 & \textbf{181} & 0.205 & \tcRevision{\textbf{0.294}} & 925 & 0.215 & 0.300 & 396 & 0.210 & 0.300 & 277 & \tcRevision{1.267} & \tcRevision{0.868} & \tcRevision{2289} & \tcRevision{0.207} & \tcRevision{0.296} & \tcRevision{720} \\
 & \textit{Avg.} & \tcRevision{\textbf{0.162}} & 0.260 & \textbf{181} & 0.165 & \tcRevision{0.258} & 445 & 0.170 & 0.261 & 284 & 0.169 & 0.262 & 190 & \tcRevision{1.204} & \tcRevision{0.839} & \tcRevision{2289} & \tcRevision{0.164} & \tcRevision{\textbf{0.257}} & \tcRevision{720} \\
\midrule
\multirow{5}{*}{Traffic} & 96 & 0.391 & 0.270 & 181 & \tcRevision{0.389} & \textbf{0.267} & 145 & 0.396 & 0.269 & 214 & 0.392 & 0.269 & \textbf{141} & \tcRevision{1.498} & \tcRevision{0.808} & \tcRevision{5547} & \tcRevision{\textbf{0.387}} & \tcRevision{0.274} & \tcRevision{720} \\
 & 192 & 0.402 & 0.274 & 181 & \tcRevision{\textbf{0.399}} & \textbf{0.271} & 265 & 0.404 & 0.274 & 320 & 0.404 & 0.276 & \textbf{153} & \tcRevision{1.530} & \tcRevision{0.822} & \tcRevision{5547} & \tcRevision{0.402} & \tcRevision{0.279} & \tcRevision{720} \\
 & 336 & 0.416 & 0.281 & \textbf{181} & \tcRevision{\textbf{0.411}} & \textbf{0.275} & 445 & 0.418 & 0.281 & 689 & 0.416 & 0.283 & 205 & \tcRevision{1.561} & \tcRevision{0.832} & \tcRevision{5547} & \tcRevision{0.416} & \tcRevision{0.288} & \tcRevision{720} \\
 & 720 & 0.456 & 0.305 & \textbf{181} & \tcRevision{\textbf{0.447}} & \textbf{0.296} & 925 & 0.460 & 0.305 & 518 & 0.451 & 0.301 & 293 & \tcRevision{1.602} & \tcRevision{0.844} & \tcRevision{5547} & \tcRevision{0.454} & \tcRevision{0.312} & \tcRevision{720} \\
 & \textit{Avg.} & 0.416 & 0.282 & \textbf{181} & \tcRevision{\textbf{0.412}} & \textbf{0.277} & 445 & 0.420 & 0.282 & 435.25 & 0.416 & 0.282 & 198 & \tcRevision{1.548} & \tcRevision{0.827} & \tcRevision{5547} & \tcRevision{0.415} & \tcRevision{0.288} & \tcRevision{720} \\
\midrule
\multirow{5}{*}{Exchange} & 96 & 0.085 & 0.203 & \tcRevision{181} & 0.111 & 0.241 & 4325 & 0.102 & 0.227 & 10032 & \tcRevision{0.084} & \tcRevision{0.203} & 245 & \tcRevision{\textbf{0.081}} & \tcRevision{\textbf{0.196}} & \tcRevision{\textbf{31}} & \tcRevision{0.094} & \tcRevision{0.212} & \tcRevision{720} \\
 & 192 & \tcRevision{0.176} & \tcRevision{0.298} & \tcRevision{181} & 0.208 & 0.330 & 8645 & 0.215 & 0.331 & 11376 & 0.177 & 0.301 & 397 & \tcRevision{\textbf{0.167}} & \tcRevision{\textbf{0.288}} & \tcRevision{\textbf{31}} & \tcRevision{0.204} & \tcRevision{0.319} & \tcRevision{720} \\
 & 336 & 0.327 & 0.413 & \tcRevision{181} & 0.368 & 0.441 & 15125 & 0.432 & 0.468 & 13392 & \tcRevision{0.321} & \tcRevision{0.407} & 625 & \tcRevision{\textbf{0.306}} & \tcRevision{\textbf{0.398}} & \tcRevision{\textbf{31}} & \tcRevision{0.389} & \tcRevision{0.455} & \tcRevision{720} \\
 & 720 & \tcRevision{0.962} & \tcRevision{0.726} & \tcRevision{181} & 1.100 & 0.807 & 32405 & 1.308 & 0.833 & 18768 & 1.052 & 0.788 & 1121 & \tcRevision{\textbf{0.818}} & \tcRevision{\textbf{0.689}} & \tcRevision{\textbf{31}} & \tcRevision{1.127} & \tcRevision{0.815} & \tcRevision{720} \\
 & \textit{Avg.} & \tcRevision{0.387} & \tcRevision{0.410} & \tcRevision{181} & 0.447 & 0.455 & 15125 & 0.514 & 0.465 & 13392 & 0.409 & 0.425 & 597 & \tcRevision{\textbf{0.343}} & \tcRevision{\textbf{0.393}} & \tcRevision{\textbf{31}} & \tcRevision{0.454} & \tcRevision{0.450} & \tcRevision{720} \\
\midrule
Average &  & \textbf{0.319} & \textbf{0.344} & \textbf{151} & 0.328 & 0.346 & 7785 & 0.338 & 0.350 & 7406.156 & 0.328 & 0.350 & 530.812 & \tcRevision{0.796} & \tcRevision{0.558} & \tcRevision{1025.75} & \tcRevision{0.327} & \tcRevision{0.346} & \tcRevision{720} \\
\bottomrule
\end{tabular}
\end{table}

\subsection{Hyperparameter Sensitivity}
\label{app:hyperparameter-sensitivity}

We examine the distribution of test errors over the hyperparameter search spaces on ETTh1, ETTh2, ETTm1, ETTm2, and Weather, with forecast horizon $L=720$.
TinyCycle uses the 640 configurations per dataset defined in Appendix~\ref{app:maxlookback-original-baselines}: $P\in\{4,8,24,96\}$, $Q=\lfloor720/P\rfloor$, 16 sharing strengths, two mean-correction settings, and five boundary-decay scales.
For SparseTSF, TimeBase, \tcRevision{CycleNet} and MixLinear, we vary the period over $\{2,4,6,12,24,48,96,144\}$ and the nominal learning rate over $\{0.001,0.01,0.1\}$, giving 24 configurations per model and dataset.
The baselines use 720-step inputs and retain their other training settings with seed 2023. TinyCycle uses 672 steps for $P=96$ and 720 otherwise.
\tcRevision{For $P=96$, SparseTSF, TimeBase, and MixLinear copy 48 phase-aligned values from the input history to complete the cycle blocks and crop the forecast to 720 steps. CycleNet indexes its periodic template across the 720 steps directly.} MixLinear's low-frequency cutoff is capped by the available number of historical blocks.
Cycle coefficients and boundary gains are fitted on training data, while the baselines select checkpoints by validation MSE.
Every configuration is evaluated over all valid test origins and channels and contributes equally to its model's distribution.
These distributions describe sensitivity within each model's specified search space, with different candidate grids and search budgets.

\begin{figure}[htbp]
    \centering
    \includegraphics[width=\linewidth]{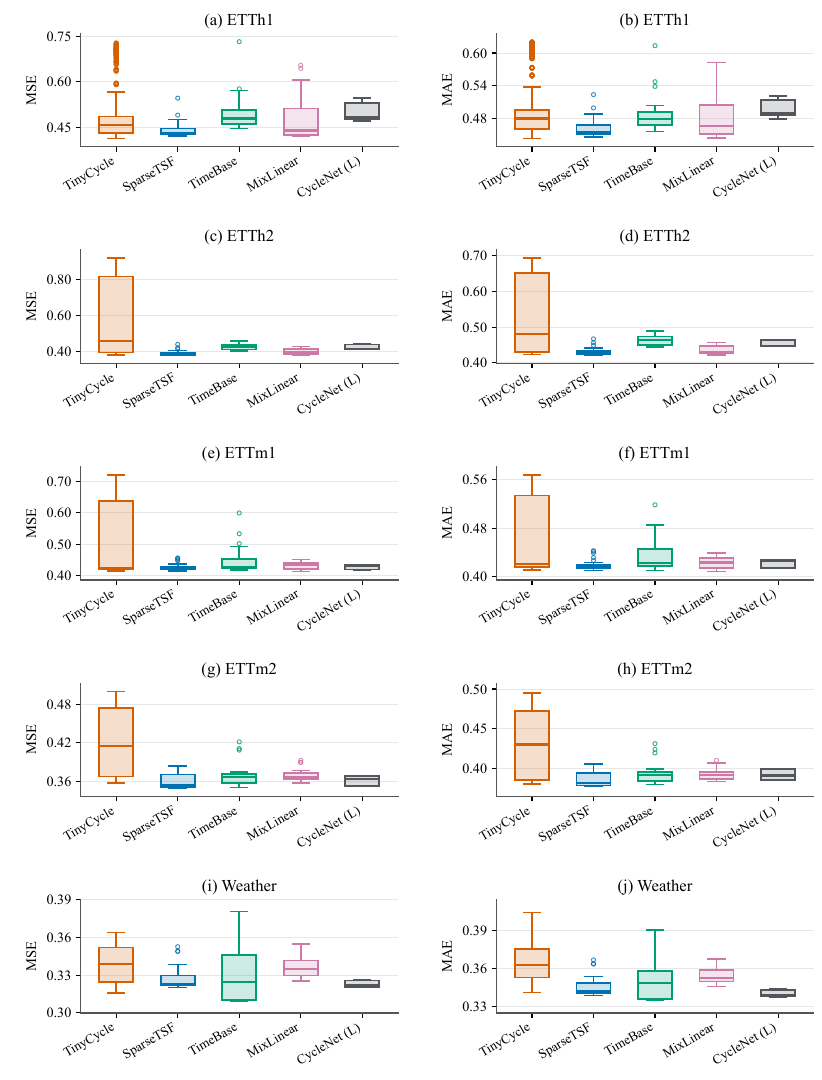}
    \caption{\tcRevision{Hyperparameter sensitivity at forecast horizon 720.} \tcRevision{Each row corresponds to one dataset, with test MSE on the left and MAE on the right. TinyCycle contributes 640 configurations per dataset.} Boxes show the median and interquartile range, whiskers extend to the most extreme observations within $1.5$ interquartile ranges, and points show all remaining observations. Full error ranges are retained. The distributions represent the respective hyperparameter grids rather than repeated random seeds.}
    \label{fig:search-space-sensitivity}
\end{figure}

Figure~\ref{fig:search-space-sensitivity} shows that TinyCycle is sensitive to hyperparameter selection.
Its test MSE interquartile ranges are $[0.394,0.816]$ on ETTh2 and $[0.420,0.637]$ on ETTm1, compared with $[0.382,0.393]$ and $[0.419,0.428]$ for SparseTSF.
\tcRevision{CycleNet (Linear) has MSE interquartile ranges of $[0.411,0.438]$ on ETTh2 and $[0.419,0.433]$ on ETTm1. SparseTSF has the lowest median MSE and MAE on the four ETT datasets. On Weather, CycleNet has median MSE and MAE of $0.322$ and $0.339$.}
TinyCycle relies on modeling stable, cycle-aligned Structure, and its period, sharing strength, mean correction, and boundary decay affect how that Structure is extrapolated.
The observed spread makes validation-based hyperparameter selection important for its long-horizon accuracy.

\paragraph{Search cost.}
Closed-form fitting keeps this search inexpensive in absolute terms.
On an ARM-based Mac using two CPU threads, the core computation for TinyCycle's 640-configuration search, jointly covering horizons 96, 192, 336, and 720, takes 5.16--9.64 seconds per dataset across these five datasets.
This includes fitting, validation scoring, and result writing, but excludes data loading, standardization, final configuration selection, and test evaluation.
The shared training statistics and closed-form coefficient and boundary-gain solutions reduce the cost of evaluating the grid.
For the main-result configurations in Table~\ref{tab:efficiency-by-horizon}, fitting TinyCycle at horizon 720 takes 0.046--0.202 seconds across these datasets, less than the mean time per training epoch of \tcRevision{SparseTSF, TimeBase, and MixLinear} on the same dataset and four-core CPU.
Thus, TinyCycle requires careful hyperparameter selection, but the measured core search computation remains below ten seconds per dataset.

\section{Supplementary Experiments}
\label{app:supplementary-experiments}

\subsection{Diagnostic Settings and Recovery Results for Structure and Dynamics}
\label{app:structure-diagnostics}
\label{app:structure-diagnostic-scope}

\paragraph{Prefix decomposition and aggregation.}
The 192-, 336-, and 720-step prefixes are taken from the same H720 forecast, using the set of origins from the complete task, and phase means are computed independently within each prefix; incomplete cycles are averaged using the actual number of occurrences of each phase. These prefixes are not separate forecasting tasks with shorter horizons. Recovery scores are normalized within each setting according to Eq.~\eqref{eq:component-recovery-score} and then averaged equally over models and datasets; a score is undefined when its denominator is zero.

The actual MSE is decomposed orthogonally according to Eq.~\eqref{eq:state-error-decomposition}, and MAE is allocated symmetrically according to Eq.~\eqref{eq:actual-mae-allocation}. The allocated values sum to the actual total MAE, unlike the two independently computed component MAEs. Error shares are computed by first averaging the component and total errors over models, then averaging equally over datasets, and finally taking their ratio; they are neither averages of per-setting shares nor shares of improvement between models.

The energy share of the predicted Structure is
\begin{equation}
    q_S(H)=\frac{\sum_{o,h,j}\widehat S_{o,h,j}^{\,2}}
                   {\sum_{o,h,j}\widehat Y_{o,h,j}^{\,2}},\qquad
    q_R(H)=1-q_S(H),
    \label{eq:q1-prediction-energy-share}
\end{equation}
where the sums are restricted to the current prefix. In the tables, component and total energies are first averaged over models before computing their ratio for each dataset; cross-dataset summaries likewise average the energies equally before taking their ratio. Each ground-truth trajectory is counted once per dataset, and predictions are not averaged beforehand to form an ensemble. Table~\ref{tab:q1-three-lengths} presents macro-averaged summaries, and Table~\ref{tab:q1-prefix-recovery-energy} combines per-dataset recovery, energy, and actual errors. Dynamic columns are omitted only for complementary shares; recovery scores retain both components.

\begin{table}[htbp]
\centering
\small
\caption{Summary of eleven models at three prefix lengths (\%). Recovery scores are reported separately for Structure and Dynamics. The remaining columns show Structure shares; the corresponding Dynamic shares equal $100$ minus each value.}
\label{tab:q1-three-lengths}
\fontsize{9}{10}\selectfont
\setlength{\tabcolsep}{2.3pt}
\begin{tabular}{@{}*{6}{c}@{}}
\toprule
$H$ & Structure recovery & Dynamic recovery & MSE share & MAE share & Predicted energy share \\
\midrule
192 & 84.30 & 9.05 & 53.47 & 56.29 & 96.89 \\
336 & 84.17 & 7.65 & 46.19 & 50.03 & 96.67 \\
720 & 81.98 & 5.82 & 41.89 & 46.88 & 96.56 \\
\bottomrule
\end{tabular}
\end{table}

\begin{table}[htbp]
\centering
\footnotesize
\caption{Recovery, energy, and errors of eleven models by dataset and prefix length. Recovery scores and energy shares are percentages. For energy and errors, only Structure shares are shown; Dynamic shares equal $100$ minus the Structure shares. Profile recovery removes the level of each window. Appendix~\ref{app:structure-diagnostics} specifies the aggregation order.}
\label{tab:q1-prefix-recovery-energy}
\label{tab:q1-prefix-error-shares}
\scriptsize
\renewcommand{\arraystretch}{1.06}
\fontsize{7}{8}\selectfont
\setlength{\tabcolsep}{2.3pt}
\begin{tabular}{@{}lc*{9}{c}@{}}
\toprule
& & \multicolumn{3}{c}{Recovery score} & \multicolumn{2}{c}{Structure energy\%} & \multicolumn{2}{c}{MSE} & \multicolumn{2}{c}{MAE} \\
\cmidrule(lr){3-5}\cmidrule(lr){6-7}\cmidrule(lr){8-9}\cmidrule(lr){10-11}
Dataset & $H$ & Structure & Profile & Dynamics & Predicted & True & Total MSE & Structure\% & Total MAE & Structure\% \\
\midrule
ETTh1 & 192 & 80.13 & 72.37 & -4.36 & 97.83 & 78.10 & 0.409 & 40.45 & 0.421 & 44.31 \\
ETTh1 & 336 & 82.17 & 75.72 & -4.48 & 97.57 & 74.59 & 0.424 & 33.38 & 0.436 & 40.35 \\
ETTh1 & 720 & 81.14 & 79.74 & -5.83 & 96.99 & 70.96 & 0.484 & 30.34 & 0.482 & 40.29 \\
\midrule
ETTh2 & 192 & 94.84 & 51.72 & -0.76 & 99.69 & 94.78 & 0.315 & 48.18 & 0.365 & 49.80 \\
ETTh2 & 336 & 94.75 & 56.34 & -0.82 & 99.61 & 93.47 & 0.355 & 42.73 & 0.396 & 45.96 \\
ETTh2 & 720 & 93.71 & 59.77 & -4.07 & 99.40 & 91.31 & 0.460 & 38.83 & 0.463 & 42.97 \\
\midrule
ETTm1 & 192 & 72.26 & 62.79 & -7.02 & 98.60 & 90.71 & 0.391 & 71.69 & 0.396 & 66.24 \\
ETTm1 & 336 & 71.49 & 63.27 & -8.62 & 97.81 & 85.48 & 0.446 & 60.70 & 0.421 & 57.31 \\
ETTm1 & 720 & 68.18 & 62.32 & -6.95 & 97.56 & 79.35 & 0.524 & 53.35 & 0.457 & 51.38 \\
\midrule
ETTm2 & 192 & 94.13 & 32.25 & -2.86 & 99.80 & 97.86 & 0.251 & 72.28 & 0.312 & 67.55 \\
ETTm2 & 336 & 93.72 & 40.79 & -3.07 & 99.61 & 96.29 & 0.312 & 61.24 & 0.350 & 58.88 \\
ETTm2 & 720 & 92.55 & 47.95 & -2.82 & 99.56 & 94.40 & 0.403 & 55.01 & 0.405 & 54.24 \\
\midrule
Weather & 192 & 70.00 & 18.01 & 0.78 & 99.17 & 93.62 & 0.210 & 81.62 & 0.256 & 82.42 \\
Weather & 336 & 68.16 & 25.76 & -0.82 & 98.51 & 84.76 & 0.263 & 63.72 & 0.295 & 65.22 \\
Weather & 720 & 62.53 & 33.26 & -1.14 & 97.89 & 75.27 & 0.339 & 52.99 & 0.345 & 57.47 \\
\midrule
Electricity & 192 & 91.71 & 94.80 & 34.33 & 94.95 & 87.07 & 0.156 & 45.95 & 0.253 & 47.79 \\
Electricity & 336 & 91.00 & 94.76 & 30.32 & 94.90 & 85.54 & 0.177 & 43.32 & 0.272 & 46.25 \\
Electricity & 720 & 88.45 & 94.07 & 25.00 & 94.91 & 83.43 & 0.222 & 43.67 & 0.307 & 46.56 \\
\midrule
Traffic & 192 & 87.02 & 88.06 & 43.20 & 80.14 & 65.87 & 0.420 & 30.60 & 0.277 & 39.78 \\
Traffic & 336 & 87.94 & 89.02 & 41.00 & 79.94 & 63.88 & 0.437 & 26.55 & 0.287 & 36.91 \\
Traffic & 720 & 87.33 & 88.67 & 36.55 & 80.34 & 61.77 & 0.482 & 24.39 & 0.311 & 35.35 \\
\bottomrule
\end{tabular}

\end{table}

\paragraph{Profile recovery after removing the level.}
\label{app:component-recovery}
To evaluate the repeated profile separately, let
\begin{equation}
    C_{o,h,j}=S_{o,h,j}-\mu_{o,j},\qquad
    \widehat C_{o,h,j}=\widehat S_{o,h,j}-\widehat\mu_{o,j},
    \label{eq:centered-component-recovery}
\end{equation}
where $\mu,\widehat\mu$ are the window means of the ground truth and prediction, respectively, within the current prefix, and the same recovery score is applied to $C$. The demeaned profile has nonzero energy on all seven datasets. Among the eleven models in the prefix summaries, the full 720-step macro-averaged recovery scores for Structure, profile, and Dynamics are 81.98\%, 66.54\%, and 5.82\%, respectively. In all 77/77 settings, Dynamic recovery is lower than both Structure and profile recovery, with a minimum gap of 0.013, or approximately 1.28 percentage points, relative to the latter. \tcRevision{Table~\ref{tab:component-recovery-full} includes 14 models and retains all per-setting scores. Over the seven datasets, AutoARIMA averages 26.7, 1.5, and -0.8\% for Structure, profile, and Dynamic recovery, respectively.}

\begin{table}[htbp]
\centering
\scriptsize
\caption{Complete component recovery scores for \tcRevision{fourteen models} at $H=720$ (\%). Profile denotes the demeaned profile. All negative values are retained; a zero score indicates the same error as predicting a zero component.}
\label{tab:component-recovery-full}
\fontsize{3.8}{5.2}\selectfont
\setlength{\tabcolsep}{2.05pt}
\begin{tabular}{@{}l*{21}{c}@{}}
\toprule
Model & \multicolumn{3}{c}{ETTh1} & \multicolumn{3}{c}{ETTh2} & \multicolumn{3}{c}{ETTm1} & \multicolumn{3}{c}{ETTm2} & \multicolumn{3}{c}{Weather} & \multicolumn{3}{c}{Electricity} & \multicolumn{3}{c}{Traffic} \\
\cmidrule(lr){2-4}\cmidrule(lr){5-7}\cmidrule(lr){8-10}\cmidrule(lr){11-13}\cmidrule(lr){14-16}\cmidrule(lr){17-19}\cmidrule(lr){20-22}
 & Structure & Profile & Dynamics & Structure & Profile & Dynamics & Structure & Profile & Dynamics & Structure & Profile & Dynamics & Structure & Profile & Dynamics & Structure & Profile & Dynamics & Structure & Profile & Dynamics \\
\midrule
TinyCycle & 85.67 & 88.74 & 0.09 & 95.26 & 64.08 & -1.60 & 77.21 & 69.19 & -1.48 & 93.69 & 53.88 & 0.75 & 64.54 & 26.23 & 1.20 & 90.16 & 95.73 & 26.04 & 90.31 & 91.92 & 36.36 \\
SparseTSF & 86.72 & 86.33 & -1.36 & 95.87 & 73.55 & 3.13 & 76.05 & 65.35 & -0.17 & 93.54 & 47.33 & 1.62 & 64.66 & 38.63 & 2.08 & 89.90 & 95.98 & 27.61 & 90.37 & 91.99 & 37.76 \\
GTR & 82.77 & 84.40 & -8.05 & 95.22 & 59.97 & -1.71 & 77.21 & 71.08 & -2.79 & 93.86 & 60.21 & -0.87 & 65.45 & 41.99 & 0.44 & 90.54 & 96.39 & 30.64 & 89.17 & 90.79 & 38.31 \\
PhaseFormer & 87.35 & 85.68 & -1.28 & 94.78 & 35.80 & -0.01 & 78.36 & 69.25 & 0.49 & 93.90 & 51.58 & 2.48 & 65.93 & 32.42 & 2.82 & 90.04 & 95.96 & 29.92 & 90.95 & 92.41 & 38.89 \\
Chronos-2 & 86.38 & 86.76 & -8.28 & 96.03 & 76.21 & -4.72 & 74.22 & 66.90 & -11.14 & 93.28 & 56.21 & -9.51 & 53.81 & 40.63 & -22.39 & 89.23 & 96.04 & 29.21 & 90.11 & 91.70 & 39.37 \\
Toto2-1B & 86.19 & 84.81 & -2.59 & 95.35 & 75.10 & -1.70 & 71.27 & 61.17 & -5.77 & 92.93 & 54.58 & -1.60 & 64.87 & 38.68 & -1.45 & 90.12 & 96.16 & 30.66 & 90.47 & 92.15 & 39.53 \\
PatchTST & 75.71 & 85.75 & -24.90 & 94.55 & 71.94 & -9.39 & 77.76 & 70.37 & -11.74 & 92.90 & 48.94 & -4.14 & 64.31 & 38.10 & 0.64 & 89.78 & 95.52 & 26.56 & 90.69 & 92.25 & 38.57 \\
iTransformer & 77.59 & 78.44 & -4.65 & 94.94 & 48.42 & -1.08 & 76.05 & 69.23 & -1.11 & 93.40 & 41.66 & -0.32 & 64.00 & 34.02 & 1.27 & 89.97 & 95.34 & 21.80 & 89.63 & 91.24 & 35.61 \\
TimeMixer & 81.36 & 83.93 & -6.52 & 94.00 & 61.45 & -0.47 & 78.06 & 71.05 & -3.16 & 93.63 & 54.74 & -2.27 & 65.74 & 40.48 & 0.89 & 88.91 & 96.20 & 27.17 & 90.41 & 92.52 & 39.88 \\
DLinear & 80.90 & 81.08 & -3.17 & 83.92 & 64.03 & -25.05 & 77.64 & 69.52 & -0.22 & 91.32 & 55.38 & -4.84 & 64.32 & 33.32 & 1.95 & 90.50 & 95.94 & 24.34 & 89.88 & 91.82 & 35.22 \\
Moirai-2 & 61.89 & 31.20 & -3.46 & 90.90 & 26.89 & -2.19 & -13.87 & 2.48 & -39.39 & 85.56 & 2.96 & -12.28 & 50.21 & 1.34 & 0.07 & 73.81 & 75.55 & 1.08 & 58.70 & 56.52 & 22.57 \\
\tcRevision{CycleNet (Linear)} & \tcRevision{82.20} & \tcRevision{87.98} & \tcRevision{-6.10} & \tcRevision{94.91} & \tcRevision{79.79} & \tcRevision{0.20} & \tcRevision{79.09} & \tcRevision{72.64} & \tcRevision{-2.44} & \tcRevision{93.92} & \tcRevision{64.76} & \tcRevision{-1.75} & \tcRevision{65.48} & \tcRevision{38.68} & \tcRevision{1.94} & \tcRevision{90.15} & \tcRevision{96.28} & \tcRevision{27.94} & \tcRevision{90.56} & \tcRevision{92.29} & \tcRevision{37.74} \\
\tcRevision{AutoAR} & \tcRevision{85.98} & \tcRevision{86.77} & \tcRevision{-0.95} & \tcRevision{95.49} & \tcRevision{77.30} & \tcRevision{0.52} & \tcRevision{78.35} & \tcRevision{71.80} & \tcRevision{-0.18} & \tcRevision{93.87} & \tcRevision{61.16} & \tcRevision{0.70} & \tcRevision{65.44} & \tcRevision{39.39} & \tcRevision{0.49} & \tcRevision{89.86} & \tcRevision{95.80} & \tcRevision{26.77} & \tcRevision{89.99} & \tcRevision{91.58} & \tcRevision{37.14} \\
\tcRevision{AutoARIMA} & \tcRevision{14.16} & \tcRevision{5.83} & \tcRevision{-1.03} & \tcRevision{91.77} & \tcRevision{0.66} & \tcRevision{0.16} & \tcRevision{-15.72} & \tcRevision{0.36} & \tcRevision{0.03} & \tcRevision{89.08} & \tcRevision{-0.18} & \tcRevision{-0.02} & \tcRevision{47.58} & \tcRevision{0.35} & \tcRevision{0.06} & \tcRevision{-30.34} & \tcRevision{2.03} & \tcRevision{-3.70} & \tcRevision{-9.97} & \tcRevision{1.41} & \tcRevision{-1.25} \\
\bottomrule
\end{tabular}
\end{table}

\subsection{Sources of Performance Gains across Models}
\label{sec:exp-performance-sources}
\label{app:model-performance-sources}

We separately examine the gains of lightweight models over the historical mean, the improvements of supervised models over lightweight references, and the direct component errors and cancellation terms of TSFMs; each analysis retains its own reference and normalization denominator.

\subsubsection{Gains of Lightweight and Supervised Models}
\label{app:performance-sources}

\paragraph{Lightweight models relative to the historical mean.}
TinyCycle uses its original frozen configuration before the lookback extension, and SparseTSF retains its matched-period configuration, with the mean of the most recent 720 historical steps as the reference. MAE contributions are attributed by symmetric replacement according to Eq.~\eqref{eq:mae-component-allocation}. Structure contributions and total improvements are averaged separately over the eight datasets before their ratio is computed. For TinyCycle and SparseTSF, Table~\ref{tab:lightweight-source-attribution} shows that Structure accounts for 92.83\% and 92.26\% of the MSE improvements and 94.31\% and 94.51\% of the MAE improvements, respectively, exceeding half on every dataset. Table~\ref{tab:lightweight-dynamic-removal} retains the results after removing the Dynamic components of the lightweight models; Dynamics still provide considerable value on datasets such as Traffic. \tcRevision{Exchange is the only dataset where AutoARIMA improves on the historical mean in MSE and MAE. Across all eight datasets, removing its Dynamic component reduces mean MSE from 0.915 to 0.913 on the complete-cycle scoring windows.}

\begin{table}[htbp]
\centering
\footnotesize
\caption{Error reductions of lightweight models relative to the baseline that predicts the mean of the 720-step input. \tcRevision{Shares are shown for positive total gains.}}
\label{tab:lightweight-source-attribution}
\footnotesize
\renewcommand{\arraystretch}{1.04}
\fontsize{6.5}{7.4}\selectfont
\setlength{\tabcolsep}{2.3pt}
\begin{tabular}{@{}l*{7}{c}@{}}
\toprule
Dataset & Model & MSE Total gain & MSE Structure gain & MSE share (\%) & MAE Total gain & MAE Structure gain & MAE share (\%) \\
\midrule
ETTh1 & TinyCycle & 0.304 & 0.304 & 99.90 & 0.159 & 0.159 & 100.55 \\
ETTh1 & SparseTSF & 0.308 & 0.312 & 101.41 & 0.178 & 0.182 & 101.83 \\
\tcRevision{ETTh1} & \tcRevision{AutoARIMA} & \tcRevision{-0.256} & \tcRevision{-0.253} & \tcRevision{\textemdash} & \tcRevision{-0.018} & \tcRevision{-0.018} & \tcRevision{\textemdash} \\
ETTh2 & TinyCycle & 0.024 & 0.028 & 118.06 & 0.028 & 0.029 & 104.77 \\
ETTh2 & SparseTSF & 0.054 & 0.046 & 84.34 & 0.039 & 0.035 & 90.91 \\
\tcRevision{ETTh2} & \tcRevision{AutoARIMA} & \tcRevision{-0.070} & \tcRevision{-0.071} & \tcRevision{\textemdash} & \tcRevision{-0.019} & \tcRevision{-0.019} & \tcRevision{\textemdash} \\
ETTm1 & TinyCycle & 0.289 & 0.292 & 101.28 & 0.145 & 0.148 & 101.96 \\
ETTm1 & SparseTSF & 0.279 & 0.279 & 100.05 & 0.144 & 0.144 & 100.05 \\
\tcRevision{ETTm1} & \tcRevision{AutoARIMA} & \tcRevision{-0.529} & \tcRevision{-0.529} & \tcRevision{\textemdash} & \tcRevision{-0.106} & \tcRevision{-0.106} & \tcRevision{\textemdash} \\
ETTm2 & TinyCycle & 0.064 & 0.063 & 98.72 & 0.054 & 0.053 & 98.12 \\
ETTm2 & SparseTSF & 0.059 & 0.057 & 96.18 & 0.045 & 0.045 & 98.79 \\
\tcRevision{ETTm2} & \tcRevision{AutoARIMA} & \tcRevision{-0.072} & \tcRevision{-0.072} & \tcRevision{\textemdash} & \tcRevision{-0.022} & \tcRevision{-0.022} & \tcRevision{\textemdash} \\
Weather & TinyCycle & 0.045 & 0.043 & 95.81 & 0.023 & 0.021 & 91.31 \\
Weather & SparseTSF & 0.047 & 0.044 & 93.01 & 0.045 & 0.042 & 93.02 \\
\tcRevision{Weather} & \tcRevision{AutoARIMA} & \tcRevision{-0.038} & \tcRevision{-0.038} & \tcRevision{\textemdash} & \tcRevision{-0.005} & \tcRevision{-0.005} & \tcRevision{\textemdash} \\
Electricity & TinyCycle & 0.691 & 0.648 & 93.72 & 0.479 & 0.452 & 94.32 \\
Electricity & SparseTSF & 0.692 & 0.646 & 93.35 & 0.483 & 0.454 & 93.96 \\
\tcRevision{Electricity} & \tcRevision{AutoARIMA} & \tcRevision{-0.370} & \tcRevision{-0.363} & \tcRevision{\textemdash} & \tcRevision{-0.091} & \tcRevision{-0.089} & \tcRevision{\textemdash} \\
Traffic & TinyCycle & 0.975 & 0.766 & 78.58 & 0.502 & 0.438 & 87.33 \\
Traffic & SparseTSF & 0.984 & 0.767 & 77.95 & 0.509 & 0.442 & 86.86 \\
\tcRevision{Traffic} & \tcRevision{AutoARIMA} & \tcRevision{-0.172} & \tcRevision{-0.165} & \tcRevision{\textemdash} & \tcRevision{-0.040} & \tcRevision{-0.038} & \tcRevision{\textemdash} \\
Exchange & TinyCycle & 0.600 & 0.633 & 105.48 & 0.208 & 0.206 & 98.98 \\
Exchange & SparseTSF & 0.525 & 0.569 & 108.44 & 0.153 & 0.165 & 108.00 \\
\tcRevision{Exchange} & \tcRevision{AutoARIMA} & \tcRevision{0.698} & \tcRevision{0.700} & \tcRevision{100.30} & \tcRevision{0.232} & \tcRevision{0.234} & \tcRevision{100.76} \\
\midrule
Eight-dataset mean & TinyCycle & 0.374 & 0.347 & 92.83 & 0.200 & 0.188 & 94.31 \\
Eight-dataset mean & SparseTSF & 0.368 & 0.340 & 92.26 & 0.199 & 0.189 & 94.51 \\
\tcRevision{Eight-dataset mean} & \tcRevision{AutoARIMA} & \tcRevision{-0.101} & \tcRevision{-0.099} & \tcRevision{\textemdash} & \tcRevision{-0.009} & \tcRevision{-0.008} & \tcRevision{\textemdash} \\
\bottomrule
\end{tabular}

\end{table}

\begin{table}[htbp]
\centering
\footnotesize
\caption{Per-dataset errors and relative increases after removing the Dynamic component of lightweight models. Table~\ref{tab:performance-source-components-full} reports the original per-dataset MSE and MAE; each relative increase uses the corresponding original model error as its denominator. The original macro-average MSE/MAE across eight datasets is 0.440/0.422 for TinyCycle, 0.446/0.422 for SparseTSF, and \tcRevision{0.915/0.630 for AutoARIMA.}}
\label{tab:lightweight-dynamic-removal}
\footnotesize
\renewcommand{\arraystretch}{1.04}
\fontsize{7}{8}\selectfont
\setlength{\tabcolsep}{2.3pt}
\begin{tabular}{@{}l*{5}{c}@{}}
\toprule
Dataset & Model & Structure only MSE & MSE increase (\%) & Structure only MAE & MAE increase (\%) \\
\midrule
ETTh1 & TinyCycle & 0.430 & 0.07 & 0.464 & -0.43 \\
ETTh1 & SparseTSF & 0.422 & -1.02 & 0.442 & -0.90 \\
\tcRevision{ETTh1} & \tcRevision{AutoARIMA} & \tcRevision{0.987} & \tcRevision{-0.33} & \tcRevision{0.643} & \tcRevision{-0.04} \\
ETTh2 & TinyCycle & 0.405 & -1.06 & 0.431 & -0.34 \\
ETTh2 & SparseTSF & 0.388 & 2.23 & 0.426 & 0.87 \\
\tcRevision{ETTh2} & \tcRevision{AutoARIMA} & \tcRevision{0.504} & \tcRevision{0.09} & \tcRevision{0.480} & \tcRevision{0.07} \\
ETTm1 & TinyCycle & 0.421 & -0.87 & 0.421 & -0.58 \\
ETTm1 & SparseTSF & 0.434 & -0.03 & 0.424 & -0.08 \\
\tcRevision{ETTm1} & \tcRevision{AutoARIMA} & \tcRevision{1.243} & \tcRevision{0.00} & \tcRevision{0.675} & \tcRevision{0.02} \\
ETTm2 & TinyCycle & 0.354 & 0.23 & 0.376 & 0.22 \\
ETTm2 & SparseTSF & 0.360 & 0.64 & 0.384 & 0.03 \\
\tcRevision{ETTm2} & \tcRevision{AutoARIMA} & \tcRevision{0.489} & \tcRevision{-0.01} & \tcRevision{0.452} & \tcRevision{0.01} \\
Weather & TinyCycle & 0.328 & 0.58 & 0.367 & 0.82 \\
Weather & SparseTSF & 0.327 & 1.01 & 0.345 & 0.89 \\
\tcRevision{Weather} & \tcRevision{AutoARIMA} & \tcRevision{0.409} & \tcRevision{0.02} & \tcRevision{0.393} & \tcRevision{0.08} \\
Electricity & TinyCycle & 0.249 & 21.09 & 0.330 & 10.38 \\
Electricity & SparseTSF & 0.251 & 22.40 & 0.328 & 11.29 \\
\tcRevision{Electricity} & \tcRevision{AutoARIMA} & \tcRevision{1.260} & \tcRevision{-0.49} & \tcRevision{0.867} & \tcRevision{-0.16} \\
Traffic & TinyCycle & 0.664 & 45.85 & 0.402 & 32.66 \\
Traffic & SparseTSF & 0.664 & 48.53 & 0.401 & 35.70 \\
\tcRevision{Traffic} & \tcRevision{AutoARIMA} & \tcRevision{1.595} & \tcRevision{-0.45} & \tcRevision{0.842} & \tcRevision{-0.21} \\
Exchange & TinyCycle & 0.883 & -3.59 & 0.713 & -0.05 \\
Exchange & SparseTSF & 0.946 & -4.48 & 0.750 & -2.41 \\
\tcRevision{Exchange} & \tcRevision{AutoARIMA} & \tcRevision{0.816} & \tcRevision{-0.26} & \tcRevision{0.689} & \tcRevision{-0.07} \\
\midrule
Eight-dataset mean & TinyCycle & 0.467 & 6.09 & 0.438 & 3.77 \\
Eight-dataset mean & SparseTSF & 0.474 & 6.40 & 0.438 & 3.63 \\
\tcRevision{Eight-dataset mean} & \tcRevision{AutoARIMA} & \tcRevision{0.913} & \tcRevision{-0.25} & \tcRevision{0.630} & \tcRevision{-0.06} \\
\bottomrule
\end{tabular}

\end{table}

\paragraph{Component errors and scoring windows.}
The five error terms are decomposed according to Eq.~\eqref{eq:performance-source-five-parts}. The common direction is the demeaned phase profile of the true future, normalized to unit root mean square and set to zero when its energy is zero; it is used only for post hoc analysis. The residual waveform is a subcomponent of Dynamics. Table~\ref{tab:performance-source-components-full} combines per-dataset errors and macro-averages over seven datasets, listing Exchange separately and excluding it from the summary of datasets with natural daily cycles. 

\begin{table}[htbp]
\centering
\footnotesize
\caption{Per-dataset errors and components for fixed models, followed by equally weighted macro-averages over the seven datasets with natural daily periods. Exchange is reported only at the dataset level. Macro-average MAE is not shown.}
\label{tab:performance-source-components-full}
\label{tab:performance-source-components}
\renewcommand{\arraystretch}{0.94}
\setlength{\aboverulesep}{0.5pt}
\setlength{\belowrulesep}{0.7pt}
\fontsize{6.5}{6.4}\selectfont
\setlength{\tabcolsep}{2.3pt}
\begin{adjustbox}{max totalheight=.92\textheight}
\begin{tabular}{@{}l*{6}{c}@{}}
\toprule
Dataset & Model & MSE & MAE & Structure MSE & Dynamics MSE & Remaining waveform \\
\midrule
ETTh1 & TinyCycle & 0.430 & 0.466 & 0.112 & 0.318 & 0.106 \\
ETTh1 & SparseTSF & 0.426 & 0.446 & 0.103 & 0.323 & 0.108 \\
ETTh1 & PatchTST & 0.587 & 0.541 & 0.189 & 0.398 & 0.136 \\
ETTh1 & iTransformer & 0.508 & 0.509 & 0.175 & 0.333 & 0.119 \\
ETTh1 & TimeMixer & 0.485 & 0.486 & 0.145 & 0.339 & 0.112 \\
ETTh1 & DLinear & 0.477 & 0.499 & 0.149 & 0.329 & 0.108 \\
ETTh1 & GTR & 0.478 & 0.480 & 0.134 & 0.344 & 0.124 \\
ETTh1 & PhaseFormer & 0.421 & 0.443 & 0.099 & 0.323 & 0.108 \\
\tcRevision{ETTh1} & \tcRevision{CycleNet (Linear)} & \tcRevision{0.477} & \tcRevision{0.482} & \tcRevision{0.139} & \tcRevision{0.338} & \tcRevision{0.115} \\
\tcRevision{ETTh1} & \tcRevision{AutoAR} & \tcRevision{0.431} & \tcRevision{0.454} & \tcRevision{0.109} & \tcRevision{0.322} & \tcRevision{0.108} \\
\tcRevision{ETTh1} & \tcRevision{AutoARIMA} & \tcRevision{0.990} & \tcRevision{0.643} & \tcRevision{0.668} & \tcRevision{0.322} & \tcRevision{0.108} \\
\midrule
ETTh2 & TinyCycle & 0.410 & 0.433 & 0.135 & 0.275 & 0.065 \\
ETTh2 & SparseTSF & 0.379 & 0.423 & 0.117 & 0.262 & 0.065 \\
ETTh2 & PatchTST & 0.451 & 0.471 & 0.155 & 0.296 & 0.069 \\
ETTh2 & iTransformer & 0.417 & 0.445 & 0.144 & 0.273 & 0.069 \\
ETTh2 & TimeMixer & 0.442 & 0.460 & 0.170 & 0.272 & 0.068 \\
ETTh2 & DLinear & 0.795 & 0.635 & 0.457 & 0.338 & 0.066 \\
ETTh2 & GTR & 0.411 & 0.446 & 0.136 & 0.275 & 0.076 \\
ETTh2 & PhaseFormer & 0.419 & 0.450 & 0.148 & 0.271 & 0.065 \\
\tcRevision{ETTh2} & \tcRevision{CycleNet (Linear)} & \tcRevision{0.415} & \tcRevision{0.449} & \tcRevision{0.145} & \tcRevision{0.270} & \tcRevision{0.068} \\
\tcRevision{ETTh2} & \tcRevision{AutoAR} & \tcRevision{0.397} & \tcRevision{0.442} & \tcRevision{0.128} & \tcRevision{0.269} & \tcRevision{0.065} \\
\tcRevision{ETTh2} & \tcRevision{AutoARIMA} & \tcRevision{0.504} & \tcRevision{0.480} & \tcRevision{0.234} & \tcRevision{0.270} & \tcRevision{0.065} \\
\midrule
ETTm1 & TinyCycle & 0.425 & 0.424 & 0.199 & 0.226 & 0.085 \\
ETTm1 & SparseTSF & 0.435 & 0.425 & 0.212 & 0.223 & 0.084 \\
ETTm1 & PatchTST & 0.443 & 0.444 & 0.194 & 0.249 & 0.099 \\
ETTm1 & iTransformer & 0.434 & 0.435 & 0.209 & 0.225 & 0.087 \\
ETTm1 & TimeMixer & 0.420 & 0.425 & 0.191 & 0.229 & 0.087 \\
ETTm1 & DLinear & 0.418 & 0.416 & 0.195 & 0.223 & 0.085 \\
ETTm1 & GTR & 0.428 & 0.425 & 0.199 & 0.229 & 0.091 \\
ETTm1 & PhaseFormer & 0.412 & 0.410 & 0.190 & 0.221 & 0.084 \\
\tcRevision{ETTm1} & \tcRevision{CycleNet (Linear)} & \tcRevision{0.412} & \tcRevision{0.416} & \tcRevision{0.183} & \tcRevision{0.228} & \tcRevision{0.088} \\
\tcRevision{ETTm1} & \tcRevision{AutoAR} & \tcRevision{0.413} & \tcRevision{0.411} & \tcRevision{0.190} & \tcRevision{0.223} & \tcRevision{0.085} \\
\tcRevision{ETTm1} & \tcRevision{AutoARIMA} & \tcRevision{1.243} & \tcRevision{0.675} & \tcRevision{1.021} & \tcRevision{0.222} & \tcRevision{0.084} \\
\midrule
ETTm2 & TinyCycle & 0.353 & 0.375 & 0.184 & 0.170 & 0.055 \\
ETTm2 & SparseTSF & 0.358 & 0.384 & 0.189 & 0.168 & 0.056 \\
ETTm2 & PatchTST & 0.385 & 0.399 & 0.208 & 0.178 & 0.059 \\
ETTm2 & iTransformer & 0.363 & 0.388 & 0.192 & 0.171 & 0.057 \\
ETTm2 & TimeMixer & 0.360 & 0.385 & 0.185 & 0.175 & 0.057 \\
ETTm2 & DLinear & 0.429 & 0.445 & 0.250 & 0.179 & 0.055 \\
ETTm2 & GTR & 0.353 & 0.386 & 0.180 & 0.173 & 0.059 \\
ETTm2 & PhaseFormer & 0.345 & 0.376 & 0.179 & 0.166 & 0.055 \\
\tcRevision{ETTm2} & \tcRevision{CycleNet (Linear)} & \tcRevision{0.351} & \tcRevision{0.383} & \tcRevision{0.177} & \tcRevision{0.174} & \tcRevision{0.057} \\
\tcRevision{ETTm2} & \tcRevision{AutoAR} & \tcRevision{0.347} & \tcRevision{0.373} & \tcRevision{0.178} & \tcRevision{0.169} & \tcRevision{0.055} \\
\tcRevision{ETTm2} & \tcRevision{AutoARIMA} & \tcRevision{0.489} & \tcRevision{0.452} & \tcRevision{0.319} & \tcRevision{0.171} & \tcRevision{0.055} \\
\midrule
Weather & TinyCycle & 0.326 & 0.364 & 0.170 & 0.156 & 0.054 \\
Weather & SparseTSF & 0.324 & 0.342 & 0.170 & 0.154 & 0.053 \\
Weather & PatchTST & 0.328 & 0.337 & 0.171 & 0.157 & 0.053 \\
Weather & iTransformer & 0.328 & 0.341 & 0.173 & 0.156 & 0.053 \\
Weather & TimeMixer & 0.321 & 0.337 & 0.164 & 0.156 & 0.053 \\
Weather & DLinear & 0.326 & 0.366 & 0.171 & 0.155 & 0.053 \\
Weather & GTR & 0.323 & 0.339 & 0.166 & 0.157 & 0.054 \\
Weather & PhaseFormer & 0.317 & 0.333 & 0.163 & 0.153 & 0.053 \\
\tcRevision{Weather} & \tcRevision{CycleNet (Linear)} & \tcRevision{0.320} & \tcRevision{0.337} & \tcRevision{0.166} & \tcRevision{0.155} & \tcRevision{0.054} \\
\tcRevision{Weather} & \tcRevision{AutoAR} & \tcRevision{0.323} & \tcRevision{0.340} & \tcRevision{0.166} & \tcRevision{0.157} & \tcRevision{0.053} \\
\tcRevision{Weather} & \tcRevision{AutoARIMA} & \tcRevision{0.409} & \tcRevision{0.393} & \tcRevision{0.251} & \tcRevision{0.158} & \tcRevision{0.053} \\
\midrule
Electricity & TinyCycle & 0.206 & 0.299 & 0.083 & 0.123 & 0.048 \\
Electricity & SparseTSF & 0.205 & 0.295 & 0.085 & 0.121 & 0.047 \\
Electricity & PatchTST & 0.208 & 0.300 & 0.086 & 0.122 & 0.048 \\
Electricity & iTransformer & 0.214 & 0.306 & 0.084 & 0.130 & 0.053 \\
Electricity & TimeMixer & 0.214 & 0.300 & 0.093 & 0.121 & 0.048 \\
Electricity & DLinear & 0.206 & 0.304 & 0.080 & 0.126 & 0.049 \\
Electricity & GTR & 0.195 & 0.291 & 0.079 & 0.116 & 0.046 \\
Electricity & PhaseFormer & 0.200 & 0.288 & 0.084 & 0.117 & 0.046 \\
\tcRevision{Electricity} & \tcRevision{CycleNet (Linear)} & \tcRevision{0.203} & \tcRevision{0.292} & \tcRevision{0.083} & \tcRevision{0.120} & \tcRevision{0.047} \\
\tcRevision{Electricity} & \tcRevision{AutoAR} & \tcRevision{0.207} & \tcRevision{0.296} & \tcRevision{0.085} & \tcRevision{0.122} & \tcRevision{0.047} \\
\tcRevision{Electricity} & \tcRevision{AutoARIMA} & \tcRevision{1.267} & \tcRevision{0.868} & \tcRevision{1.094} & \tcRevision{0.173} & \tcRevision{0.058} \\
\midrule
Traffic & TinyCycle & 0.456 & 0.303 & 0.090 & 0.366 & 0.217 \\
Traffic & SparseTSF & 0.447 & 0.296 & 0.089 & 0.358 & 0.214 \\
Traffic & PatchTST & 0.439 & 0.291 & 0.086 & 0.353 & 0.211 \\
Traffic & iTransformer & 0.466 & 0.327 & 0.096 & 0.370 & 0.222 \\
Traffic & TimeMixer & 0.434 & 0.285 & 0.089 & 0.345 & 0.207 \\
Traffic & DLinear & 0.466 & 0.316 & 0.094 & 0.372 & 0.219 \\
Traffic & GTR & 0.455 & 0.312 & 0.101 & 0.354 & 0.214 \\
Traffic & PhaseFormer & 0.435 & 0.272 & 0.084 & 0.351 & 0.209 \\
\tcRevision{Traffic} & \tcRevision{CycleNet (Linear)} & \tcRevision{0.445} & \tcRevision{0.301} & \tcRevision{0.088} & \tcRevision{0.358} & \tcRevision{0.214} \\
\tcRevision{Traffic} & \tcRevision{AutoAR} & \tcRevision{0.454} & \tcRevision{0.312} & \tcRevision{0.093} & \tcRevision{0.361} & \tcRevision{0.214} \\
\tcRevision{Traffic} & \tcRevision{AutoARIMA} & \tcRevision{1.602} & \tcRevision{0.844} & \tcRevision{1.021} & \tcRevision{0.582} & \tcRevision{0.285} \\
\midrule
Exchange & TinyCycle & 0.916 & 0.713 & 0.635 & 0.280 & \textemdash \\
Exchange & SparseTSF & 0.991 & 0.768 & 0.699 & 0.292 & \textemdash \\
Exchange & PatchTST & 0.990 & 0.731 & 0.677 & 0.313 & \textemdash \\
Exchange & iTransformer & 1.003 & 0.761 & 0.732 & 0.271 & \textemdash \\
Exchange & TimeMixer & 1.141 & 0.778 & 0.798 & 0.343 & \textemdash \\
Exchange & DLinear & 1.075 & 0.788 & 0.781 & 0.294 & \textemdash \\
Exchange & GTR & 1.158 & 0.805 & 0.815 & 0.343 & \textemdash \\
Exchange & PhaseFormer & 1.178 & 0.823 & 0.880 & 0.298 & \textemdash \\
\tcRevision{Exchange} & \tcRevision{CycleNet (Linear)} & \tcRevision{1.100} & \tcRevision{0.803} & \tcRevision{0.803} & \tcRevision{0.296} & \tcRevision{\textemdash} \\
\tcRevision{Exchange} & \tcRevision{AutoAR} & \tcRevision{1.127} & \tcRevision{0.815} & \tcRevision{0.807} & \tcRevision{0.319} & \tcRevision{\textemdash} \\
\tcRevision{Exchange} & \tcRevision{AutoARIMA} & \tcRevision{0.818} & \tcRevision{0.689} & \tcRevision{0.569} & \tcRevision{0.250} & \tcRevision{\textemdash} \\
\midrule
Seven-dataset mean & TinyCycle & 0.372 & \textemdash & 0.139 & 0.233 & 0.090 \\
Seven-dataset mean & SparseTSF & 0.368 & \textemdash & 0.138 & 0.230 & 0.090 \\
Seven-dataset mean & PatchTST & 0.406 & \textemdash & 0.156 & 0.250 & 0.096 \\
Seven-dataset mean & iTransformer & 0.390 & \textemdash & 0.153 & 0.237 & 0.094 \\
Seven-dataset mean & TimeMixer & 0.382 & \textemdash & 0.148 & 0.234 & 0.090 \\
Seven-dataset mean & DLinear & 0.445 & \textemdash & 0.199 & 0.246 & 0.091 \\
Seven-dataset mean & GTR & 0.378 & \textemdash & 0.142 & 0.235 & 0.095 \\
Seven-dataset mean & PhaseFormer & 0.364 & \textemdash & 0.135 & 0.229 & 0.089 \\
\tcRevision{Seven-dataset mean} & \tcRevision{CycleNet (Linear)} & \tcRevision{0.375} & \tcRevision{\textemdash} & \tcRevision{0.140} & \tcRevision{0.235} & \tcRevision{0.092} \\
\tcRevision{Seven-dataset mean} & \tcRevision{AutoAR} & \tcRevision{0.367} & \tcRevision{\textemdash} & \tcRevision{0.136} & \tcRevision{0.232} & \tcRevision{0.090} \\
\tcRevision{Seven-dataset mean} & \tcRevision{AutoARIMA} & \tcRevision{0.929} & \tcRevision{\textemdash} & \tcRevision{0.658} & \tcRevision{0.271} & \tcRevision{0.101} \\
\bottomrule
\end{tabular}
\end{adjustbox}

\end{table}

\paragraph{Associations with dataset characteristics.}
\label{app:supervised-dataset-relationships}
The component improvement of model $M$ over a fixed reference $B$ is $g_C=[E_C(B)-E_C(M)]/E(B)$, $C\in\{S,R\}$, with the reference total MSE as the denominator; signs and pairs with worse total error are retained. Descriptive metrics are defined consistently in Appendix~\ref{app:tsfm-source-experiment}; the ground-truth level share in this analysis uses the scoring windows above. Correlations treat the seven common datasets as observations, excluding Exchange.

Table~\ref{tab:supervised-dataset-relationships} combines the two fixed references, TinyCycle and SparseTSF. The directions of the associations differ across supervised models. For PhaseFormer, periodic gain and Dynamic improvement remain positively associated in leave-one-out analyses, but the association weakens substantially when Electricity and Traffic are removed together and can reverse with SparseTSF as the reference (Table~\ref{tab:supervised-dataset-sensitivity}). After Exchange is included, PhaseFormer's macro-averaged MSE and MAE over the eight datasets are both higher than those of the two lightweight references.

\begin{table}[htbp]
\centering
\footnotesize
\caption{Spearman correlations across seven datasets between dataset characteristics and the Dynamic MSE reductions of supervised models. TinyCycle and SparseTSF are each held fixed as the reference; reductions are divided by the reference total MSE on the corresponding dataset.}
\label{tab:supervised-dataset-relationships}
\label{tab:supervised-dataset-reference}
\fontsize{9}{10}\selectfont
\setlength{\tabcolsep}{2.3pt}
\begin{tabular}{@{}*{7}{c}@{}}
\toprule
& \multicolumn{3}{c}{TinyCycle reference} & \multicolumn{3}{c}{SparseTSF reference} \\
\cmidrule(lr){2-4}\cmidrule(lr){5-7}
Model & Periodic gain & Level share & Scale drift & Periodic gain & Level share & Scale drift \\
\midrule
PatchTST & +0.393 & -0.393 & -0.250 & +0.357 & -0.357 & -0.071 \\
iTransformer & -0.464 & +0.607 & +0.607 & -0.393 & +0.393 & +0.714 \\
TimeMixer & +0.536 & -0.500 & -0.429 & +0.643 & -0.571 & -0.357 \\
GTR & +0.571 & -0.464 & -0.464 & +0.536 & -0.429 & -0.321 \\
PhaseFormer & +0.643 & -0.536 & -0.607 & +0.536 & -0.464 & -0.429 \\
\midrule
DLinear & +0.571 & -0.393 & -0.107 & +0.143 & -0.036 & +0.250 \\
\bottomrule
\end{tabular}
\end{table}

\begin{table}[htbp]
\centering
\footnotesize
\caption{Sensitivity of correlations with the Dynamic improvement of PhaseFormer. The main correlations include seven datasets. The leave-one-out range omits one dataset at a time, and w/o et excludes both Electricity and Traffic. The Dynamic-denominator column divides the improvement by the reference Dynamic MSE; all other columns divide it by the reference total MSE.}
\label{tab:supervised-dataset-sensitivity}
\fontsize{8}{9}\selectfont
\setlength{\tabcolsep}{2.3pt}
\begin{tabular}{@{}l*{5}{c}@{}}
\toprule
Measure & Reference & $\rho$ & Leave-one-out range & w/o et & Dynamic denominator \\
\midrule
Periodic gain & TinyCycle & +0.643 & $[+0.429,+0.771]$ & +0.100 & +0.679 \\
Periodic gain & SparseTSF & +0.536 & $[+0.257,+0.829]$ & -0.300 & +0.536 \\
Level share & TinyCycle & -0.536 & $[-0.829,-0.257]$ & +0.300 & -0.500 \\
Level share & SparseTSF & -0.464 & $[-0.714,-0.200]$ & +0.400 & -0.464 \\
Scale drift & TinyCycle & -0.607 & $[-0.943,-0.429]$ & 0.000 & -0.536 \\
Scale drift & SparseTSF & -0.429 & $[-0.600,-0.086]$ & +0.600 & -0.429 \\
\bottomrule
\end{tabular}
\end{table}

\subsubsection{Pointwise Gains of TSFMs and Dataset Characteristics}
\label{app:tsfm-source-experiment}

We use PhaseFormer as the primary reference and additionally check the results against TinyCycle, SparseTSF, and GTR. Following Eq.~\eqref{eq:tsfm-mae-source-gain}, MAE improvement is divided into changes in Structure, Dynamics, and cancellation, all normalized by the reference total MAE, with both positive and negative values retained. In Table~\ref{tab:tsfm-source-by-dataset}, both component errors of Toto2-1B increase on ETTm2, yet greater cancellation reduces the total MAE by 0.22\%; overall gains therefore do not require simultaneous improvements in both components.

\paragraph{Common descriptive metrics for datasets.}
Training periodic gain, $1-E_{\mathrm{phase}}/E_{\mathrm{level}}$, is computed within non-overlapping 720-step training blocks by predicting bidirectionally between the first and second halves. The phase profile and half-window mean are used as the respective predictions, and MSE is averaged over the two directions. Phases are aligned by their original temporal positions, and incomplete cycles are averaged using the actual phase counts. The ground-truth level share is $\langle\mu_Y^2\rangle/\langle Y^2\rangle$, where $\mu_Y$ is the mean over the scoring window. Energies are aggregated over origins and channels before their ratio is computed; this analysis uses the complete H720 window. Scale drift is the absolute logarithm of the ratio between training and test population standard deviations for each valid channel, followed by the mean or median over channels. The test trajectory is not counted repeatedly, and both standard deviations must exceed $10^{-12}$. True future energy and test drift are used for post hoc description, and Weather retains the original missing-value placeholders.
\begin{table}[htbp]
\centering
\small
\caption{Per-dataset MAE reductions relative to PhaseFormer, in percentage points of the reference total MAE. $\Delta_S$ and $\Delta_R$ are the direct error reductions in Structure and Dynamics, and $\Delta_K$ is the increase in cancellation; $\Delta=\Delta_S+\Delta_R+\Delta_K$. Each entry covers all test forecast origins, forecast steps, and channels at $H=720$.}
\label{tab:tsfm-source-by-dataset}
\fontsize{9}{10}\selectfont
\setlength{\tabcolsep}{2.3pt}
\begin{tabular}{@{}l*{5}{c}@{}}
\toprule
Dataset & TSFM & $\Delta_S$ & $\Delta_R$ & $\Delta_K$ & $\Delta$ \\
\midrule
ETTh1 & Chronos-2 & -2.98 & -1.32 & +2.91 & -1.40 \\
ETTh1 & Toto2-1B & +0.08 & +0.97 & +1.93 & +2.98 \\
ETTh2 & Chronos-2 & +9.02 & -2.55 & -0.47 & +5.99 \\
ETTh2 & Toto2-1B & +5.71 & -0.95 & +2.20 & +6.96 \\
ETTm1 & Chronos-2 & -4.52 & -3.32 & +3.98 & -3.86 \\
ETTm1 & Toto2-1B & -4.49 & -1.12 & +4.10 & -1.52 \\
ETTm2 & Chronos-2 & -1.54 & -4.16 & +4.04 & -1.66 \\
ETTm2 & Toto2-1B & -2.92 & -1.19 & +4.33 & +0.22 \\
Weather & Chronos-2 & +0.56 & -3.88 & +3.40 & +0.08 \\
Weather & Toto2-1B & +1.94 & -1.55 & +2.33 & +2.72 \\
Electricity & Chronos-2 & -1.95 & +0.47 & +2.22 & +0.74 \\
Electricity & Toto2-1B & +1.41 & +0.99 & +0.74 & +3.15 \\
Traffic & Chronos-2 & -1.68 & +1.52 & +3.38 & +3.21 \\
Traffic & Toto2-1B & +0.58 & +1.58 & +2.01 & +4.17 \\
\bottomrule
\end{tabular}
\end{table}

\begin{table}[htbp]
\centering
\small
\caption{Descriptive measures for seven datasets. $P$ is the decomposition period. Training periodic gain is obtained from bidirectional half-window predictions in nonoverlapping 720-step training blocks. The level share uses the true $H=720$ future. Scale drift uses the continuous test trajectory without duplicate counting; the last two columns give the mean and median over valid channels.}
\label{tab:tsfm-dataset-descriptors}
\fontsize{9}{10}\selectfont
\setlength{\tabcolsep}{2.3pt}
\begin{tabular}{@{}l*{5}{c}@{}}
\toprule
Dataset & $P$ & Periodic gain & Level share & Scale mean & Scale median \\
\midrule
ETTh1 & 24 & 0.194 & 0.411 & 0.524 & 0.531 \\
ETTh2 & 24 & 0.040 & 0.900 & 0.666 & 0.486 \\
ETTm1 & 96 & 0.258 & 0.419 & 0.527 & 0.537 \\
ETTm2 & 96 & 0.020 & 0.928 & 0.667 & 0.485 \\
Weather & 144 & 0.077 & 0.682 & 0.906 & 0.527 \\
Electricity & 24 & 0.734 & 0.187 & 0.130 & 0.083 \\
Traffic & 24 & 0.599 & 0.066 & 0.148 & 0.101 \\
\bottomrule
\end{tabular}
\end{table}

\begin{table}[htbp]
\centering
\caption{Sensitivity of correlations between descriptive measures and Dynamic improvement. The main correlations use PhaseFormer as the reference (seven points). Leave-one-out ranges omit one dataset at a time (six points). Merged ETT averages the related h/m datasets into ETT1 and ETT2 (five points). Excluding E/T removes both Electricity and Traffic (five points). The reference range holds TinyCycle, SparseTSF, GTR, and PhaseFormer fixed as references in turn.}
\label{tab:tsfm-source-association-sensitivity}
\label{tab:tsfm-source-summary}
\fontsize{8}{9}\selectfont
\setlength{\tabcolsep}{2.3pt}
\begin{tabular}{@{}l*{6}{c}@{}}
\toprule
Measure & TSFM & $\rho$ & Leave-one-out range & Merged ETT & Excluding E/T & Reference range \\
\midrule
Training periodicity & Chronos-2 & +0.786 & $[+0.657,+0.886]$ & +0.800 & +0.500 & $[+0.607,+0.893]$ \\
Training periodicity & Toto2-1B & +0.714 & $[+0.600,+0.829]$ & +0.800 & +0.300 & $[+0.536,+0.821]$ \\
Level share & Chronos-2 & -0.893 & $[-1.000,-0.829]$ & -0.900 & -0.700 & $[-0.964,-0.786]$ \\
Level share & Toto2-1B & -0.821 & $[-0.943,-0.714]$ & -0.900 & -0.500 & $[-0.893,-0.714]$ \\
Scale drift & Chronos-2 & -0.893 & $[-0.886,-0.829]$ & -0.900 & -0.800 & $[-0.893,-0.571]$ \\
Scale drift & Toto2-1B & -0.929 & $[-0.943,-0.886]$ & -0.900 & -0.900 & $[-0.929,-0.607]$ \\
\bottomrule
\end{tabular}
\par\smallskip
\begin{minipage}{\linewidth}
\footnotesize Scale drift is aggregated using the channel mean. Using the channel median instead gives correlations of $-0.429$ and $-0.500$ for the two models, respectively. Weather retains missing-value placeholders in the training segment, so scale drift is also affected by preprocessing.
\end{minipage}
\end{table}

\FloatBarrier
\subsection{\tcRevision{Phase Interventions in TinyCycle and CycleNet}}
\label{app:cyclenet-mechanism}

\tcRevision{In Appendix~\ref{app:performance-sources}, Structure accounts for most of the mean MSE gains of TinyCycle and CycleNet (Linear) over the historical mean. CycleNet~\citep{cyclenet} indexes a learned per-channel template by absolute phase and forecasts residuals with a linear map or an MLP. TinyCycle is an independently developed model based on the Structure--Dynamics decomposition. It recursively combines phase-aligned observations from the current history using shared cycle-lag coefficients fitted in closed form (Appendix~\ref{app:tc-fitting}).}

\paragraph{\tcRevision{Matched evaluation.}}
\tcRevision{For each of the eight datasets and forecast lengths $L\in\{96,192,336,720\}$, all models use the same 128 test origins, stratified to cover every phase. We use all channels up to 16 and select 16 evenly spaced indices on wider datasets. We match the history length and period, using $(H,P)=(672,96)$ on ETTm1 and ETTm2 and $(720,24)$ elsewhere.}

\paragraph{\tcRevision{Absolute phase intervention.}}
\tcRevision{We fix the history and shift CycleNet's input and output template indices by $\pm P/4$. With start index $s$ taken modulo $P$ and normalized history $\widetilde X$, CycleNet predicts}
\begin{equation}
    \mbox{\tcRevision{$\displaystyle \widehat Z_s=T_{\mathrm{out}}(s)+f\bigl(\widetilde X-T_{\mathrm{in}}(s)\bigr),$}}
\end{equation}
\tcRevision{where $T_{\mathrm{in}}$ and $T_{\mathrm{out}}$ are the aligned templates and $f$ predicts the residual. We report the RMS forecast change from the unshifted condition, pooling both shifts across windows, steps, and channels. We also divide this RMS by the RMS change in $T_{\mathrm{out}}$. CycleNet returns the same forecast under a full-period shift or any tested shift with a zeroed template. Relabeling absolute phase leaves TinyCycle's forecast invariant.}

\paragraph{\tcRevision{Historical phase intervention.}}
\tcRevision{We perturb three phases at cycle lag 1 or 7, with lag 1 denoting the most recent cycle. For zero-based origin $t$, the phases are $(t+\lfloor kP/3\rfloor)\bmod(P-1)$ for $k=0,1,2$. For each channel, the perturbation $\delta$ at the selected values $(a,b,c)$ is proportional to $(b-c,c-a,a-b)$, with $(1,-1,0)$ used if the values coincide. We set its norm to $0.1\sigma_X$, with $\sigma_X=\sqrt{\operatorname{Var}(X)+10^{-5}}$ from the unperturbed window for that channel. Orthogonality to the constant vector and the selected values gives $X+\delta$ and $X-\delta$ equal means and variances. Each cycle's last phase is preserved, fixing TinyCycle's boundary correction.}

\tcRevision{At the original absolute phase, we compute $D=[\widehat Y(X+\delta)-\widehat Y(X-\delta)]/(2\sigma_X)$. Off-phase energy is the share of total $D^2$ at unperturbed future phases, pooling windows and channels. We repeat the lag-1 intervention with CycleNet's template set to zero.}

\begin{table}[!htbp]
    \centering
    \caption{\tcRevision{Responses to phase interventions. Entries are medians across 32 dataset--horizon tasks. Phase RMS measures the normalized forecast change under an absolute phase shift. The remaining columns measure off-phase energy after historical perturbations.}}
    \label{tab:cyclenet-phase-interventions}
    \small
    \setlength{\tabcolsep}{4pt}
    \begin{tabular}{@{}lrrrr@{}}
        \toprule
        & & \multicolumn{3}{c}{\tcRevision{Off-phase energy (\%)}} \\
        \cmidrule(l){3-5}
        \tcRevision{Model} & \tcRevision{Phase RMS} & \tcRevision{Lag 1} & \tcRevision{Lag 7} & \tcRevision{Lag 1, zero template} \\
        \midrule
        \tcRevision{TinyCycle} & \tcRevision{0.0000} & \tcRevision{0.00} & \tcRevision{0.00} & \tcRevision{\textemdash} \\
        \tcRevision{CycleNet (Linear)} & \tcRevision{0.0626} & \tcRevision{85.61} & \tcRevision{73.63} & \tcRevision{85.61} \\
        \tcRevision{CycleNet (MLP)} & \tcRevision{0.0233} & \tcRevision{87.53} & \tcRevision{86.90} & \tcRevision{87.53} \\
        \bottomrule
    \end{tabular}
\end{table}

\paragraph{\tcRevision{Results.}}
\tcRevision{Absolute phase shifts change both CycleNet variants' forecasts in all 32 tasks (Table~\ref{tab:cyclenet-phase-interventions}). For CycleNet (Linear), the median net-to-template RMS ratio is 0.300, reflecting partial offset by the residual predictor. TinyCycle responds at both historical lags (median RMS 0.00348 and 0.00065), with off-phase energy below $8.1\times10^{-29}$ across all tasks. Both CycleNet residual predictors transmit changes across phases even with zeroed templates. For CycleNet (Linear), lag-1 off-phase energy has medians of 13.0\% on Electricity and 13.2\% on Traffic, where the response is primarily phase-aligned.}

\subsection{\tcRevision{Sensitivity to Look-back Window Length}}
\label{sec:lookback_sensitivity}

\noindent\tcRevision{\textbf{TinyCycle is sensitive to the number of available phases.}
TinyCycle performs forecasting through cycle-based segmentation.
When the underlying cycle length is large relative to the look-back
window, the number of available phases becomes limited, restricting
the model's representational capacity.
For example, on the ETTm datasets, the cycle length is 96.
With a look-back window of 96, TinyCycle has only 2 parameters,
which are insufficient for effective modeling.
To investigate this limitation, we evaluate TinyCycle against
competing methods on eight benchmark datasets using a fixed
look-back window of 96 and Solar with $P=144$ and look-back window of 720. 
The results are summarized in Table~\ref{tab:short_lookback} and Table~\ref{tab:solar_long_period}.
Under this setting, TinyCycle exhibits a noticeable performance
degradation, highlighting its dependence on the number of
available phases.}

\begin{table*}[t]
    \centering
    \footnotesize
    \setlength{\tabcolsep}{5pt}
    \caption{\tcRevision{
        Forecasting performance with a fixed look-back window
        of $L=96$, averaged over eight benchmark datasets.
        Results are reported as MSE and MAE, with lower values
        indicating better performance.
        The best result for each metric is highlighted in bold.
    }}
    \label{tab:short_lookback}
    \begin{tabular}{lcccccccc}
        \toprule
        \multirow{2}{*}{\tcRevision{\textbf{Horizon}}}
        & \multicolumn{2}{c}{\tcRevision{\textbf{TinyCycle}}}
        & \multicolumn{2}{c}{\tcRevision{\textbf{SparseTSF}}}
        & \multicolumn{2}{c}{\tcRevision{\textbf{TimeBase}}}
        & \multicolumn{2}{c}{\tcRevision{\textbf{MixLinear}}} \\
        \cmidrule(lr){2-3}
        \cmidrule(lr){4-5}
        \cmidrule(lr){6-7}
        \cmidrule(lr){8-9}
        & \tcRevision{MSE}
        & \tcRevision{MAE}
        & \tcRevision{MSE}
        & \tcRevision{MAE}
        & \tcRevision{MSE}
        & \tcRevision{MAE}
        & \tcRevision{MSE}
        & \tcRevision{MAE} \\
        \midrule
        \tcRevision{96}
        & \tcRevision{\textbf{0.200}}
        & \tcRevision{0.247}
        & \tcRevision{0.219}
        & \tcRevision{0.252}
        & \tcRevision{0.224}
        & \tcRevision{\textbf{0.228}}
        & \tcRevision{0.219}
        & \tcRevision{0.254} \\
        \tcRevision{192}
        & \tcRevision{\textbf{0.220}}
        & \tcRevision{0.253}
        & \tcRevision{0.229}
        & \tcRevision{0.258}
        & \tcRevision{0.233}
        & \tcRevision{\textbf{0.233}}
        & \tcRevision{0.229}
        & \tcRevision{0.256} \\
        \tcRevision{336}
        & \tcRevision{\textbf{0.237}}
        & \tcRevision{0.260}
        & \tcRevision{0.242}
        & \tcRevision{0.264}
        & \tcRevision{0.244}
        & \tcRevision{\textbf{0.239}}
        & \tcRevision{0.240}
        & \tcRevision{0.261} \\
        \tcRevision{720}
        & \tcRevision{0.245}
        & \tcRevision{0.267}
        & \tcRevision{0.247}
        & \tcRevision{0.267}
        & \tcRevision{0.248}
        & \tcRevision{\textbf{0.242}}
        & \tcRevision{\textbf{0.242}}
        & \tcRevision{0.263} \\
        \midrule
        \tcRevision{\textbf{Average}}
        & \tcRevision{\textbf{0.225}}
        & \tcRevision{0.257}
        & \tcRevision{0.235}
        & \tcRevision{0.260}
        & \tcRevision{0.237}
        & \tcRevision{\textbf{0.235}}
        & \tcRevision{0.233}
        & \tcRevision{0.258} \\
        \bottomrule
    \end{tabular}
\end{table*}

\begin{table*}[t]
    \centering
    \footnotesize
    \setlength{\tabcolsep}{5pt}
    \caption{\tcRevision{
        Performance comparison on the Solar dataset with $P=144$.
    }}
    \label{tab:solar_long_period}
    \begin{tabular}{lcccccccc}
        \toprule
        \multirow{2}{*}{\tcRevision{\textbf{Prediction Length}}}
        & \multicolumn{2}{c}{\tcRevision{\textbf{TinyCycle}}}
        & \multicolumn{2}{c}{\tcRevision{\textbf{SparseTSF}}}
        & \multicolumn{2}{c}{\tcRevision{\textbf{TimeBase}}}
        & \multicolumn{2}{c}{\tcRevision{\textbf{MixLinear}}} \\
        \cmidrule(lr){2-3}
        \cmidrule(lr){4-5}
        \cmidrule(lr){6-7}
        \cmidrule(lr){8-9}
        & \tcRevision{MSE}
        & \tcRevision{MAE}
        & \tcRevision{MSE}
        & \tcRevision{MAE}
        & \tcRevision{MSE}
        & \tcRevision{MAE}
        & \tcRevision{MSE}
        & \tcRevision{MAE} \\
        \midrule
        \tcRevision{96}
        & \tcRevision{\textbf{0.200}}
        & \tcRevision{0.247}
        & \tcRevision{0.219}
        & \tcRevision{0.252}
        & \tcRevision{0.224}
        & \tcRevision{\textbf{0.228}}
        & \tcRevision{0.219}
        & \tcRevision{0.254} \\
        \tcRevision{192}
        & \tcRevision{\textbf{0.220}}
        & \tcRevision{0.253}
        & \tcRevision{0.229}
        & \tcRevision{0.258}
        & \tcRevision{0.233}
        & \tcRevision{\textbf{0.233}}
        & \tcRevision{0.229}
        & \tcRevision{0.256} \\
        \tcRevision{336}
        & \tcRevision{\textbf{0.237}}
        & \tcRevision{0.260}
        & \tcRevision{0.242}
        & \tcRevision{0.264}
        & \tcRevision{0.244}
        & \tcRevision{\textbf{0.239}}
        & \tcRevision{0.240}
        & \tcRevision{0.261} \\
        \tcRevision{720}
        & \tcRevision{0.245}
        & \tcRevision{0.267}
        & \tcRevision{0.247}
        & \tcRevision{0.267}
        & \tcRevision{0.248}
        & \tcRevision{\textbf{0.242}}
        & \tcRevision{\textbf{0.242}}
        & \tcRevision{0.263} \\
        \midrule
        \tcRevision{\textbf{Average}}
        & \tcRevision{\textbf{0.225}}
        & \tcRevision{0.257}
        & \tcRevision{0.235}
        & \tcRevision{0.260}
        & \tcRevision{0.237}
        & \tcRevision{\textbf{0.235}}
        & \tcRevision{0.233}
        & \tcRevision{0.258} \\
        \bottomrule
    \end{tabular}
\end{table*}

\noindent\tcRevision{\textbf{TinyCycle effectively exploits long look-back windows.}
By directly modeling phase-level patterns, TinyCycle substantially
compresses the historical information contained in the look-back
window, enabling it to efficiently leverage longer input sequences.
To examine this advantage, we expand the search space of
look-back window lengths to
$\{96, 192, 336, 480, 512, 576, 672, 720, 960, 1440,
2016, 2880, 4032, 5760, 8064\}$. The corresponding results are presented in
Table~\ref{tab:long_lookback}.
TinyCycle achieves substantial performance improvements
when longer look-back windows are allowed.
In contrast, SparseTSF benefits only modestly from the
expanded window lengths, while PatchTST, a considerably
larger model, exhibits performance degradation.
These findings suggest that TinyCycle is particularly
well suited to exploiting long historical contexts,
where its compact phase-based representation provides
an effective means of capturing periodic patterns.}

\begin{table*}[t]
    \centering
    \scriptsize
    \setlength{\tabcolsep}{3pt}
    \caption{\tcRevision{
        Forecasting performance with expanded look-back
        window lengths on eight benchmark datasets.
        The selected look-back window length is denoted by $L$.
        Results are reported as MSE and MAE.
        PatchTST ($L=336$)\citep{patchtst} serves as a reference configuration
        with a fixed look-back window.
        Lower values indicate better performance.
    }}
    \label{tab:long_lookback}
    \begin{tabular}{llcccccccc}
        \toprule
        \multirow{2}{*}{\tcRevision{\textbf{Dataset}}}
        & \multirow{2}{*}{\tcRevision{\textbf{Look-back ($L$)}}}
        & \multicolumn{2}{c}{\tcRevision{\textbf{TinyCycle}}}
        & \multicolumn{2}{c}{\tcRevision{\textbf{SparseTSF}}}
        & \multicolumn{2}{c}{\tcRevision{\textbf{PatchTST}}}
        & \multicolumn{2}{c}{
            \shortstack{
                \tcRevision{\textbf{PatchTST ($L=336$)}}
            }
        } \\
        \cmidrule(lr){3-4}
        \cmidrule(lr){5-6}
        \cmidrule(lr){7-8}
        \cmidrule(lr){9-10}
        & & \tcRevision{MSE}
        & \tcRevision{MAE}
        & \tcRevision{MSE}
        & \tcRevision{MAE}
        & \tcRevision{MSE}
        & \tcRevision{MAE}
        & \tcRevision{MSE}
        & \tcRevision{MAE} \\
        \midrule
        \tcRevision{ETTh1}
        & \tcRevision{672}
        & \tcRevision{\textbf{0.379}}
        & \tcRevision{\textbf{0.410}}
        & \tcRevision{0.403}
        & \tcRevision{0.417}
        & \tcRevision{0.433}
        & \tcRevision{0.452}
        & \tcRevision{0.417}
        & \tcRevision{0.431} \\
        \tcRevision{ETTh2}
        & \tcRevision{576}
        & \tcRevision{\textbf{0.329}}
        & \tcRevision{0.382}
        & \tcRevision{0.341}
        & \tcRevision{0.385}
        & \tcRevision{0.356}
        & \tcRevision{0.397}
        & \tcRevision{0.331}
        & \tcRevision{\textbf{0.379}} \\
        \tcRevision{ETTm1}
        & \tcRevision{2,880}
        & \tcRevision{\textbf{0.327}}
        & \tcRevision{\textbf{0.372}}
        & \tcRevision{0.372}
        & \tcRevision{0.406}
        & \tcRevision{0.354}
        & \tcRevision{0.392}
        & \tcRevision{0.352}
        & \tcRevision{0.382} \\
        \tcRevision{ETTm2}
        & \tcRevision{2,016}
        & \tcRevision{\textbf{0.240}}
        & \tcRevision{\textbf{0.311}}
        & \tcRevision{0.262}
        & \tcRevision{0.324}
        & \tcRevision{0.254}
        & \tcRevision{0.322}
        & \tcRevision{0.258}
        & \tcRevision{0.315} \\
        \tcRevision{Weather}
        & \tcRevision{4,096}
        & \tcRevision{\textbf{0.227}}
        & \tcRevision{0.273}
        & \tcRevision{0.235}
        & \tcRevision{0.281}
        & \tcRevision{0.260}
        & \tcRevision{0.294}
        & \tcRevision{0.230}
        & \tcRevision{\textbf{0.265}} \\
        \tcRevision{Electricity}
        & \tcRevision{9,216}
        & \tcRevision{\textbf{0.144}}
        & \tcRevision{\textbf{0.243}}
        & \tcRevision{0.146}
        & \tcRevision{0.248}
        & \tcRevision{0.157}
        & \tcRevision{0.269}
        & \tcRevision{0.162}
        & \tcRevision{0.254} \\
        \tcRevision{Traffic}
        & \tcRevision{6,144}
        & \tcRevision{0.402}
        & \tcRevision{0.272}
        & \tcRevision{0.402}
        & \tcRevision{0.277}
        & \tcRevision{0.418}
        & \tcRevision{0.298}
        & \tcRevision{\textbf{0.396}}
        & \tcRevision{\textbf{0.266}} \\
        \bottomrule
    \end{tabular}
\end{table*}

\section{Analysis on Additional Datasets}
\label{app:tfb-additional}

This section extends the analyses of Structure and Dynamic recovery, error variation, and model gaps to TFB datasets~\citep{qiu2024tfb}. Appendix~\ref{app:GIFT-Eval_detail} reports TinyCycle's settings and forecasting results on GIFT-Eval. The TFB figures follow the corresponding formats in the main text.

\subsection{Dataset Scope and Evaluation Settings}
\label{app:tfb-protocol}

We compare six models, TinyCycle, \allowbreak DLinear, \allowbreak PatchTST, \allowbreak iTransformer, \allowbreak Chronos-2, and Toto2-1B, including only datasets for which all six models have complete predictions at all four forecast horizons. The common scope comprises 20 datasets: 13 long-term and 7 short-term datasets. The long-term datasets include ETTh1, ETTh2, ETTm1, ETTm2, Exchange, and Weather, together with the additional AQShunyi, \allowbreak AQWan, \allowbreak CzeLan, \allowbreak ZafNoo, \allowbreak Wind, \allowbreak PEMS04, and \allowbreak PEMS08. The short-term datasets are Covid-19, \allowbreak FRED-MD, \allowbreak NASDAQ, \allowbreak NN5, \allowbreak NYSE, \allowbreak Wike2000, and ILI. Electricity, Traffic, METR-LA, Solar, and PEMS-BAY have missing results because some runs exceeded the preset time budget and are therefore excluded from the common panel; this section does not cover all TFB datasets.

Each dataset uses the same TFB preprocessing and temporal split: ETT uses a 12/4/4-month split, while the other datasets retain their respective 60/20/20 or 70/10/20 splits. Channel-wise standardizers and model coefficients are fitted using only the training set. The three supervised baselines use fixed configurations and are trained for at most 10 epochs, with early-stopping patience of 3 based on validation MSE; the two foundation models perform zero-shot forecasting using their median outputs. TinyCycle selects hyperparameters on the validation set, shares a configuration across the four forecast horizons of each dataset, and is then fitted on the training set and frozen. The input limit is 720 steps for long-term tasks, 48 for short-term tasks, and 104 for ILI. TinyCycle's actual input length is the product of the selected number of cycles and period length and does not exceed the corresponding limit. Tuning budgets differ across models; this section compares forecasts and component properties under these frozen configurations.

The component analysis uses all valid consecutive test origins, channels, and forecast steps from each dataset's longest forecast (720 steps for long-term tasks and 60 for short-term tasks), retaining the final partial batch in full. All errors are computed on the channel-wise scale standardized using the training set. Elements are first averaged within each setting, followed by equal weighting over datasets and models, with long-term and short-term results reported separately. Recovery scores follow Eq.~\eqref{eq:component-recovery-score}, including negative values. Macro-level energy and MSE shares average the numerators and denominators before taking their ratio, while scatter points in the figures retain per-dataset shares.

Diagnostic periods are determined by the original protocol and training time axis, separately from TinyCycle's modeling periods selected on the validation set. The diagnostic periods for the seven additional long-term datasets are 24, 24, 48, 48, 96, 288, and 288, respectively. Q2 re-estimates phase Structure separately within the 192-, 336-, and 720-step prefixes. For the relative gaps in Q3, Structure is first estimated over the complete 720 steps, followed by selection of steps 1--192, 193--336, and 337--720. The model-pair heatmaps instead use independent decomposition within three 240-step segments. The first two analyses thus differ in the order of projection and segmentation. The 288-step period of PEMS04/08 exceeds both the 192-step prefix and the 240-step segment, causing phase decomposition within these short windows to degenerate. The common-prefix and independent 240-step analyses therefore use 11 long-term datasets, including 5 additional datasets. The complete 720-step analysis and the Q3 curves with fixed full-window Structure retain all 13 datasets, including 7 additional datasets. All prefixes and segments come from the same longest forecast and are not independently trained shorter-horizon forecasting tasks.

\subsection{Q2: Recovery and Errors of Structure and Dynamics}
\label{app:tfb-q2}

\begin{figure}[!htbp]
\centering
\includegraphics[width=\linewidth]{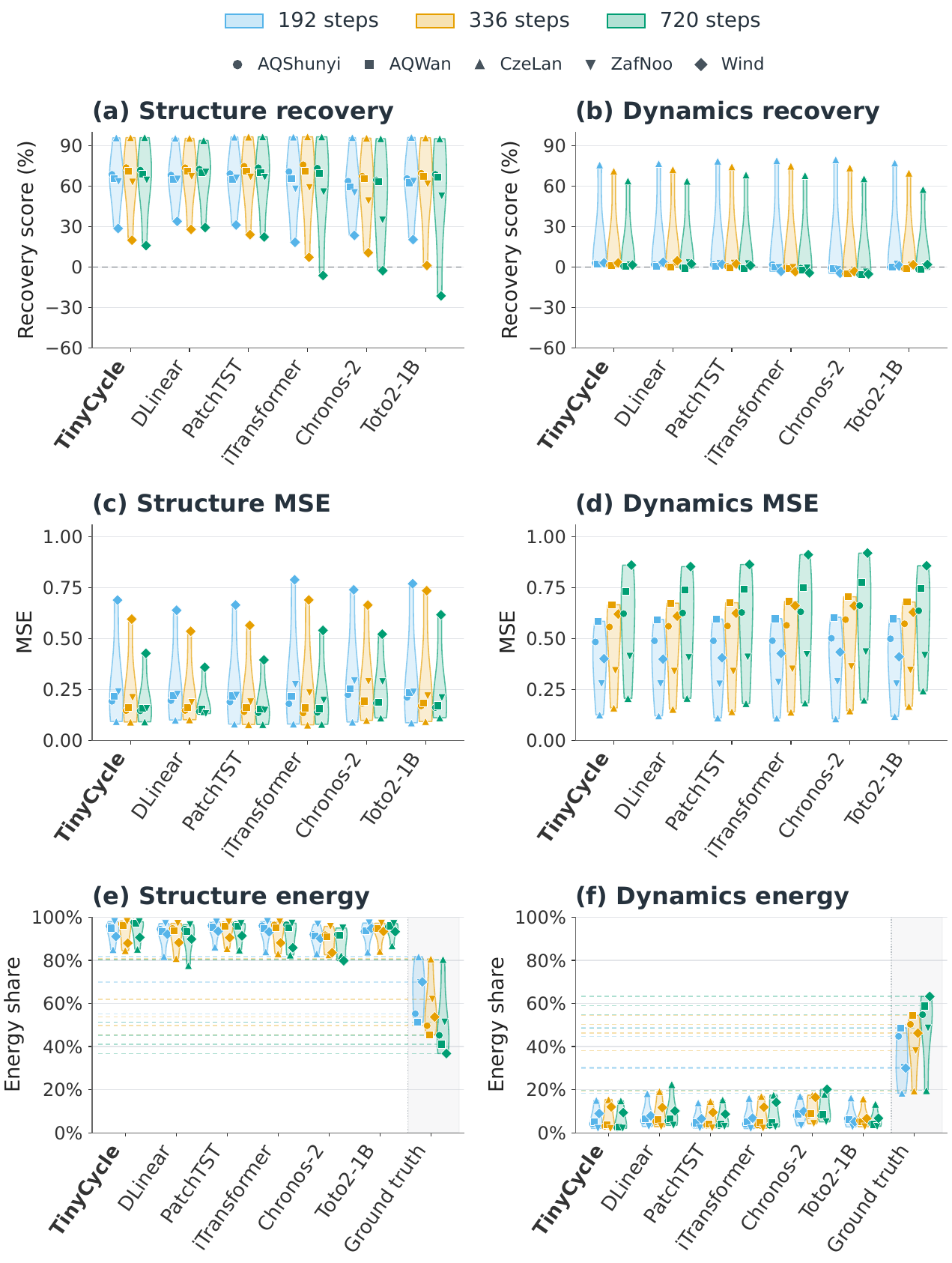}
\caption{Structure and Dynamic analysis on five additional long-term datasets. The panels, colors for the three prefixes, marker shapes, violins, and ground-truth energy references follow Figure~\ref{fig:q2-six-panels}, using the six models in this section, with five per-dataset points retained in each violin. The vertical axes are continuous, and negative recovery values are retained in full.}
\label{fig:tfb-q2-long}
\end{figure}

\paragraph{Stronger Structure recovery with substantial differences across datasets.}
Figure~\ref{fig:tfb-q2-long} presents the three-prefix results on the five additional long-term datasets. Over the complete 720 steps, the seven additional datasets, including the two PEMS datasets, have average Structure recovery of 64.13\% and Dynamic recovery of 11.97\%; Structure accounts for 90.58\% of prediction energy, and Dynamics contribute 66.63\% of total MSE. Structure recovery exceeds Dynamic recovery in 40 of the 42 model--dataset settings. Across all 13 long-term datasets, the corresponding recovery scores are 71.93\% and 2.87\%, the predicted Structure energy share is 95.54\%, and the Dynamic MSE share is 59.77\%. These results support the observation that predictions are more concentrated in Structure and Dynamic recovery is generally weaker.

This pattern does not require ground-truth Dynamic energy to be small on every dataset. The ground-truth Dynamic shares on AQShunyi, AQWan, and Wind are 54.78\%, 58.87\%, and 63.23\%, respectively. CzeLan achieves average Structure and Dynamic recovery of 95.65\% and 64.50\%, respectively, exhibiting strong Dynamic recovery. This phenomenon persists when test origins are divided into ten consecutive time blocks or channels are removed one at a time and cannot be attributed to a few samples. Wind is generally harder to recover, with average Structure and Dynamic recovery of only 6.21\% and $-0.43\%$; iTransformer and Toto2-1B are the two settings in which Structure recovery falls below Dynamic recovery. Thus, the observation that Structure recovery is usually stronger generalizes, while the recovery thresholds and ground-truth Dynamic energy shares within the particular scope of the main text should not be generalized uniformly.

\paragraph{Dynamic error grows with prefix length, while Structure-error variation depends on the dataset.}
Across the 11 common long-term datasets, Dynamic MSE increases successively over the 192-, 336-, and 720-step prefixes in all 66 model--dataset combinations; this also holds for all 30 combinations on the 5 additional datasets. Structure MSE, however, is not universally stable. Table~\ref{tab:tfb-body-change} first averages the six models within each dataset and then compares the first and last prefixes. Exchange changes the most, increasing from 0.144 to 0.674, or 369.4\%. Its diagnostic period is 1, so Structure represents only the window level, and this change reflects level error. Among the additional datasets, Wind, AQWan, ZafNoo, and AQShunyi decrease by 33.3\%, 28.1\%, 24.1\%, and 23.9\%, respectively, while CzeLan increases by 15.6\%. These changes reflect both re-estimation of Structure within each prefix and expansion of the scoring window.

\begin{table}[htbp]
\centering
\small
\caption{Changes in Structure MSE on the 11 common long-term datasets. Each entry is the mean MSE over six models, and the first five rows are additional datasets. The last two columns give the absolute and percentage changes from 192 to 720 steps. Percentages are computed from unrounded model means, rather than averaging per-model percentages.}
\label{tab:tfb-body-change}
\fontsize{9}{10}\selectfont
\setlength{\tabcolsep}{2.3pt}
\begin{tabular}{@{}l*{5}{c}@{}}
\toprule
Dataset & 192 steps & 336 steps & 720 steps & Absolute change & Relative change \\
\midrule
Wind & 0.716 & 0.631 & 0.477 & -0.239 & -33.3\% \\
AQWan & 0.228 & 0.171 & 0.164 & -0.064 & -28.1\% \\
ZafNoo & 0.249 & 0.221 & 0.189 & -0.060 & -24.1\% \\
AQShunyi & 0.198 & 0.153 & 0.151 & -0.047 & -23.9\% \\
CzeLan & 0.088 & 0.089 & 0.102 & +0.014 & +15.6\% \\
Exchange & 0.144 & 0.261 & 0.674 & +0.531 & +369.4\% \\
ETTh1 & 0.146 & 0.123 & 0.123 & -0.023 & -15.8\% \\
ETTh2 & 0.146 & 0.144 & 0.176 & +0.030 & +20.4\% \\
ETTm1 & 0.231 & 0.212 & 0.211 & -0.020 & -8.7\% \\
ETTm2 & 0.170 & 0.175 & 0.200 & +0.031 & +18.2\% \\
Weather & 0.169 & 0.165 & 0.175 & +0.006 & +3.6\% \\
\bottomrule
\end{tabular}

\end{table}

The macro-averaged Structure MSE on the 5 additional datasets decreases from 0.296 to 0.216, a reduction of 26.79\%, while Dynamic MSE increases from 0.380 to 0.577. Removing any one additional dataset still yields a Structure reduction of 20.64\%--29.48\%. Changes in Structure error therefore cannot be attributed solely to a small number of outliers. On a broader range of datasets, the different directions of change in Structure and Dynamics should be retained, rather than treating small changes in absolute Structure error as a universal pattern.

\subsection{Q3: Smaller Relative Dynamic Gaps and a Larger Role of Structure in Model Gaps}
\label{app:tfb-q3}

\begin{figure}[!htbp]
\centering
\includegraphics[width=\linewidth]{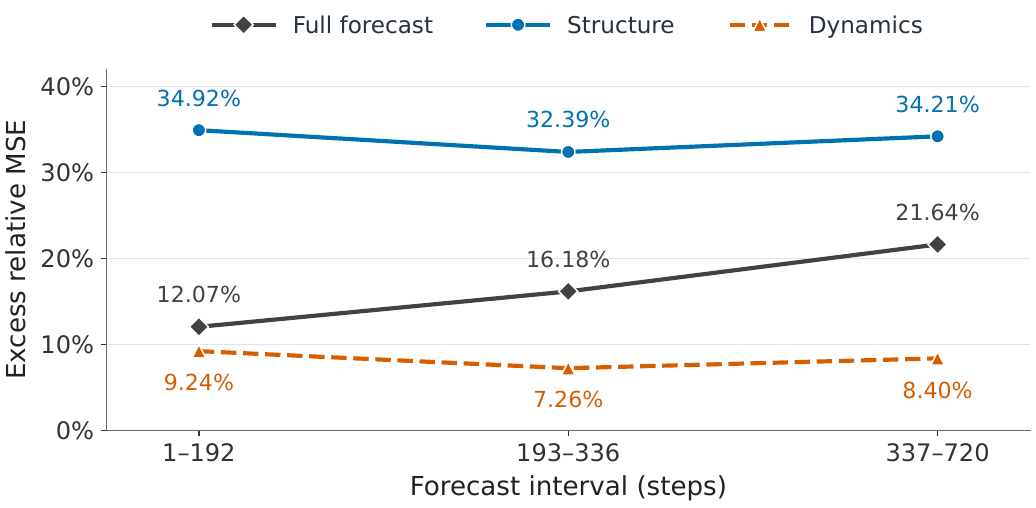}
\caption{Average excess relative MSE over three segments for six models on seven additional long-term datasets. The curves, segment boundaries, and 0--42\% vertical axis follow Figure~\ref{fig:near-far-relative-gap}; the projection scope is specified in Appendix~\ref{app:tfb-protocol}.}
\label{fig:tfb-relative}
\end{figure}

\paragraph{Relative Dynamic gaps are smaller than Structure gaps.}
Figure~\ref{fig:tfb-relative} follows Eq.~\eqref{eq:near-far-relative-error} in Section~\ref{sec:near-far-relative-error}, with the scope changed to the seven additional long-term datasets and six models; the minimum for each metric is selected among these six models.

Structure gaps in the three segments are 34.92\%, 32.39\%, and 34.21\%, whereas Dynamic gaps are only 9.24\%, 7.26\%, and 8.40\%. Dynamic gaps are smaller than Structure gaps in all 21 dataset--segment comparisons over the seven additional datasets. Across all 13 datasets, this holds in 38 of 39 comparisons; the sole exception is the first segment on Exchange, where the Structure gap is 15.64\% and the Dynamic gap is 20.07\%. Macro-averaged Structure gaps across all 13 datasets are 28.52\%, 27.18\%, and 28.16\%, and Dynamic gaps are 8.76\%, 7.03\%, and 7.56\%. For both the full and additional dataset scopes, the macro-averaged direction is preserved in all three segments when any single dataset is removed.

These results support \textbf{smaller relative Dynamic gaps} within the same segment, without requiring them to shrink monotonically with forecast distance. For example, CzeLan's Dynamic gap increases from 6.14\% to 15.84\%, but remains below the Structure gap of approximately 30.17\% in all three segments. Smaller relative gaps also do not imply smaller absolute Dynamic errors or higher recovery scores; the interpretation conditions for fixed full-window Structure and segment-wise scoring follow Section~\ref{sec:near-far-relative-error}.

\begin{figure}[!htbp]
\centering
\includegraphics[width=\linewidth]{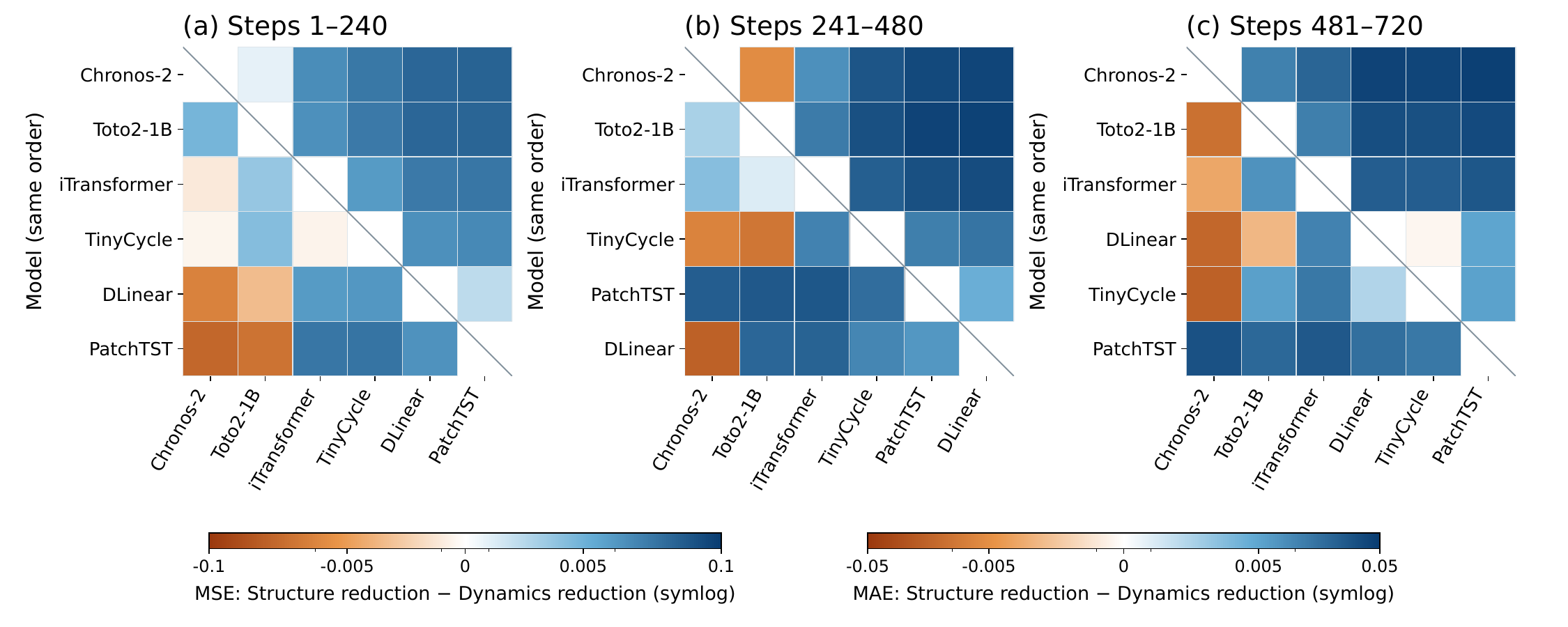}
\caption{Reductions in component errors between model pairs on five additional long-term datasets. The upper-right triangle shows MSE and the lower-left triangle MAE, with colors interpreted as in Figure~\ref{fig:q3-pairwise-mse-mae}. Models are ordered by decreasing total MSE within each segment, and the two metrics are oriented independently. The symmetric logarithmic color scales shared across the three panels are linear within $\pm0.005$, with ranges of $\pm0.10$ for MSE and $\pm0.05$ for MAE.}
\label{fig:tfb-pairs}
\end{figure}

\paragraph{Structure explains more of the MSE gaps between models.}
Figure~\ref{fig:tfb-pairs} follows the model-pair comparison protocol in Section~\ref{sec:near-far-relative-error}, using independent decompositions within three 240-step segments on the five additional datasets. Results are first averaged equally over datasets, followed by comparison of all 15 pairs among the six models.

The numbers of model pairs with larger Structure MSE reductions in the three segments are 15/15, 14/15, and 14/15, respectively. Dividing the sum of Structure reductions over all model pairs by the sum of total MSE reductions gives Structure shares of 78.96\%, 81.74\%, and 82.28\%. On the 11 common datasets, the corresponding pair counts are 11/15, 13/15, and 13/15, with Structure shares of 78.18\%, 77.44\%, and 90.40\%. These results support Structure as the larger contributor to MSE gaps between models in most cases. The corresponding MAE pair counts on the 5 additional datasets are 8/15, 12/15, and 10/15, still favoring Structure in most pairs but without the same monotonic pattern. MSE is additive under independent decomposition, while component MAEs are not; the MAE pair counts are therefore not interpreted as contribution shares of total MAE.

\subsection{Short-Term Datasets and the Influence of Local Samples}

\begin{figure}[!htbp]
\centering
\includegraphics[width=\linewidth]{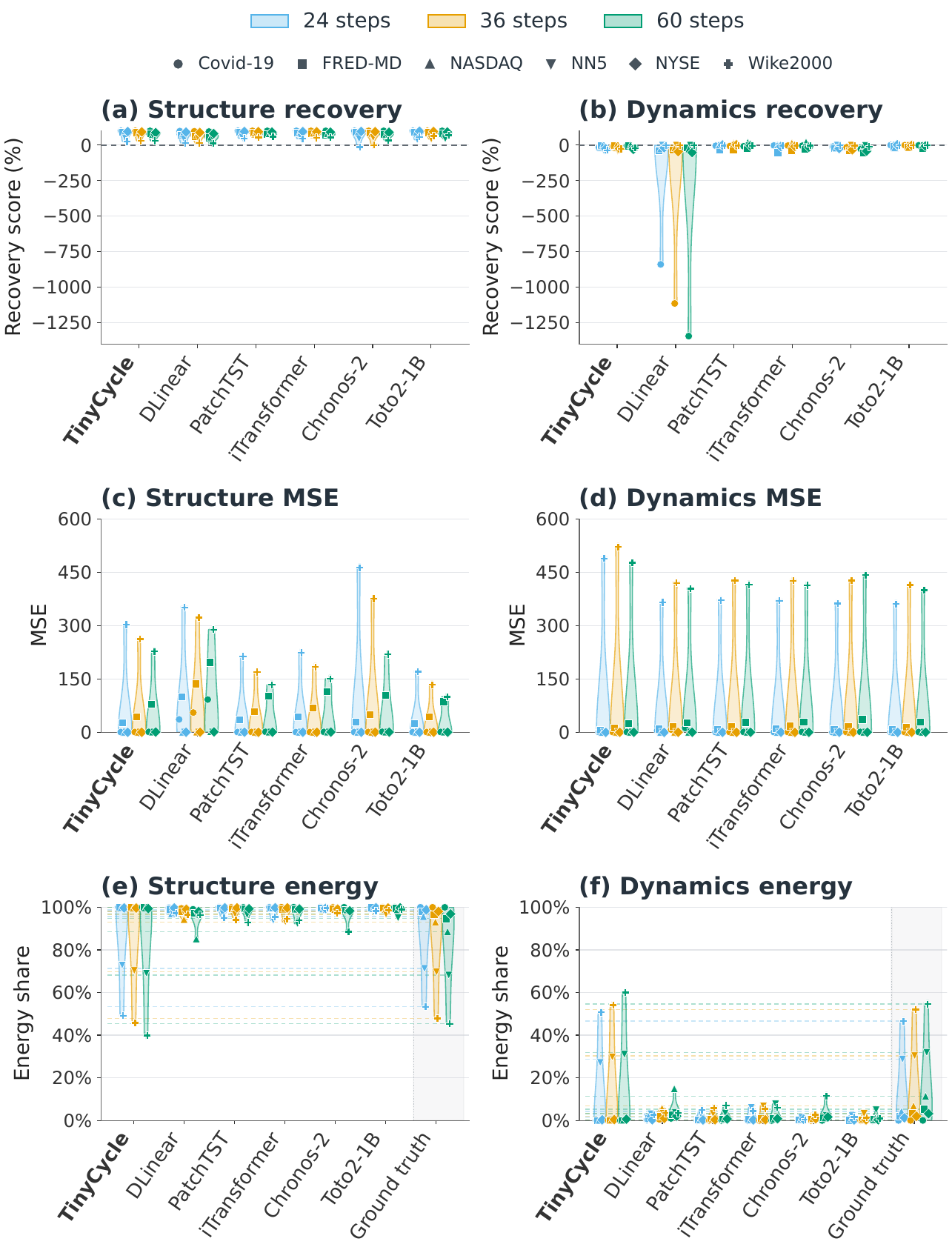}
\caption{Structure and Dynamic analysis on six short-term datasets. Panels, marker shapes, and violins are defined as in Figure~\ref{fig:tfb-q2-long}, with blue, orange, and green now indicating the 24-, 36-, and 60-step prefixes. To retain all observations, the recovery axis extends from $-1400\%$ to 100\%, and the MSE axis from 0 to 600, both continuously; the energy axis remains 0--100\%. Extreme points are neither removed nor clipped.}
\label{fig:tfb-q2-short}
\end{figure}

Figure~\ref{fig:tfb-q2-short} retains the same six-panel format for six short-term datasets, changing the prefixes to 24, 36, and 60 steps. NASDAQ and NYSE use $P=1$, for which Structure is only the window level; FRED-MD uses $P=12$, and Covid-19, NN5, and Wike2000 use $P=7$. ILI's $P=52$ exceeds the first two prefixes, so it is excluded from the common-prefix figure but retained in the complete 60-step statistics.

Across the seven short-term datasets over the complete 60 steps, average Structure and Dynamic recovery are 72.66\% and $-41.93\%$, respectively, with Structure recovery higher in all 42 model--dataset settings. The predicted Structure energy share is 98.55\%, and the Dynamic MSE share is 58.81\%. The extremely low Dynamic recovery value in the figure comes from DLinear on Covid-19, indicating that its Dynamic predictions are worse than the zero-Dynamics reference. Error magnitudes vary greatly across short-term datasets, so they are not pooled with long-term datasets for averaging.

Among the 36 combinations on the six common datasets, Dynamic MSE increases successively over the three prefixes in 30. The six nonmonotonic combinations are concentrated in five models on Wike2000 and TinyCycle on NN5. The Wike2000 results are sensitive to one channel: its ground-truth peak on November 4, 2013 is 2,291,780, whereas its training-set maximum is 7,914. After removing this channel solely for diagnostic purposes, all five combinations recover the monotonic direction. On NN5, TinyCycle's 36-step Dynamic MSE exceeds its 60-step value by 0.001, and removing the single most unfavorable origin out of 100 test origins, or one relevant channel, can reverse the direction. Both phenomena can be traced to local samples; the main figures and summaries in this section retain all original data. These cases differ from the widespread changes in Structure error on the additional long-term datasets, strong Dynamic recovery on CzeLan, and TinyCycle's performance differences at distant horizons on the additional datasets.

\subsection{Results on Gift-eval}
\label{app:GIFT-Eval_detail}

\begin{figure}[htbp]
    \centering
    \includegraphics[width=0.98\linewidth,trim={0 8 0 0},clip]{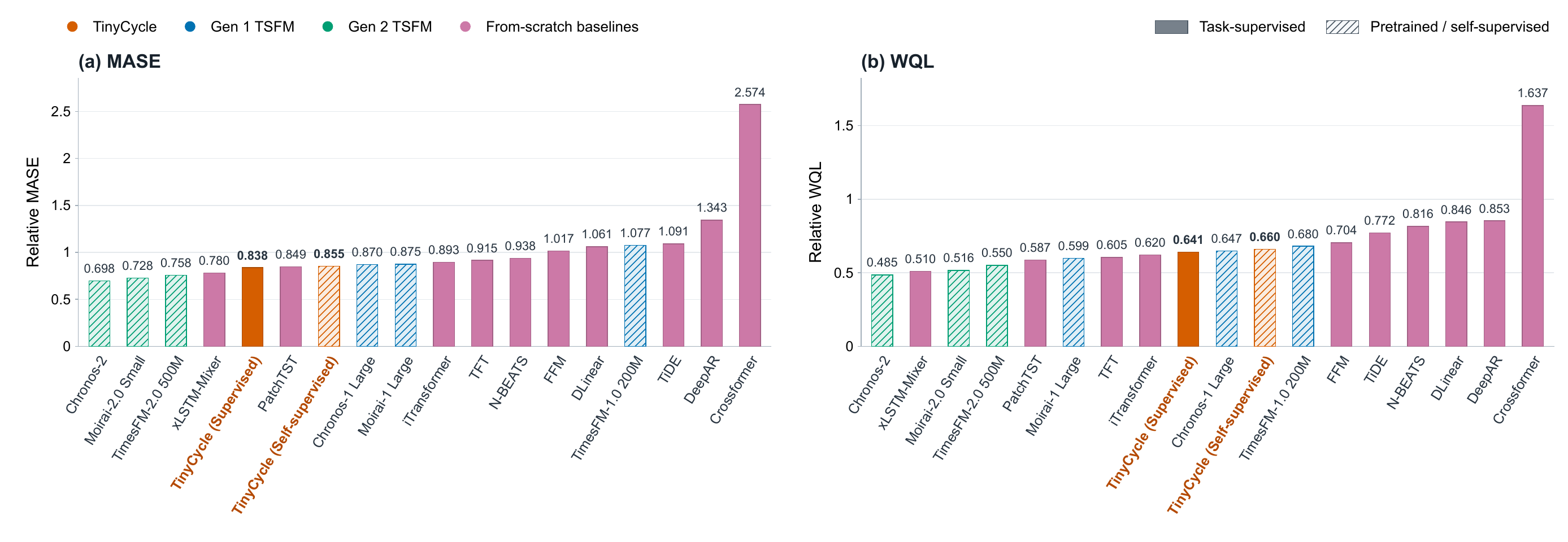}
    \caption{Relative MASE and relative WQL over all 97 GIFT-Eval configurations. Both TinyCycle variants use the adaptive-order extension described in this section; solid bars indicate supervised training on the target task, and hatched bars indicate pretrained foundation models or context-based self-supervised adaptation. Metrics are first normalized by SeasonalNaive within each configuration and then aggregated by the geometric mean. Each panel is sorted independently, and lower values are better.}
    \label{fig:gift-eval-performance}
\end{figure}

GIFT-Eval~\citep{gift-eval} covers multiple sampling frequencies and forecast horizons. We use all 97 task configurations, comprising 55 short-term, 21 medium-term, and 21 long-term configurations, and evaluate 371,330 univariate test windows under each setting. Testing follows the official series and rolling origins without subsampling windows. Figure~\ref{fig:gift-eval-performance} presents the supervised and context-based self-supervised settings and compares them with models from the same snapshot of public results.

\paragraph{Model and fitting settings.}
We use an adaptive-order extension of TinyCycle that shares autoregressive coefficients across periodic phases, has no bias, and constrains the coefficients to sum to 1. The candidate orders are $\{1,2,4,8,16,30,\allowbreak{} 48,64,96,128\}$, restricted by the available history length. Candidate periods are 1 and the seasonal period provided by GluonTS for the sampling frequency, regularization strength is selected from $\{0,0.01,1\}$, and at most the most recent 4096 historical steps are used. Coefficients are fitted by regularized least squares with the sum constraint. Forecasting recursively uses previously generated values, checks the stability of recursive characteristic roots other than the unit root, and shrinks the coefficients toward uniform weights when necessary. This extension uses at most 128 autoregressive coefficients.

The supervised version fits coefficients shared within each configuration on the official training set and uses one forecast window at the end of the official validation set to select the period, order, and regularization strength. The selection metric is MAE normalized by the historical seasonal-difference scale and then averaged equally over series. At most 2048 series are selected deterministically from each of the training and validation sets, and training fits use at most 50,000 time points. After hyperparameter selection, the coefficients fitted on the training set are retained, and configurations and weights are frozen before testing.

The context-based self-supervised version uses no externally pretrained weights and does not access the official training or validation splits of the target task. At each forecast origin, it independently uses the currently observed history of each univariate series. If the history length is $L\geq8$, the last $\min(H,\lfloor L/5\rfloor)$ steps are held out for internal validation, where $H$ is the forecast horizon. Candidates are fitted on the earlier prefix and selected using this holdout, then refitted on the entire known history, with at most 2048 time points used in each fit. If fewer than 8 historical steps are available, the last value is repeated. Coefficients are re-estimated for each context and are not retained across forecast origins.

\paragraph{Probabilistic forecasts and evaluation metrics.}
Both settings estimate predictive standard deviations from a robust scale of one-step innovation residuals and seasonal autoregressive error propagation, producing nine Gaussian quantiles at $0.1,0.2,\ldots,0.9$. An uncertainty multiplier is calibrated on the supervised validation segment or the internal context holdout and constrained to $[0.1,10]$; the supervised version additionally stores this scalar. Missing inputs are filled by causal forward filling, and missing test labels are masked by the official evaluator. We report mean absolute scaled error (MASE) and weighted quantile loss (WQL) averaged over the nine quantiles. In the figure, each configuration's metric is first divided by the corresponding SeasonalNaive metric for that configuration, and the geometric mean is then taken over the 97 ratios. Lower values are better, and 1 indicates performance equal to SeasonalNaive.

\paragraph{Results.}
The supervised version achieves relative MASE and relative WQL of 0.838 and 0.641, respectively, and the context-based self-supervised version achieves 0.855 and 0.660, respectively, all below SeasonalNaive. In MASE, the supervised version outperforms all supervised models except xLSTM-Mixer, as well as first-generation TSFMs, suggesting that Structure modeling has some generality. Because TinyCycle is not designed specifically for quantile forecasting, its WQL performance is relatively weaker.

\section{Counterexample Analysis}
\label{app:counterexample-analysis}

The Structure--Dynamics decomposition provides a common coordinate system for comparing forecast components, while the recoverability of each component depends on the data and model. Using Exchange and the counterexamples in Appendix~\ref{app:tfb-additional}, this section explains the meaning of the decomposition under weak periodicity, how TinyCycle models such data, and why individual observations deviate from the overall results.

\subsection{Structure and Dynamics in Data with Extremely Weak Periodicity}
\label{app:counterexample-exchange}

The diagnostic period for Exchange is $P=1$. In this case, Eq.~\eqref{eq:phase-state} remains a valid orthogonal projection, with all time points assigned to the same phase. For each channel $j$, Structure and Dynamics are
\begin{equation}
    S_{h,j}=\bar y_j=\frac1L\sum_{s=1}^{L}y_{s,j},
    \qquad R_{h,j}=y_{h,j}-\bar y_j.
    \label{eq:exchange-level-decomposition}
\end{equation}
Applying the same procedure to predictions, Structure error measures the difference in mean levels between the predicted and true windows, whereas Dynamic error measures the difference between the two demeaned trajectories. Because Dynamics have zero mean within the scoring window, total MSE still satisfies Eq.~\eqref{eq:state-error-decomposition}. Extremely weak periodicity therefore changes the meaning of the Structure term without invalidating the decomposition. The periodic profile after removing the window mean remains well defined and is identically zero, but its energy-normalized recovery score is undefined because the denominator is zero.

This interpretation preserves the distinction among level, drift, and turning points in exchange-rate trajectories. The window mean level enters Structure, while within-window trend changes, turning points, and local fluctuations enter Dynamics. Dynamics are therefore not equivalent to high-frequency noise, nor are they unpredictable by definition. High Structure energy likewise does not establish strong periodicity, because it includes the squared energy of the mean level. The true future mean is used for post hoc evaluation and is unavailable to TinyCycle during forecasting. Whether a prediction accurately recovers this level still depends on how well the history explains the future mean. In the six-model TFB analysis, the Structure MSE on Exchange increases from 0.144 for the 192-step prefix to 0.674 for the 720-step prefix, a 369.4\% increase (Table~\ref{tab:tfb-body-change}). Because the mean is re-estimated separately in each prefix, this result indicates substantial differences in the models' level-estimation errors for future windows of different lengths; patterns of Structure-error variation on periodic data cannot be applied directly to Exchange.

\subsection{How TinyCycle Models Exchange}
\label{app:counterexample-tinycycle}

The component analysis of TinyCycle in this section uses the original frozen outputs before the lookback extension. Mean correction is enabled for Exchange and takes the form in Eq.~\eqref{eq:tc-mean-equivalence}: the input-window mean is first subtracted, recursion is applied to historical blocks centered on that mean, and the mean is then added back. Thus, even without a clear periodic profile, the model has a path for propagating the local level, without relying entirely on recursive weights whose sum is not constrained to 1 to preserve the absolute input level.

The boundary term further carries into the forecast the deviation of the last observation from the mean at the final position of the historical blocks. The decay scale on Exchange is $\tau P=672$ steps, and the gains fitted on the training set are 1 for all four TFB forecast horizons, allowing this correction to persist over longer forecast intervals. It is added only to the output and does not enter subsequent recursion. These mechanisms explain how TinyCycle can still produce useful forecasts on weakly periodic data. Under the original configuration, TinyCycle's average MSE/MAE across the four horizons on Exchange is 0.376/0.407, lower than those of the three lightweight baselines; at 720 steps, its MSE is 0.916, higher than DLinear's 0.637 and iTransformer's 0.619 (the two baseline results are in Table~\ref{tab:eight_models_per_task}). Level propagation and a shared combination of historical blocks retain some forecasting ability, while trajectory changes over long horizons that are not described by these mechanisms can still produce substantial errors.

Existing component analyses further locate this forecasting ability. Under the original configuration, TinyCycle's Structure and Dynamic MSE on the complete 720-step Exchange forecast are 0.635 and 0.280, respectively. Relative to the 720-step historical-mean baseline, total MSE decreases by 0.600, with Structure decreasing by 0.633 and Dynamics offsetting part of the improvement (Tables~\ref{tab:lightweight-source-attribution} and~\ref{tab:performance-source-components-full}). Removing Dynamics from the same prediction reduces total MSE from 0.916 to 0.883 (Table~\ref{tab:lightweight-dynamic-removal}). This comparison shows that this configuration's gains over the historical mean arise from more accurate estimation of the future level, while the generated nonconstant variations provide no net improvement.

\subsection{Sources of the TFB Counterexamples}
\label{app:counterexample-tfb}

\paragraph{Relative gaps in the first segment on Exchange.}
Among the 39 dataset--segment comparisons across all 13 long-term datasets, the first segment on Exchange is the only case in which the relative Dynamic gap exceeds the Structure gap, at 20.07\% and 15.64\%, respectively. The immediate reason is evident in the values before normalization: the six-model average Structure MSE is 0.674 and its minimum is 0.583, while the average Dynamic MSE is 0.433 and its minimum is 0.361. The absolute Dynamic excess over its own minimum is 0.072, smaller than the Structure excess of 0.091, but division by the smaller minimum error reverses their relative ordering.

Here, projection is first applied over the complete 720 steps, followed by scoring over the first 192 steps: Structure compares errors in the full-window mean, while Dynamics compare trajectory deviations from that mean in the first segment. The latter need not have zero mean within the shorter interval. The two segment MSEs therefore cannot be added directly, and the relative gaps above cannot determine which component contributes more to total error. This differs from an analysis that re-centers within the 192-step prefix.

\paragraph{Gains from Dynamics in individual model pairs.}
The model-pair comparisons on the five additional datasets use independent projections within three 240-step segments, allowing total MSE reductions to be decomposed directly. In the middle segment, Toto2-1B reduces Structure and Dynamic MSE relative to Chronos-2 by 0.007 and 0.015, respectively; in the final segment, TinyCycle reduces them relative to DLinear by 0.001 and 0.002, respectively. These two pairs are the exceptions to the 14/15 pairs with larger Structure reductions in their respective segments. Both components improve, but Dynamics improve more, showing that the relative advantage of a particular model pair can arise from Dynamics. A larger Structure contribution in most model pairs does not determine the source of the performance difference in every pair.

\paragraph{Recoverable Dynamics and difficult-to-recover Structure.}
The six-model average Dynamic recovery on CzeLan reaches 64.50\%, providing an example of relatively strong Dynamic recoverability. Each model's Dynamic recovery exceeds 15\% in all ten consecutive time blocks and remains high when channels are removed one at a time. The phenomenon persists under these diagnostics and cannot be attributed to a single time interval or variable. Statistically, this means that the shared profile with $P=48$ does not retain all predictable variation, and models also recover some deviations from that profile. The current diagnostics locate the distribution of this variation but cannot yet attribute it to a particular external driving mechanism. In contrast, Structure itself is difficult to recover on Wind: Toto2-1B has Structure recovery of $-21.42\%$ and Dynamic recovery of 1.89\%, and their ordering remains unchanged after removing the most unfavorable 5\% of origins. The corresponding values for iTransformer are $-6.22\%$ and $-4.34\%$, both worse than their respective zero-component references. Here, the reversal in recovery ordering primarily indicates inaccurate Structure prediction and cannot generally be interpreted as strong Dynamic prediction.

\paragraph{Local events and sample sensitivity in short-term counterexamples.}
On Wike2000, Dynamic MSE decreases from 36 to 60 steps for five models, with the counterexamples concentrated in the same channel. This channel has a ground-truth peak of 2,291,780 on November 4, 2013, while its training-set maximum is only 7,914. With the training scale held fixed, this event produces a large squared error and is scored at multiple origins because consecutive forecast windows overlap. The two prefixes also re-estimate Structure separately and use different averaging denominators, so the influence of a few large errors on the prefix averages can reverse the direction of monotonicity. After removing this channel solely for diagnostic purposes, Dynamic MSE again increases with prefix length for all five models. For TinyCycle on NN5, the difference is only 0.001, and removing the single most unfavorable origin out of 100, or one relevant channel, can reverse the direction; this channel does not exhibit the large scale jump seen in Wike2000. The former case identifies a concentrated event, while the latter reflects sample sensitivity of a small difference. Neither provides a reason to remove these observations from the reported statistics.

\paragraph{Projection scope and phase weights.}
Some changes in Structure error arise from the evaluation definition. When each prefix is projected independently, the average profile is re-estimated as window length changes, so Structure MSE can increase or decrease. When full-window Structure is fixed before segmentation, the error of the same profile in each segment depends on how often each phase appears. The diagnostic period of PEMS04/08 is 288, whereas the three segments have lengths of 192, 144, and 384, which are not integer multiples of a complete cycle. Structure MSE and the best-model denominator can therefore vary between segments. When phase weights are identical across segments, equal fixed-Structure errors follow by definition. These two types of comparison should be interpreted separately. Stable relative Structure gaps also do not imply that TinyCycle has an advantage at distant horizons on more datasets: in the final segment over the seven additional datasets, it ranks 4/6 in MSE and 5/6 in MAE. After removing the 5\% of origins most unfavorable to TinyCycle on each dataset, its MAE still exceeds that of the best baseline selected using the complete data (Appendix~\ref{app:tfb-additional}).

\section{Ablation Study of TinyCycle}
\label{app:tinycycle-ablation}

\subsection{Experimental Settings and Ablation Variants}
\label{app:tinycycle-ablation-setup}

Except for the ablated components, the experimental settings match those in the main text.

\paragraph{Recursive feedback and output corrections.}
The \emph{w/o AR} variant removes autoregressive feedback: it repeats the first cycle obtained by weighting the observed history throughout the forecast horizon, without feeding generated cycles into subsequent inputs. When retained, the boundary term still decays with the actual forecast lead according to Eq.~\eqref{eq:tinycycle-boundary}. The \emph{w/o mean correction} variant disables the input-window mean compensation in Eq.~\eqref{eq:tc-mean-equivalence}, while \emph{w/o boundary correction} sets $g=0$ and removes this parameter. The full model and all removal combinations of these three components form eight variants. We also report \emph{w/o AR} with the original $w,g$ frozen, distinguishing a prediction intervention with fixed parameters from an ablation that refits the boundary gain.

\paragraph{Learning cycle coefficients.}
The \emph{w/o soft sharing} variant sets $\lambda=0$. The \emph{w/o age weighting} variant uses uniform age weights $a_i=1$, still normalizes the mean diagonal entry of the penalty matrix to one, and retains the original $\lambda$. Hard sharing constrains all historical cycle coefficients $w_i$ to a single learned scalar. Fixed uniform coefficients set $w_i=1/Q$. Both retain recursive feedback and refit one global boundary gain, giving two and one learned parameters, respectively.

\paragraph{Sharing across channels and phases.}
The \emph{w/o channel sharing} variant learns $Q$ coefficients per channel. The \emph{w/o phase sharing} variant groups training targets by their absolute row index $t\bmod P$, learns $Q$ coefficients per phase, and uses the corresponding absolute phase at prediction time. Both use the original training observations and loss weighted by channel scale, with the regularization term scaled by the mean diagonal entry of each group's Gram matrix. Each variant still fits only one global $g$, yielding $cQ+1$ and $PQ+1$ parameters, respectively. The phase-specific variant thus also introduces a dependence on absolute phase alignment.

\subsection{Overall Results and Component Effects}
\label{app:tinycycle-ablation-results}

Table~\ref{tab:tinycycle-ablation-overall} summarizes all 15 variants. The full model has a mean MSE of 0.321 and MAE of 0.345, with an average of 25.25 learned parameters. For \emph{w/o AR} with a refitted boundary gain, MSE and MAE increase by 22.89\% and 7.88\%, respectively. The corresponding increases with frozen parameters are 23.71\% and 8.13\%. The \emph{w/o boundary correction} variant increases MSE and MAE by 18.40\% and 11.14\%. Under the current configurations, both cycle recursion and boundary correction therefore help reduce average forecasting error.


\begin{table}[htbp]
\centering
\scriptsize
\renewcommand{\arraystretch}{1.16}
\caption{Overall comparison of TinyCycle component and sharing ablations. Full TinyCycle is the reference; all variants cover the same eight datasets and four forecast horizons.}
\label{tab:tinycycle-ablation-overall}
\fontsize{8}{9}\selectfont
\setlength{\tabcolsep}{2.3pt}
\begin{tabular}{@{}l*{5}{c}@{}}
\toprule
Variant & MSE & MAE & $\Delta$MSE (\%) & $\Delta$MAE (\%) & Mean params. \\
\midrule
Full TinyCycle & 0.321 & 0.345 & +0.00 & +0.00 & 25.25 \\
\midrule
w/o AR (refit $g$) & 0.394 & 0.372 & +22.89 & +7.88 & 25.25 \\
w/o boundary correction & 0.380 & 0.383 & +18.40 & +11.14 & 24.25 \\
w/o mean correction & 0.335 & 0.367 & +4.57 & +6.52 & 25.25 \\
w/o AR \& boundary & 0.445 & 0.405 & +38.74 & +17.64 & 24.25 \\
w/o AR \& mean & 0.389 & 0.380 & +21.25 & +10.30 & 25.25 \\
w/o mean \& boundary & 0.362 & 0.386 & +12.76 & +11.98 & 24.25 \\
w/o AR, mean \& boundary & 0.417 & 0.399 & +30.03 & +15.66 & 24.25 \\
\midrule
w/o soft sharing & 0.326 & 0.346 & +1.56 & +0.54 & 25.25 \\
w/o age weighting & 0.322 & 0.347 & +0.46 & +0.60 & 25.25 \\
Hard-shared coefficients & 0.364 & 0.373 & +13.42 & +8.16 & 2.00 \\
Fixed uniform coefficients & 0.364 & 0.370 & +13.59 & +7.41 & 1.00 \\
w/o channel sharing & 0.321 & 0.345 & +0.03 & +0.05 & 4610.75 \\
w/o phase sharing & 0.330 & 0.349 & +2.86 & +1.25 & 709.00 \\
\midrule
w/o AR (frozen $w,g$) & 0.397 & 0.373 & +23.71 & +8.13 & 25.25 \\
\bottomrule
\end{tabular}
\par\vspace{3pt}
\begin{minipage}{\linewidth}\scriptsize
Note: MSE and MAE are averaged over all valid test origins, forecast steps, and channels within each task, then macro-averaged with equal weight across the 32 tasks. $\Delta=100(E_{\mathrm{variant}}/E_{\mathrm{full}}-1)$ is computed from unrounded macro-averages; positive values indicate higher error. Mean params. is the equally weighted mean number of independent learnable real scalars in each task's model. The frozen control counts its inherited model parameters; expanded copies of coefficients are not counted again. The refitted non-AR variant refits the global boundary gain $g$ for its modified predictions using training data only; the frozen variant retains the full model's $w,g$. Other variants retaining boundary correction also fit $g$ on training data for their respective predictions. Here, w/o means without, AR denotes autoregressive feedback, and mean/boundary refer to the corresponding corrections. w/o age weighting sets $a_i=1$ while retaining soft-sharing regularization.
\end{minipage}
\end{table}

Mean correction is already disabled in the original configurations for ETTh1, ETTm1, Weather, and Electricity, so \emph{w/o mean correction} changes only the other 16 tasks. On these tasks, MSE and MAE increase by 8.35\% and 12.89\%, compared with 4.57\% and 6.52\% over all 32 tasks. The effects of multiple components cannot be obtained by adding their individual increases. For example, \emph{w/o mean \& boundary} has an MSE of 0.362, lower than the 0.380 of \emph{w/o boundary correction}, but a slightly higher MAE. These combinations reflect interactions between the corrections and the base prediction.

The \emph{w/o soft sharing} and \emph{w/o age weighting} variants increase overall MSE by 1.56\% and 0.46\%, respectively. ETTm1, Weather, and Electricity, whose original configurations have $\lambda=0$, remain unchanged in both comparisons. Among the other 20 tasks, uniform age weights lower MSE on 13 and raise it on seven. \tcRevision{Section~\ref{app:tinycycle-age-weighting} examines the effect of age weighting on the fitted coefficients and forecast errors.} Constraining historical coefficients to one learned scalar or fixing all of them to $1/Q$ raises MSE by 13.42\% and 13.59\%, respectively, indicating that allowing different coefficients for different historical cycles improves average accuracy on the current tasks.

For \emph{w/o channel sharing}, the average parameter count rises to 4610.75, while MSE and MAE increase by only 0.03\% and 0.05\%. MSE improves on 16 tasks and worsens on 16. For \emph{w/o phase sharing}, the average parameter count is 709, and MSE and MAE increase by 2.86\% and 1.25\%. With the same training data and fixed hyperparameters, neither finer-grained coefficient setting improves overall error. The full model's sharing scheme achieves similar or lower average error with fewer parameters.

\subsection{Results by Dataset and Forecast Horizon}
\label{app:tinycycle-ablation-detail}

Table~\ref{tab:tinycycle-ablation-datasets} averages the four forecast horizons equally for each dataset, while Table~\ref{tab:tinycycle-ablation-horizons} averages the eight datasets equally for each horizon. Both retain all 15 variants. The effect of \emph{w/o AR} is larger on Traffic and Electricity, where mean MSE increases by 98.05\% and 53.03\%, respectively. The \emph{w/o boundary correction} variant raises mean MSE on Exchange by 110.11\% but lowers it on ETTh1 by 0.89\%. ETTm1 and ETTm2 predict only one cycle when $L=P=96$, so removing recursive feedback does not change their predictions. Differences emerge at longer horizons. These results correspond to four separate forecasting tasks, rather than segments of a single long forecast.


\begin{table}[htbp]
\centering
\footnotesize
\caption{Dataset-level means for TinyCycle ablations. Each entry equally averages the four forecast horizons $L\in\{96,192,336,720\}$ for that dataset. All 15 variants are shown in two groups of dataset columns.}
\label{tab:tinycycle-ablation-datasets}
\footnotesize
\renewcommand{\arraystretch}{0.98}
\fontsize{8}{7.5}\selectfont
\setlength{\tabcolsep}{2.3pt}
\begin{tabular}{@{}l*{8}{c}@{}}
\toprule
\multirow{2}{*}{Variant} & \multicolumn{2}{c}{ETTh1} & \multicolumn{2}{c}{ETTh2} & \multicolumn{2}{c}{ETTm1} & \multicolumn{2}{c}{ETTm2} \\
\cmidrule(lr){2-3}\cmidrule(lr){4-5}\cmidrule(lr){6-7}\cmidrule(lr){8-9}
 & MSE & MAE & MSE & MAE & MSE & MAE & MSE & MAE \\
\midrule
Full TinyCycle & 0.394 & 0.427 & 0.346 & 0.385 & 0.355 & 0.379 & 0.258 & 0.315 \\
\midrule
w/o AR (refit $g$) & 0.404 & 0.417 & 0.380 & 0.398 & 0.355 & 0.377 & 0.261 & 0.316 \\
w/o boundary correction & 0.391 & 0.426 & 0.346 & 0.390 & 0.359 & 0.379 & 0.295 & 0.342 \\
w/o mean correction & 0.394 & 0.427 & 0.496 & 0.486 & 0.355 & 0.379 & 0.302 & 0.366 \\
w/o AR \& boundary & 0.402 & 0.417 & 0.380 & 0.399 & 0.360 & 0.377 & 0.293 & 0.341 \\
w/o AR \& mean & 0.404 & 0.417 & 0.391 & 0.417 & 0.355 & 0.377 & 0.278 & 0.345 \\
w/o mean \& boundary & 0.391 & 0.426 & 0.495 & 0.489 & 0.359 & 0.379 & 0.336 & 0.387 \\
w/o AR, mean \& boundary & 0.402 & 0.417 & 0.391 & 0.417 & 0.360 & 0.377 & 0.308 & 0.365 \\
\midrule
w/o soft sharing & 0.420 & 0.429 & 0.345 & 0.386 & 0.355 & 0.379 & 0.269 & 0.320 \\
w/o age weighting & 0.412 & 0.442 & 0.340 & 0.385 & 0.355 & 0.379 & 0.257 & 0.317 \\
Hard-shared coefficients & 0.414 & 0.443 & 0.342 & 0.387 & 0.372 & 0.390 & 0.259 & 0.319 \\
Fixed uniform coefficients & 0.411 & 0.434 & 0.341 & 0.386 & 0.382 & 0.390 & 0.262 & 0.321 \\
w/o channel sharing & 0.403 & 0.436 & 0.337 & 0.383 & 0.360 & 0.381 & 0.257 & 0.315 \\
w/o phase sharing & 0.397 & 0.430 & 0.347 & 0.386 & 0.394 & 0.400 & 0.261 & 0.317 \\
\midrule
w/o AR (frozen $w,g$) & 0.412 & 0.422 & 0.397 & 0.403 & 0.355 & 0.377 & 0.262 & 0.316 \\
\bottomrule
\end{tabular}
\par\medskip
\fontsize{8}{7.5}\selectfont
\setlength{\tabcolsep}{2.3pt}
\begin{tabular}{@{}l*{8}{c}@{}}
\toprule

\multirow{2}{*}{Variant} & \multicolumn{2}{c}{Weather} & \multicolumn{2}{c}{Electricity} & \multicolumn{2}{c}{Traffic} & \multicolumn{2}{c}{Exchange} \\
\cmidrule(lr){2-3}\cmidrule(lr){4-5}\cmidrule(lr){6-7}\cmidrule(lr){8-9}
 & MSE & MAE & MSE & MAE & MSE & MAE & MSE & MAE \\
\midrule
Full TinyCycle & 0.248 & 0.298 & 0.165 & 0.260 & 0.416 & 0.281 & 0.385 & 0.413 \\
\midrule
w/o AR (refit $g$) & 0.292 & 0.328 & 0.253 & 0.309 & 0.824 & 0.422 & 0.385 & 0.408 \\
w/o boundary correction & 0.257 & 0.306 & 0.166 & 0.260 & 0.417 & 0.281 & 0.808 & 0.680 \\
w/o mean correction & 0.248 & 0.298 & 0.165 & 0.260 & 0.415 & 0.280 & 0.309 & 0.442 \\
w/o AR \& boundary & 0.292 & 0.328 & 0.253 & 0.309 & 0.824 & 0.422 & 0.757 & 0.650 \\
w/o AR \& mean & 0.292 & 0.328 & 0.253 & 0.309 & 0.824 & 0.422 & 0.316 & 0.426 \\
w/o mean \& boundary & 0.257 & 0.306 & 0.166 & 0.260 & 0.416 & 0.280 & 0.475 & 0.560 \\
w/o AR, mean \& boundary & 0.292 & 0.328 & 0.253 & 0.309 & 0.824 & 0.422 & 0.508 & 0.553 \\
\midrule
w/o soft sharing & 0.248 & 0.298 & 0.165 & 0.260 & 0.416 & 0.280 & 0.388 & 0.421 \\
w/o age weighting & 0.248 & 0.298 & 0.165 & 0.260 & 0.416 & 0.281 & 0.386 & 0.413 \\
Hard-shared coefficients & 0.280 & 0.331 & 0.226 & 0.309 & 0.632 & 0.390 & 0.386 & 0.414 \\
Fixed uniform coefficients & 0.285 & 0.325 & 0.227 & 0.307 & 0.633 & 0.388 & 0.375 & 0.410 \\
w/o channel sharing & 0.225 & 0.285 & 0.162 & 0.257 & 0.428 & 0.284 & 0.394 & 0.418 \\
w/o phase sharing & 0.276 & 0.308 & 0.166 & 0.259 & 0.415 & 0.278 & 0.385 & 0.413 \\
\midrule
w/o AR (frozen $w,g$) & 0.289 & 0.324 & 0.253 & 0.309 & 0.824 & 0.423 & 0.383 & 0.408 \\
\bottomrule
\end{tabular}
\par\smallskip
\parbox{\linewidth}{\footnotesize Note: For each dataset, errors are first averaged over all test elements within each of its four tasks, then macro-averaged equally across the four horizons. Tasks are not weighted by their numbers of origins or channels. Values are rounded to three decimal places and do not establish equality of the unrounded values. The non-AR variant with refitted $g$ and the intervention with frozen $w,g$ are listed separately. Variant names follow Table~\ref{tab:tinycycle-ablation-overall}.}
\end{table}

\begin{table}[htbp]
\centering
\footnotesize
\caption{Forecast-horizon means for TinyCycle ablations. Each entry equally averages the eight datasets at the corresponding forecast horizon $L$.}
\label{tab:tinycycle-ablation-horizons}
\footnotesize
\renewcommand{\arraystretch}{0.98}
\fontsize{8}{7.5}\selectfont
\setlength{\tabcolsep}{2.3pt}
\begin{tabular}{@{}l*{8}{c}@{}}
\toprule
\multirow{2}{*}{Variant} & \multicolumn{2}{c}{$L=96$} & \multicolumn{2}{c}{$L=192$} & \multicolumn{2}{c}{$L=336$} & \multicolumn{2}{c}{$L=720$} \\*
\cmidrule(lr){2-3}\cmidrule(lr){4-5}\cmidrule(lr){6-7}\cmidrule(lr){8-9}
 & MSE & MAE & MSE & MAE & MSE & MAE & MSE & MAE \\*
\midrule
Full TinyCycle & 0.239 & 0.286 & 0.280 & 0.319 & 0.324 & 0.352 & 0.440 & 0.422 \\
\midrule
w/o AR (refit $g$) & 0.305 & 0.314 & 0.349 & 0.346 & 0.405 & 0.382 & 0.518 & 0.446 \\
w/o boundary correction & 0.301 & 0.336 & 0.341 & 0.363 & 0.385 & 0.390 & 0.492 & 0.443 \\
w/o mean correction & 0.261 & 0.315 & 0.304 & 0.346 & 0.347 & 0.376 & 0.430 & 0.432 \\
w/o AR \& boundary & 0.355 & 0.357 & 0.399 & 0.383 & 0.459 & 0.416 & 0.568 & 0.465 \\
w/o AR \& mean & 0.318 & 0.336 & 0.356 & 0.360 & 0.403 & 0.388 & 0.479 & 0.436 \\
w/o mean \& boundary & 0.292 & 0.339 & 0.331 & 0.366 & 0.371 & 0.393 & 0.454 & 0.446 \\
w/o AR, mean \& boundary & 0.345 & 0.357 & 0.381 & 0.379 & 0.431 & 0.407 & 0.512 & 0.451 \\
\midrule
w/o soft sharing & 0.245 & 0.289 & 0.286 & 0.321 & 0.329 & 0.353 & 0.443 & 0.423 \\
w/o age weighting & 0.243 & 0.291 & 0.282 & 0.321 & 0.324 & 0.353 & 0.440 & 0.422 \\
Hard-shared coefficients & 0.289 & 0.322 & 0.326 & 0.350 & 0.365 & 0.378 & 0.476 & 0.441 \\
Fixed uniform coefficients & 0.290 & 0.320 & 0.327 & 0.348 & 0.366 & 0.376 & 0.475 & 0.437 \\
w/o channel sharing & 0.237 & 0.285 & 0.278 & 0.318 & 0.323 & 0.353 & 0.446 & 0.423 \\
w/o phase sharing & 0.246 & 0.290 & 0.288 & 0.323 & 0.332 & 0.356 & 0.453 & 0.427 \\
\midrule
w/o AR (frozen $w,g$) & 0.306 & 0.314 & 0.352 & 0.346 & 0.410 & 0.384 & 0.521 & 0.447 \\
\bottomrule
\end{tabular}
\par\smallskip
\parbox{\linewidth}{\footnotesize Note: MSE/MAE are first averaged over all valid test origins, forecast steps, and channels within each task, then macro-averaged equally across the eight datasets. $L$ denotes the forecast horizon, distinct from the history length. Parameter settings and the meanings of refitting and freezing are as in Table~\ref{tab:tinycycle-ablation-overall}. Values are rounded to three decimal places.}
\end{table}

\subsection{\tcRevision{Role of Age Weighting}}
\label{app:tinycycle-age-weighting}

\tcRevision{Quadratic age weighting penalizes differences between older cycle coefficients more strongly, leaving recent coefficients more flexibility. Table~\ref{tab:tinycycle-age-weighting} shows how the effect on forecast error varies across datasets at the original sharing strength. At this fixed $\lambda$, quadratic weighting reduces the standard deviation of the oldest half of the fitted coefficients and increases that of the most recent half, relative to uniform weighting, on all five datasets with $\lambda>0$. We use equal-sized groups and omit the middle coefficient when $Q$ is odd.}

\begin{table}[htbp]
\centering
\caption{\tcRevision{Quadratic and uniform age weights. For each dataset, both variants use the same $\lambda$, and MSE and MAE are averaged equally over $L\in\{96,192,336,720\}$. $\lambda$ in ETTm1,Weather,Electricity is 0, so age weights is useless.} }
\label{tab:tinycycle-age-weighting}
\small
\begin{tabular}{@{}lrrrr@{}}
\toprule
& \multicolumn{2}{c}{\tcRevision{MSE}} & \multicolumn{2}{c}{\tcRevision{MAE}} \\
\cmidrule(lr){2-3}\cmidrule(lr){4-5}
\tcRevision{Dataset} & \tcRevision{Quadratic} & \tcRevision{Uniform} & \tcRevision{Quadratic} & \tcRevision{Uniform} \\
\midrule
\tcRevision{ETTh1} & \tcRevision{0.394} & \tcRevision{0.412} & \tcRevision{0.427} & \tcRevision{0.442} \\
\tcRevision{ETTh2} & \tcRevision{0.346} & \tcRevision{0.340} & \tcRevision{0.385} & \tcRevision{0.385} \\
\tcRevision{ETTm1} & \tcRevision{0.355} & \tcRevision{0.355} & \tcRevision{0.379} & \tcRevision{0.379} \\
\tcRevision{ETTm2} & \tcRevision{0.258} & \tcRevision{0.257} & \tcRevision{0.315} & \tcRevision{0.317} \\
\tcRevision{Weather} & \tcRevision{0.248} & \tcRevision{0.248} & \tcRevision{0.298} & \tcRevision{0.298} \\
\tcRevision{Electricity} & \tcRevision{0.165} & \tcRevision{0.165} & \tcRevision{0.260} & \tcRevision{0.260} \\
\tcRevision{Traffic} & \tcRevision{0.416} & \tcRevision{0.416} & \tcRevision{0.281} & \tcRevision{0.281} \\
\tcRevision{Exchange} & \tcRevision{0.385} & \tcRevision{0.386} & \tcRevision{0.413} & \tcRevision{0.413} \\
\bottomrule
\end{tabular}
\end{table}

\tcRevision{ETTh1 shows the largest dataset-level MSE reduction from quadratic weighting. At $L=96$ and $192$, the mean MSE is 0.369 with quadratic weights, 0.403 with uniform weights, and 0.408 with reversed quadratic weights. The reversed control assigns the strongest penalties to the most recent cycles while preserving $\lambda$ and the eigenvalues of the penalty matrix. To test the role of variation among the fitted coefficients, we replace either the most recent half or the oldest half with its group mean and refit the boundary gain on the training set. This preserves the sum of the coefficients. Averaging the most recent half raises mean MSE by 8.16\%, whereas averaging the oldest half leaves it nearly unchanged. The ETTh1 forecasts at these horizons thus benefit from retaining differences among recent cycle coefficients.}

\tcRevision{Across the other seven datasets, uniform weighting yields slightly lower mean MSE at $L=96$ and $192$. In a separate sensitivity analysis, we hold the other hyperparameters fixed and select one $\lambda$ per dataset and weighting scheme from the same 16 values. We average validation MSE across the four horizons after normalizing by the minimum validation MSE across both schemes at each horizon. Both schemes yield a mean test MSE of 0.321 across all 32 tasks at the reported precision. The unrounded means differ by 0.036\% relative to quadratic weighting. Quadratic weighting therefore provides task-dependent gains within soft sharing.}

\section{\tcRevision{Further Analysis of the TinyCycle Architecture}}
\label{app:phase-to-structure-prove}

\subsection{\tcRevision{Complexity Reduction and Generalization Benefits of Cycle-Based Modeling}}
\label{sec:cycle_theory}

\begin{figure}[t]
    \centering
    \includegraphics[width=\linewidth]{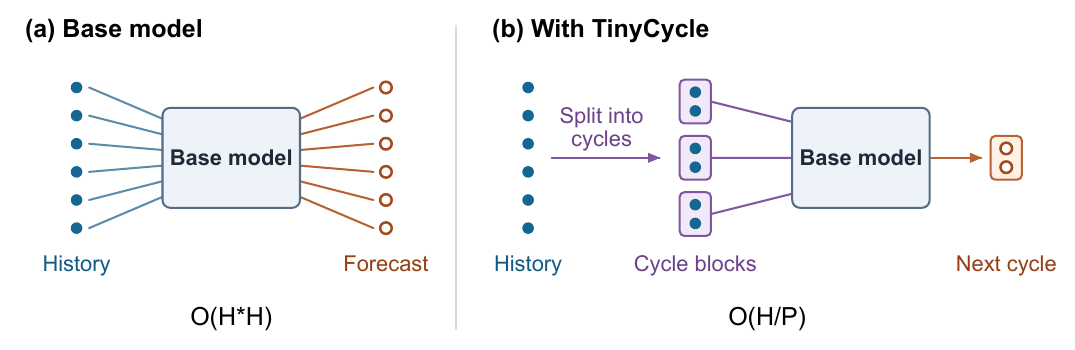}
    \caption{\tcRevision{Comparison between direct sequence forecasting
    and cycle-based modeling with TinyCycle.
    (a) The base model directly predicts the future sequence.
    (b) TinyCycle partitions the history into cycle blocks,
    learns a shared cycle transition mapping,
    and recursively generates future cycles.}}
    \label{fig:cycle_comparison}
\end{figure}

\tcRevision{As illustrated in Figure~\ref{fig:cycle_comparison},
conventional forecasting models directly learn a mapping
from a historical window to a future sequence,
$f:\mathbb{R}^{H}\rightarrow\mathbb{R}^{L}$.
In contrast, TinyCycle partitions the historical observations
into $Q=H/P$ cycle blocks of length $P$,
reformulating forecasting as a mapping from $Q$ historical
cycles to the next cycle, and recursively generates
subsequent predictions.}

\paragraph{\tcRevision{Reduction in conditional distribution complexity.}}
\tcRevision{Let $Z_r\in\mathbb{R}^{P\times c}$ denote the $r$-th cycle block.
TinyCycle constructs predictions using shared coefficients
$\mathbf{w}\in\mathbb{R}^{Q}$:}
\begin{equation}
\mbox{\tcRevision{$\displaystyle \hat Z_r=\sum_{i=0}^{Q-1}w_i\hat Z_{r-1-i},$}}
\label{eq:cycle_mapping}
\end{equation}
\tcRevision{where historical cycle blocks are initialized with
observed values.
Consequently, predictions at all phases and channels
are generated using the same
$\mathbb{R}^{Q}\to\mathbb{R}$ mapping.}

\noindent\tcRevision{\textbf{Proposition 1 (Shared Conditional Transition Mechanism).}
Suppose the underlying data-generating process satisfies}
\begin{equation}
\mbox{\tcRevision{$\displaystyle Z_r=\sum_{i=0}^{Q-1}w_i^*Z_{r-1-i}+E_r,$}}
\end{equation}
\tcRevision{where $E_r$ are independent and identically distributed,
independent of the history, with zero mean
and a common density $q_E$.
Then the conditional distribution of every future cycle
is determined by the same transition kernel:}
\begin{equation}
\mbox{\tcRevision{$\displaystyle K(Z_r\mid Z_{r-1:r-Q})
=q_E\left(
Z_r-\sum_{i=0}^{Q-1}w_i^*Z_{r-1-i}
\right).$}}
\end{equation}

\noindent\tcRevision{\textit{Proof.}
By the independence of the noise,
the conditional density follows directly.
Furthermore, by the chain rule of probability
and the periodic autoregressive property,
the joint conditional distribution of the next
$J$ cycles satisfies}
\begin{equation}
\mbox{\tcRevision{$\displaystyle p(Z_{1:J}\mid X)
=\prod_{r=1}^{J}
K(Z_r\mid Z_{r-1:r-Q}),$}}
\end{equation}
\tcRevision{where $X$ denotes the observed historical cycles.
Thus, the conditional distributions at different
forecasting horizons can all be generated recursively
from the same transition kernel.}
\hfill\tcRevision{$\square$}

\tcRevision{This result shows that cycle-based modeling does not
change the underlying data distribution.
Instead, it represents the conditional distributions
at different forecasting horizons through repeated
applications of a shared transition mechanism,
thereby reducing the number of mappings
that must be estimated independently.
For an unconstrained direct linear
$H\to H$ forecasting model,
the number of parameters is $H^2$,
whereas Equation~\eqref{eq:cycle_mapping}
requires only $Q=H/P$ shared coefficients.}

\paragraph{\tcRevision{Generalization benefits of parameter sharing.}}
\tcRevision{We further analyze how shared mappings affect
estimation error.
Consider $m=Pc$ prediction groups corresponding
to $P$ phases and $c$ channels.
Assume each group contains $n$ training samples:}
\begin{equation}
\mbox{\tcRevision{$\displaystyle \mathbf y_g=X_g\mathbf w_g+\boldsymbol\varepsilon_g,
\quad
X_g^\top X_g=nI_Q,$}}
\end{equation}
\tcRevision{where the training noise is independent both within
and across groups, has zero mean,
and covariance $\sigma^2 I_n$.
Assume that test inputs are independent of the
training data, have second-moment matrix $I_Q$,
and that test noise has variance $\sigma^2$.}

\noindent\tcRevision{\textbf{Theorem 1 (Generalization Gain from Shared Mappings).}
Define}
\begin{equation}
\mbox{\tcRevision{$\displaystyle \bar{\mathbf w}
=\frac{1}{m}\sum_{g=1}^{m}\mathbf w_g,
\qquad
B^2=\frac{1}{m}\sum_{g=1}^{m}
\|\mathbf w_g-\bar{\mathbf w}\|_2^2.$}}
\end{equation}
\tcRevision{Consider two approaches: independently estimating
the parameters of each group using least squares,
and estimating a single shared parameter
using all training samples.
Their average expected test mean squared errors
are respectively given by}
\begin{align}
\mbox{\tcRevision{$\displaystyle R_{\mathrm{sep}}$}}
&\mbox{\tcRevision{$\displaystyle {}=\sigma^2+\frac{\sigma^2Q}{n},$}}\\
\mbox{\tcRevision{$\displaystyle R_{\mathrm{share}}$}}
&\mbox{\tcRevision{$\displaystyle {}=\sigma^2+B^2+\frac{\sigma^2Q}{mn}.$}}
\end{align}
\tcRevision{Therefore, if}
\begin{equation}
\mbox{\tcRevision{$\displaystyle \boxed{
B^2<\frac{\sigma^2Q(m-1)}{mn},
}$}}
\label{eq:sharing_benefit}
\end{equation}
\tcRevision{then $R_{\mathrm{share}}<R_{\mathrm{sep}}$.}

\noindent\tcRevision{\textit{Proof.}
By the properties of the least-squares estimator,
independent estimation yields}
\[
\mbox{\tcRevision{$\displaystyle \operatorname{Cov}(\hat{\mathbf w}_g)
=\frac{\sigma^2}{n}I_Q.$}}
\]
\tcRevision{For the shared estimator, we have}
\[
\mbox{\tcRevision{$\displaystyle \mathbb E[\hat{\mathbf w}]
=\bar{\mathbf w},
\qquad
\operatorname{Cov}(\hat{\mathbf w})
=\frac{\sigma^2}{mn}I_Q.$}}
\]
\tcRevision{By the bias--variance decomposition,
the average squared bias introduced
by parameter sharing is $B^2$.
Consequently,}
\[
\mbox{\tcRevision{$\displaystyle R_{\mathrm{sep}}-R_{\mathrm{share}}
=\frac{\sigma^2Q(m-1)}{mn}-B^2.$}}
\]
\tcRevision{The conclusion follows directly
from Equation~\eqref{eq:sharing_benefit}.}
\hfill\tcRevision{$\square$}

\paragraph{\tcRevision{Summary.}}
\tcRevision{The above analysis demonstrates that the potential
advantages of TinyCycle arise not only from
parameter reduction, but also from statistical
information sharing across cycle phases and channels.
When the underlying conditional relationships
are approximately consistent across phases,
a shared mapping reduces the number of independently
estimated parameters, aggregates more samples
to estimate common patterns, and decreases
estimation variance.
As long as the variance reduction outweighs
the bias introduced by parameter sharing,
the shared model can achieve lower generalization error.}

\tcRevision{It should be noted that Theorem 1 considers an
idealized one-step linear regression setting.
In practical time-series forecasting,
temporal dependencies among samples and
recursive error propagation may further affect
long-horizon forecasting performance.}

\subsection{\tcRevision{TinyCycle plug and play}}
\tcRevision{TinyCycle models the mapping from phase to structure in a model-agnostic manner. To investigate its generalizability, we conduct experiments with a variety of backbone architectures. To ensure a fair comparison, we keep all hyperparameters fixed before and after integrating TinyCycle in a plug-and-play manner, thereby eliminating the potential influence of hyperparameter tuning on performance. Consequently, the reported backbone results are obtained under identical hyperparameter settings. The experimental results are presented in Table~\ref{tab:forecast_pivot}. The results demonstrate that TinyCycle's modeling paradigm can improve the forecasting performance of different backbone architectures while simultaneously reducing their parameter counts. The theoretical justification for these improvements is provided in the preceding section.}

\begin{table}[htbp]
\centering
\caption{\tcRevision{Direct forecasting versus same-phase recursive forecasting across datasets and backbones.}}
\label{tab:forecast_pivot}
\setlength{\tabcolsep}{2pt}
\renewcommand{\arraystretch}{1.32}
\scriptsize

\begin{threeparttable}
\begin{tabular}{@{}c@{}}
\begin{adjustbox}{max width=\linewidth,center}

\begin{tabular}{@{}ll*{4}{ccccc}@{}}
\toprule

\multirow{3}{*}{\tcRevision{\textbf{Dataset}}}
& \multirow{3}{*}{\tcRevision{\textbf{Horizon}}}
& \multicolumn{5}{c}{\tcRevision{\textbf{PatchTST}}}
& \multicolumn{5}{c}{\tcRevision{\textbf{TimeMixer}}}
& \multicolumn{5}{c}{\tcRevision{\textbf{DUET}}}
& \multicolumn{5}{c}{\tcRevision{\textbf{iTransformer}}} \\

\cmidrule(lr){3-7}
\cmidrule(lr){8-12}
\cmidrule(lr){13-17}
\cmidrule(l){18-22}

& & \multicolumn{2}{c}{\tcRevision{Baseline}} & \multicolumn{2}{c}{\tcRevision{Plug in}} & \multirow{2}{*}{\tcRevision{Params ($\to$)}}
  & \multicolumn{2}{c}{\tcRevision{Baseline}} & \multicolumn{2}{c}{\tcRevision{Plug in}} & \multirow{2}{*}{\tcRevision{Params ($\to$)}}
  & \multicolumn{2}{c}{\tcRevision{Baseline}} & \multicolumn{2}{c}{\tcRevision{Plug in}} & \multirow{2}{*}{\tcRevision{Params ($\to$)}}
  & \multicolumn{2}{c}{\tcRevision{Baseline}} & \multicolumn{2}{c}{\tcRevision{Plug in}} & \multirow{2}{*}{\tcRevision{Params ($\to$)}} \\

\cmidrule(lr){3-4}\cmidrule(lr){5-6}
\cmidrule(lr){8-9}\cmidrule(lr){10-11}
\cmidrule(lr){13-14}\cmidrule(lr){15-16}
\cmidrule(lr){18-19}\cmidrule(lr){20-21}

& & \tcRevision{MSE} & \tcRevision{MAE} & \tcRevision{MSE} & \tcRevision{MAE} &
  & \tcRevision{MSE} & \tcRevision{MAE} & \tcRevision{MSE} & \tcRevision{MAE} &
  & \tcRevision{MSE} & \tcRevision{MAE} & \tcRevision{MSE} & \tcRevision{MAE} &
  & \tcRevision{MSE} & \tcRevision{MAE} & \tcRevision{MSE} & \tcRevision{MAE} & \\

\midrule


\multirow{4}{*}{\tcRevision{\textbf{Exchange}}}
& \tcRevision{96}
& \tcRevision{\textbf{0.082}} & \tcRevision{\textbf{0.199}}
& \tcRevision{0.084} & \tcRevision{\textbf{0.199}}
& \tcRevision{10,416$\to$\textbf{2,674}}
& \tcRevision{\textbf{0.084}} & \tcRevision{\textbf{0.201}}
& \tcRevision{0.085} & \tcRevision{0.202}
& \tcRevision{24,129$\to$\textbf{4,365}}
& \tcRevision{0.086} & \tcRevision{0.207}
& \tcRevision{\textbf{0.084}} & \tcRevision{\textbf{0.199}}
& \tcRevision{10,213$\to$\textbf{5,239}}
& \tcRevision{0.084} & \tcRevision{0.202}
& \tcRevision{\textbf{0.083}} & \tcRevision{\textbf{0.199}}
& \tcRevision{4,928$\to$\textbf{2,802}} \\

\addlinespace[2pt]

& \tcRevision{192}
& \tcRevision{0.185} & \tcRevision{0.304}
& \tcRevision{\textbf{0.172}} & \tcRevision{\textbf{0.293}}
& \tcRevision{18,192$\to$\textbf{2,674}}
& \tcRevision{0.235} & \tcRevision{0.355}
& \tcRevision{\textbf{0.186}} & \tcRevision{\textbf{0.305}}
& \tcRevision{1,377,569$\to$\textbf{19,898}}
& \tcRevision{0.348} & \tcRevision{0.441}
& \tcRevision{\textbf{0.199}} & \tcRevision{\textbf{0.313}}
& \tcRevision{193,557$\to$\textbf{11,706}}
& \tcRevision{\textbf{0.246}} & \tcRevision{\textbf{0.370}}
& \tcRevision{0.319} & \tcRevision{0.405}
& \tcRevision{125,312$\to$\textbf{73,730}} \\

\addlinespace[2pt]

& \tcRevision{336}
& \tcRevision{\textbf{0.340}} & \tcRevision{\textbf{0.428}}
& \tcRevision{0.412} & \tcRevision{0.463}
& \tcRevision{985,680$\to$\textbf{17,954}}
& \tcRevision{0.343} & \tcRevision{0.422}
& \tcRevision{\textbf{0.333}} & \tcRevision{\textbf{0.417}}
& \tcRevision{273,665$\to$\textbf{199,801}}
& \tcRevision{0.509} & \tcRevision{0.515}
& \tcRevision{\textbf{0.347}} & \tcRevision{\textbf{0.422}}
& \tcRevision{273,973$\to$\textbf{30,287}}
& \tcRevision{\textbf{0.399}} & \tcRevision{\textbf{0.467}}
& \tcRevision{0.453} & \tcRevision{0.503}
& \tcRevision{268,368$\to$\textbf{136,834}} \\

\addlinespace[2pt]

& \tcRevision{720}
& \tcRevision{0.946} & \tcRevision{0.739}
& \tcRevision{\textbf{0.822}} & \tcRevision{\textbf{0.684}}
& \tcRevision{1,509,392$\to$\textbf{34,626}}
& \tcRevision{1.238} & \tcRevision{0.814}
& \tcRevision{\textbf{1.018}} & \tcRevision{\textbf{0.762}}
& \tcRevision{1,948,865$\to$\textbf{19,898}}
& \tcRevision{0.913} & \tcRevision{0.736}
& \tcRevision{\textbf{0.732}} & \tcRevision{\textbf{0.686}}
& \tcRevision{654,100$\to$\textbf{129,394}}
& \tcRevision{0.892} & \tcRevision{0.714}
& \tcRevision{\textbf{0.794}} & \tcRevision{\textbf{0.679}}
& \tcRevision{44,016$\to$\textbf{18,242}} \\

\midrule


\multirow{4}{*}{\tcRevision{\textbf{ETTh1}}}
& \tcRevision{96}
& \tcRevision{\textbf{0.376}} & \tcRevision{\textbf{0.397}}
& \tcRevision{0.380} & \tcRevision{\textbf{0.397}}
& \tcRevision{295,392$\to$\textbf{34,690}}
& \tcRevision{0.390} & \tcRevision{0.418}
& \tcRevision{\textbf{0.381}} & \tcRevision{\textbf{0.403}}
& \tcRevision{88,753$\to$\textbf{75,555}}
& \tcRevision{0.391} & \tcRevision{0.410}
& \tcRevision{\textbf{0.390}} & \tcRevision{\textbf{0.400}}
& \tcRevision{262,721$\to$\textbf{42,578}}
& \tcRevision{0.405} & \tcRevision{0.431}
& \tcRevision{\textbf{0.375}} & \tcRevision{\textbf{0.393}}
& \tcRevision{39,232$\to$\textbf{14,018}} \\

\addlinespace[2pt]

& \tcRevision{192}
& \tcRevision{\textbf{0.429}} & \tcRevision{\textbf{0.431}}
& \tcRevision{0.446} & \tcRevision{0.436}
& \tcRevision{281,952$\to$\textbf{76,610}}
& \tcRevision{0.424} & \tcRevision{0.438}
& \tcRevision{\textbf{0.403}} & \tcRevision{\textbf{0.415}}
& \tcRevision{94,897$\to$\textbf{75,555}}
& \tcRevision{\textbf{0.411}} & \tcRevision{\textbf{0.421}}
& \tcRevision{0.445} & \tcRevision{0.431}
& \tcRevision{413,633$\to$\textbf{88,402}}
& \tcRevision{0.437} & \tcRevision{0.452}
& \tcRevision{\textbf{0.419}} & \tcRevision{\textbf{0.426}}
& \tcRevision{42,400$\to$\textbf{14,018}} \\

\addlinespace[2pt]

& \tcRevision{336}
& \tcRevision{0.476} & \tcRevision{0.471}
& \tcRevision{\textbf{0.428}} & \tcRevision{\textbf{0.426}}
& \tcRevision{670,704$\to$\textbf{151,970}}
& \tcRevision{0.448} & \tcRevision{0.455}
& \tcRevision{\textbf{0.424}} & \tcRevision{\textbf{0.424}}
& \tcRevision{104,113$\to$\textbf{75,555}}
& \tcRevision{0.443} & \tcRevision{0.452}
& \tcRevision{\textbf{0.434}} & \tcRevision{\textbf{0.428}}
& \tcRevision{656,321$\to$\textbf{168,427}}
& \tcRevision{0.507} & \tcRevision{0.492}
& \tcRevision{\textbf{0.445}} & \tcRevision{\textbf{0.440}}
& \tcRevision{47,152$\to$\textbf{14,018}} \\

\addlinespace[2pt]

& \tcRevision{720}
& \tcRevision{0.551} & \tcRevision{0.515}
& \tcRevision{\textbf{0.438}} & \tcRevision{\textbf{0.441}}
& \tcRevision{1,973,328$\to$\textbf{34,690}}
& \tcRevision{0.522} & \tcRevision{0.511}
& \tcRevision{\textbf{0.455}} & \tcRevision{\textbf{0.463}}
& \tcRevision{72,145$\to$\textbf{19,779}}
& \tcRevision{\textbf{0.465}} & \tcRevision{0.489}
& \tcRevision{0.471} & \tcRevision{\textbf{0.454}}
& \tcRevision{1,451,889$\to$\textbf{416,722}}
& \tcRevision{0.477} & \tcRevision{0.488}
& \tcRevision{\textbf{0.467}} & \tcRevision{\textbf{0.477}}
& \tcRevision{47,536$\to$\textbf{13,282}} \\

\midrule


\multirow{4}{*}{\tcRevision{\textbf{Electricity}}}
& \tcRevision{96}
& \tcRevision{\textbf{0.133}} & \tcRevision{0.229}
& \tcRevision{\textbf{0.133}} & \tcRevision{\textbf{0.224}}
& \tcRevision{1,517,152$\to$\textbf{400,386}}
& \tcRevision{0.142} & \tcRevision{0.243}
& \tcRevision{\textbf{0.135}} & \tcRevision{\textbf{0.226}}
& \tcRevision{350,234$\to$\textbf{200,956}}
& \tcRevision{0.150} & \tcRevision{0.253}
& \tcRevision{\textbf{0.134}} & \tcRevision{\textbf{0.225}}
& \tcRevision{358,401$\to$\textbf{26,482}}
& \tcRevision{0.136} & \tcRevision{0.235}
& \tcRevision{\textbf{0.131}} & \tcRevision{\textbf{0.226}}
& \tcRevision{502,368$\to$\textbf{401,794}} \\

\addlinespace[2pt]

& \tcRevision{192}
& \tcRevision{0.153} & \tcRevision{0.252}
& \tcRevision{\textbf{0.149}} & \tcRevision{\textbf{0.239}}
& \tcRevision{1,146,432$\to$\textbf{34,946}}
& \tcRevision{0.178} & \tcRevision{0.281}
& \tcRevision{\textbf{0.149}} & \tcRevision{\textbf{0.239}}
& \tcRevision{143,350$\to$\textbf{113,322}}
& \tcRevision{0.159} & \tcRevision{0.258}
& \tcRevision{\textbf{0.150}} & \tcRevision{\textbf{0.239}}
& \tcRevision{591,905$\to$\textbf{51,986}}
& \tcRevision{0.159} & \tcRevision{0.259}
& \tcRevision{\textbf{0.150}} & \tcRevision{\textbf{0.246}}
& \tcRevision{312,384$\to$\textbf{227,618}} \\

\addlinespace[2pt]

& \tcRevision{336}
& \tcRevision{0.170} & \tcRevision{0.266}
& \tcRevision{\textbf{0.163}} & \tcRevision{\textbf{0.254}}
& \tcRevision{4,282,192$\to$\textbf{400,386}}
& \tcRevision{0.176} & \tcRevision{0.276}
& \tcRevision{\textbf{0.165}} & \tcRevision{\textbf{0.257}}
& \tcRevision{405,194$\to$\textbf{200,956}}
& \tcRevision{0.195} & \tcRevision{0.297}
& \tcRevision{\textbf{0.168}} & \tcRevision{\textbf{0.258}}
& \tcRevision{366,321$\to$\textbf{26,482}}
& \tcRevision{0.172} & \tcRevision{0.273}
& \tcRevision{\textbf{0.168}} & \tcRevision{\textbf{0.263}}
& \tcRevision{533,328$\to$\textbf{401,794}} \\

\addlinespace[2pt]

& \tcRevision{720}
& \tcRevision{0.211} & \tcRevision{0.302}
& \tcRevision{\textbf{0.206}} & \tcRevision{\textbf{0.290}}
& \tcRevision{4,188,240$\to$\textbf{34,946}}
& \tcRevision{0.218} & \tcRevision{0.312}
& \tcRevision{\textbf{0.207}} & \tcRevision{\textbf{0.291}}
& \tcRevision{493,130$\to$\textbf{200,956}}
& \tcRevision{0.217} & \tcRevision{0.308}
& \tcRevision{\textbf{0.213}} & \tcRevision{\textbf{0.294}}
& \tcRevision{693,569$\to$\textbf{168,427}}
& \tcRevision{\textbf{0.209}} & \tcRevision{0.304}
& \tcRevision{\textbf{0.209}} & \tcRevision{\textbf{0.295}}
& \tcRevision{582,864$\to$\textbf{401,794}} \\

\bottomrule
\end{tabular}
\end{adjustbox}
\end{tabular}

\end{threeparttable}
\end{table}

\section{Limitations and Future Work}
\label{app:limitations-future-work}

Our findings on differences in the recovery of Structure and Dynamics characterize most evaluated tasks, but a small number of counterexamples indicate that this empirical trend does not hold universally. TinyCycle remains effective on these datasets, yet predictive accuracy does not imply recovery of the underlying data-generating mechanisms. Motivated by the observation that existing models generally recover Structure more effectively than Dynamics, TinyCycle focuses on modeling Structure. However, the Structure–Dynamics decomposition provides a perspective for analyzing predictive behavior and error sources; its components do not necessarily correspond to the underlying data-generating mechanisms, and TinyCycle likewise leaves this identification problem unresolved. Forecasting research should extend beyond improving accuracy to examine which predictable patterns models capture and how these patterns relate to the underlying mechanisms. Through the Structure–Dynamics decomposition, our work offers a framework for testing falsifiable hypotheses about the sources of predictive performance. Future work could further examine the scope of this decomposition, identify the sources of predictability in Structure and Dynamics, and develop modeling approaches and evaluation frameworks that connect predictive behavior to data-generating mechanisms.
\end{document}